\documentclass[10pt,twocolumn,letterpaper]{article}
\usepackage[pagenumbers]{cvpr}
\usepackage{cuted}
\usepackage{currfile}

\usepackage{caption}
\usepackage{graphicx}
\usepackage{amsmath,amssymb,amsfonts}
\usepackage{booktabs}
\usepackage{multirow}
\usepackage{array}
\usepackage{xcolor}
\usepackage{enumitem}
\setlist{nosep,leftmargin=*}
\usepackage{microtype}
\usepackage{xspace}

\newcommand{\take}[1]{\textit{#1}}

\newcommand{\new}[1]{#1}
\newenvironment{newpart}{\par}{\par}

\makeatletter
\newcommand{\resultvalue}[2]{\@namedef{rv@#1}{#2}}
\DeclareRobustCommand{\V}[1]{\@ifundefined{rv@#1}%
  {\PackageError{results}{Missing value for #1}{Check results.tex}}{\@nameuse{rv@#1}}}
\makeatother

\definecolor{cMut}{HTML}{8A8985}
\definecolor{cPanel}{HTML}{F4F3F0}

\newcommand{\Vs}{V^{\ast}}
\newcommand{\nx}{n(x)}

\newcommand{\Mone}{M1\xspace}
\newcommand{\Mtwo}{M2\xspace}
\newcommand{\xhat}{\hat x_0}

\renewcommand{\paragraph}[1]{\vspace{2pt}\noindent\textbf{#1}\hspace{0.4em}}

\resultvalue{app.along-depth.step-consistency}{+0.225}
\resultvalue{app.along-depth.step-consistency-hi}{0.243}
\resultvalue{app.along-depth.step-consistency-lo}{0.208}
\resultvalue{cvpr.app.concepts.vlm-auc}{0.87}
\resultvalue{cvpr.app.dose.half}{15}
\resultvalue{cvpr.app.dose.three-quarter}{23}
\resultvalue{cvpr.app.gof.cells-intact}{39.9}
\resultvalue{cvpr.app.gof.cells-ws}{16.7}
\resultvalue{cvpr.app.gof.dose-025}{86.0}
\resultvalue{cvpr.app.gof.dose-050}{78.7}
\resultvalue{cvpr.app.gof.dose-075}{14.0}
\resultvalue{cvpr.app.gof.early-found}{31.3}
\resultvalue{cvpr.app.gof.intact-found}{84.7}
\resultvalue{cvpr.app.gof.ws-gap}{82.0}
\resultvalue{cvpr.app.gof.ws-gap-hi}{88.0}
\resultvalue{cvpr.app.gof.ws-gap-lo}{76.0}
\resultvalue{cvpr.app.gof.ws-given}{97.3}
\resultvalue{cvpr.app.gof.ws-given-count}{146}
\resultvalue{cvpr.app.gof.ws-minus-early}{28.7}
\resultvalue{cvpr.app.gof.ws-minus-early-hi}{36.7}
\resultvalue{cvpr.app.gof.ws-minus-early-lo}{20.7}
\resultvalue{cvpr.app.ltx.dynamic-depth-peak}{0.38}
\resultvalue{cvpr.app.ltx.dynamic-estimate}{0.05}
\resultvalue{cvpr.app.ltx.dynamic-state}{0.23}
\resultvalue{cvpr.app.ltx.loc-peak}{0.63}
\resultvalue{cvpr.app.ltx.spatial-estimate}{0.05}
\resultvalue{cvpr.app.ltx.spatial-state}{0.19}
\resultvalue{cvpr.app.quiz.b20}{0.74}
\resultvalue{cvpr.app.quiz.b8}{0.64}
\resultvalue{cvpr.app.quiz.now-b2}{0.89}
\resultvalue{cvpr.app.quiz.offtrail-h10}{+0.12}
\resultvalue{cvpr.app.quiz.offtrail-h10-hi}{+0.20}
\resultvalue{cvpr.app.quiz.offtrail-h10-lo}{+0.05}
\resultvalue{cvpr.app.quiz.offtrail-h2}{+0.10}
\resultvalue{cvpr.app.quiz.offtrail-h2-hi}{+0.18}
\resultvalue{cvpr.app.quiz.offtrail-h2-lo}{+0.02}
\resultvalue{cvpr.app.quiz.skill-k1}{-0.04}
\resultvalue{cvpr.app.quiz.skill-k5}{0.35}
\resultvalue{cvpr.app.quiz.skill-k5-hi}{0.38}
\resultvalue{cvpr.app.quiz.skill-k5-lo}{0.30}
\resultvalue{cvpr.app.quiz.wires-cut}{0.48}
\resultvalue{cvpr.app.quiz.wires-last}{0.00}
\resultvalue{cvpr.app.quiz.wires-uncut}{0.64}
\resultvalue{cvpr.app.reuse.acc-agent}{78.5}
\resultvalue{cvpr.app.reuse.acc-exit}{69.6}
\resultvalue{cvpr.app.reuse.acc-fill}{74.8}
\resultvalue{cvpr.app.reuse.acc-route}{93.3}
\resultvalue{cvpr.app.reuse.fill-hi}{42}
\resultvalue{cvpr.app.reuse.fill-lo}{29}
\resultvalue{cvpr.app.reuse.nine-hi}{69}
\resultvalue{cvpr.app.reuse.nine-lo}{53}
\resultvalue{cvpr.app.reuse.same-fill}{42}
\resultvalue{cvpr.app.reuse.same-hi}{74}
\resultvalue{cvpr.app.reuse.same-lo}{52}
\resultvalue{cvpr.app.swap.fill}{83}
\resultvalue{cvpr.app.swap.fill-hi}{90}
\resultvalue{cvpr.app.swap.fill-lo}{75}
\resultvalue{cvpr.app.swap.fill-neutral}{0}
\resultvalue{cvpr.app.swap.fill-off}{14}
\resultvalue{cvpr.app.swap.fill-off-own}{83}
\resultvalue{cvpr.app.swap.fill-own}{8}
\resultvalue{cvpr.app.swap.held-last}{0.66}
\resultvalue{cvpr.app.swap.held-late}{0.75}
\resultvalue{cvpr.app.swap.no12}{79}
\resultvalue{cvpr.app.swap.other-tokens}{83}
\resultvalue{cvpr.app.swap.search}{36}
\resultvalue{cvpr.app.swap.search-late}{8}
\resultvalue{cvpr.app.twohop.direct-m1}{21.9}
\resultvalue{cvpr.app.twohop.fill}{89.3}
\resultvalue{cvpr.app.twohop.fill-single}{257}
\resultvalue{cvpr.app.twohop.fill-twins}{85.6}
\resultvalue{cvpr.app.twohop.route-single}{260}
\resultvalue{cvpr.app.twohop.route-single-n}{261}
\resultvalue{cvpr.distill.frames-b-minus-a}{+2.8}
\resultvalue{cvpr.distill.frames-b-minus-a-hi}{+6.2}
\resultvalue{cvpr.distill.frames-b-minus-a-lo}{-0.3}
\resultvalue{cvpr.distill.pass-best}{2.10}
\resultvalue{cvpr.distill.pass-first}{4.39}
\resultvalue{cvpr.ens.native}{71.0}
\resultvalue{cvpr.ens.untaught}{83.5}
\resultvalue{cvpr.frames.physics.end-state}{+0.2}
\resultvalue{cvpr.frames.physics.end-state-hi}{+2.1}
\resultvalue{cvpr.frames.physics.end-state-lo}{-0.4}
\resultvalue{cvpr.frames.physics.own-motion}{+1.4}
\resultvalue{cvpr.frames.physics.own-motion-hi}{+3.0}
\resultvalue{cvpr.frames.physics.own-motion-lo}{+0.2}
\resultvalue{cvpr.frames.physics.steps}{+3.7}
\resultvalue{cvpr.frames.physics.steps-hi}{+5.6}
\resultvalue{cvpr.frames.physics.steps-lo}{+0.7}
\resultvalue{cvpr.inside.dose.control}{3}
\resultvalue{cvpr.inside.dose.full}{24}
\resultvalue{cvpr.inside.dose.object}{16}
\resultvalue{cvpr.inside.dose.quarter}{6}
\resultvalue{cvpr.inside.dose.rest}{6}
\resultvalue{cvpr.inside.quiz.b17}{0.72}
\resultvalue{cvpr.inside.quiz.b5}{0.55}
\resultvalue{cvpr.inside.quiz.k1}{0.61}
\resultvalue{cvpr.inside.quiz.k5}{0.75}
\resultvalue{cvpr.inside.reuse.cross-hi}{69}
\resultvalue{cvpr.inside.reuse.cross-lo}{29}
\resultvalue{cvpr.inside.reuse.neutral-max}{2}
\resultvalue{cvpr.inside.reuse.pairs}{12}
\resultvalue{cvpr.inside.twohop.direct}{20.4}
\resultvalue{cvpr.inside.twohop.route}{90.7}
\resultvalue{cvpr.inside.twohop.swap}{85}
\resultvalue{cvpr.inside.twohop.swap-hi}{92}
\resultvalue{cvpr.inside.twohop.swap-lo}{78}
\resultvalue{cvpr.inside.twohop.swap-neutral}{0}
\resultvalue{cvpr.inside.twohop.swap-off}{8}
\resultvalue{cvpr.inside.twohop.swap-off-both}{70}
\resultvalue{cvpr.inside.twohop.swap-off-hi}{14}
\resultvalue{cvpr.inside.twohop.swap-off-lo}{3}
\resultvalue{cvpr.inside.twohop.swap-off-own}{88}
\resultvalue{cvpr.inside.twohop.swap-off-route}{88}
\resultvalue{cvpr.inside.twohop.swap-own}{7}
\resultvalue{cvpr.inside.twohop.swap-random}{0}
\resultvalue{cvpr.inside.twohop.swap-route}{92}
\resultvalue{cvpr.inside.twohop.swap-solved}{95}
\resultvalue{cvpr.inside.twohop.twins}{91.1}
\resultvalue{cvpr.loop.base-model}{46.0}
\resultvalue{cvpr.physics.over-ft}{1.7}
\resultvalue{cvpr.physics.r16}{43.5}
\resultvalue{cvpr.physics.r8}{46.0}
\resultvalue{cvpr.sudoku.ft-line}{53.5}
\resultvalue{cvpr.sudoku.taught-over-untaught-r12}{+12.0}
\resultvalue{cvpr.sudoku.untaught-r12}{55.7}
\resultvalue{cvpr.sudoku.untaught-r8}{57.5}
\resultvalue{cvpr.tokens.current.dial-peak}{75.4}
\resultvalue{cvpr.tokens.current.dial-widest}{72.0}
\resultvalue{cvpr.tokens.current.native-trained}{71.5}
\resultvalue{cvpr.tokens.current.physics-ft}{44.3}
\resultvalue{cvpr.tokens.current.physics-peak}{44.9}
\resultvalue{cvpr.tokens.current.width-trained}{73.2}
\resultvalue{cvpr.tokens.frames-behind-loop}{6.5}
\resultvalue{cvpr.tokens.frames-bfs-vs-ft}{+7.0}
\resultvalue{cvpr.tokens.frames-bfs-vs-ft-hi}{+10.5}
\resultvalue{cvpr.tokens.frames-bfs-vs-ft-lo}{+3.5}
\resultvalue{cvpr.tokens.loop-same-cohort}{82.0}
\resultvalue{cvpr.where.middle-share-first-call}{94}
\resultvalue{exp.band-second.band-replicates}{8}
\resultvalue{exp.band-second.moves-recipients}{0}
\resultvalue{exp.band-second.next-move}{0.93}
\resultvalue{exp.band-second.next-move-2}{0.78}
\resultvalue{exp.band-second.relative-depth}{0.32}
\resultvalue{exp.band-second.relative-depth-to}{0.46}
\resultvalue{exp.band-second.route-membership}{0.98}
\resultvalue{exp.band-second.route-membership-2}{0.93}
\resultvalue{exp.band-second.rule-moves}{84}
\resultvalue{exp.band-second.rule-moves-hi}{92}
\resultvalue{exp.band-second.rule-moves-lo}{75}
\resultvalue{exp.loop.blocks-solved}{0}
\resultvalue{exp.loop.blocks-solved-2}{33}
\resultvalue{exp.loop.blocks-solved-to}{4}
\resultvalue{exp.loop.native-sft}{84.5}
\resultvalue{exp.loop.native-sft-2}{73.0}
\resultvalue{exp.loop.sft-windows}{58}
\resultvalue{exp.loop.sft-windows-to}{66}
\resultvalue{exp.loop.solves-instead}{89.0}
\resultvalue{exp.loop.stopped-solves}{40.5}
\resultvalue{exp.looping-teaching.across-seeds}{82.0}
\resultvalue{exp.looping-teaching.across-seeds-to}{83.0}
\resultvalue{exp.looping-teaching.error-solves}{26.7}
\resultvalue{exp.looping-teaching.error-solves-hi}{-16.7}
\resultvalue{exp.looping-teaching.error-solves-lo}{-36.7}
\resultvalue{exp.looping-teaching.frozen-loop}{82.5}
\resultvalue{exp.looping-teaching.frozen-loop-2}{+33.2}
\resultvalue{exp.looping-teaching.frozen-loop-2-hi}{+38.2}
\resultvalue{exp.looping-teaching.frozen-loop-2-lo}{+28.0}
\resultvalue{exp.looping-teaching.holm-p}{1.5{\times}10^{-4}}
\resultvalue{exp.looping-teaching.holm-p-4}{0.003}
\resultvalue{exp.looping-teaching.large-step}{49.3}
\resultvalue{exp.looping-teaching.loop-r}{81.8}
\resultvalue{exp.looping-teaching.matched-sft}{+6.1}
\resultvalue{exp.looping-teaching.matched-sft-hi}{+9.8}
\resultvalue{exp.looping-teaching.matched-sft-lo}{+2.6}
\resultvalue{exp.looping-teaching.mazes-r}{53.3}
\resultvalue{exp.looping-teaching.native-sft}{+13.3}
\resultvalue{exp.looping-teaching.pooled-seeds}{85.8}
\resultvalue{exp.looping-teaching.positive-seeds}{18.1}
\resultvalue{exp.looping-teaching.seed-average}{+18.2}
\resultvalue{exp.looping-teaching.seed-average-hi}{+22.5}
\resultvalue{exp.looping-teaching.seed-average-lo}{+14.0}
\resultvalue{exp.looping-teaching.stage-adds}{+3.3}
\resultvalue{exp.looping-teaching.stage-adds-hi}{+6.3}
\resultvalue{exp.looping-teaching.stage-adds-lo}{+0.2}
\resultvalue{exp.looping-teaching.stages-solve}{85.0}
\resultvalue{exp.looping-teaching.taught-loop}{87.9}
\resultvalue{exp.looping-teaching.time-seed}{67.7}
\resultvalue{exp.looping-teaching.unsupervised-loop}{87.0}
\resultvalue{exp.physical-reasoning.blocks-call}{72}
\resultvalue{exp.physical-reasoning.blocks-raise}{0.36}
\resultvalue{exp.physical-reasoning.blocks-raise-2}{0.53}
\resultvalue{exp.physical-reasoning.call-blocks}{27}
\resultvalue{exp.physical-reasoning.raise-further}{33}
\resultvalue{exp.physical-reasoning.raise-r}{0.00}
\resultvalue{exp.physical-reasoning.raise-r-2}{0.34}
\resultvalue{exp.physical-reasoning.raise-r-3}{63}
\resultvalue{exp.physical-reasoning.reads-none}{0.00}
\resultvalue{exp.plan-visible.auroc-block}{0.85}
\resultvalue{exp.plan-visible.block-block}{0.93}
\resultvalue{exp.plan-visible.blocks-auroc}{0.66}
\resultvalue{exp.plan-visible.blocks-margin}{+0.21}
\resultvalue{exp.plan-visible.mazes-call}{87.3}
\resultvalue{exp.plan-visible.middle-answer}{0.957}
\resultvalue{exp.plan-visible.peaks-block}{0.78}
\resultvalue{exp.plan-visible.problem-frames}{0.926}
\resultvalue{exp.plan-visible.through-middle}{0.931}
\resultvalue{exp.plan-visible.valid-route}{61.0}
\resultvalue{exp.teaching-across.denoising-steps}{56}
\resultvalue{exp.teaching-across.denoising-steps-to}{57}
\resultvalue{exp.teaching-across.loop-solves}{60}
\resultvalue{exp.teaching-across.order-taught}{66.1}
\resultvalue{exp.teaching-across.show-order}{74.5}
\resultvalue{exp.teaching-across.style-parent}{50.7}
\resultvalue{exp.teaching-across.taught-untaught}{57.0}
\resultvalue{exp.teaching-across.training-budget}{68.0}
\resultvalue{exp.teaching-across.twelve-passes}{74.5}
\resultvalue{exp.teaching-across.twelve-samples}{58.1}
\resultvalue{exp.teaching-across.untaught-loop}{67.7}
\resultvalue{exp.teaching-across.untaught-loop-2}{+14.2}
\resultvalue{exp.teaching-across.untaught-loop-2-hi}{+16.2}
\resultvalue{exp.teaching-across.untaught-loop-2-lo}{+12.2}
\resultvalue{exp.teaching-across.verifier-picks}{70.0}
\resultvalue{exp.teaching-across.worse-pass}{53.0}
\resultvalue{exp.widening-workspace.cohort-unchanged-3}{2.6}
\resultvalue{exp.widening-workspace.largest-mazes}{83.0}
\resultvalue{exp.widening-workspace.largest-mazes-2}{98.5}
\resultvalue{exp.widening-workspace.largest-mazes-3}{+15.5}
\resultvalue{exp.widening-workspace.largest-mazes-3-hi}{+20.5}
\resultvalue{exp.widening-workspace.largest-mazes-3-lo}{+10.5}
\resultvalue{exp.workspace.drops-success}{88.5}
\resultvalue{exp.workspace.drops-success-2}{29.0}
\resultvalue{exp.writing-network.almost-nothing}{4}
\resultvalue{exp.writing-network.block-makes}{34}
\resultvalue{exp.writing-network.own-wall}{0}
\resultvalue{exp.writing-network.site-moves}{66}
\resultvalue{exp.writing-network.site-moves-hi}{75}
\resultvalue{exp.writing-network.site-moves-lo}{57}
\resultvalue{pi.carry.held}{0.4}
\resultvalue{pi.carry.sample-c1}{9}
\resultvalue{pi.carry.sample-c4}{20}
\resultvalue{pi.lens.dynamic-b28}{0.96}
\resultvalue{pi.lens.dynamic-input}{0.31}
\resultvalue{pi.loc.block26}{0.56}
\resultvalue{pi.loc.input}{0.53}
\resultvalue{pi.loc.pass18}{9}
\resultvalue{pi.loc.peak}{0.67}
\resultvalue{pi.read.dynamic-estimate}{0.16}
\resultvalue{pi.read.dynamic-readable}{255}
\resultvalue{pi.read.dynamic-state}{0.36}
\resultvalue{pi.read.spatial-estimate}{0.10}
\resultvalue{pi.read.spatial-readable}{236}
\resultvalue{pi.read.spatial-state}{0.29}
\resultvalue{preprint.carved-gain}{+0.9}
\resultvalue{preprint.carved-hi}{+4.0}
\resultvalue{preprint.carved-lo}{-2.3}
\resultvalue{preprint.pass-eight}{2.24}
\resultvalue{preprint.sokoban-staged}{54}
\resultvalue{review.capacity.dynamic-caption-position}{0.020}
\resultvalue{review.capacity.dynamic-mean-projection-minus-x0}{0.089}
\resultvalue{review.capacity.dynamic-mean-projection-minus-x0-hi}{0.114}
\resultvalue{review.capacity.dynamic-mean-projection-minus-x0-lo}{0.077}
\resultvalue{review.capacity.spatial-mean-projection-minus-x0}{0.059}
\resultvalue{review.capacity.spatial-mean-projection-minus-x0-hi}{0.072}
\resultvalue{review.capacity.spatial-mean-projection-minus-x0-lo}{0.051}
\resultvalue{review.compute.ft-train}{58}
\resultvalue{review.compute.loop-train}{70}
\resultvalue{review.compute.loop2550-train}{45}
\resultvalue{review.compute.ltx-loop-train}{43}
\resultvalue{review.compute.ltx-seconds}{200}
\resultvalue{review.compute.ltx-wide-train}{19}
\resultvalue{review.compute.m1-train}{15}
\resultvalue{review.compute.maze-loop-seconds}{30}
\resultvalue{review.compute.maze-seconds}{23}
\resultvalue{review.compute.sudoku-train}{55}
\resultvalue{review.compute.twohop-train}{13}
\resultvalue{review.cost.loop-ratio}{1.3}
\resultvalue{review.cost.loop-seconds}{125.3}
\resultvalue{review.cost.native-seconds}{95.5}
\resultvalue{review.ensemble-tuned.candidates}{20}
\resultvalue{review.ensemble-tuned.confirm-n}{200}
\resultvalue{review.ensemble-tuned.native-success}{70.5}
\resultvalue{review.ensemble-tuned.selected-success}{69.5}
\resultvalue{review.ensemble-tuned.validation-n}{100}
\resultvalue{review.ensfinal.taught}{85.5}
\resultvalue{review.ensfinal.taught-minus-ensemble}{+15.0}
\resultvalue{review.ensfinal.taught-minus-ensemble-hi}{+21.0}
\resultvalue{review.ensfinal.taught-minus-ensemble-lo}{+9.0}
\resultvalue{review.ensfinal.workspace}{70.5}
\resultvalue{review.factorial.interaction}{+14.5}
\resultvalue{review.factorial.interaction-hi}{+20.3}
\resultvalue{review.factorial.interaction-lo}{+8.8}
\resultvalue{review.factorial.interaction-p}{0.0003}
\resultvalue{review.factorial.loop-final}{75.5}
\resultvalue{review.factorial.loop-none}{73.0}
\resultvalue{review.factorial.loop-staged}{84.0}
\resultvalue{review.factorial.native-final}{62.7}
\resultvalue{review.factorial.native-none}{71.3}
\resultvalue{review.factorial.native-staged}{67.8}
\resultvalue{review.factorial.rec-with-stages}{+16.2}
\resultvalue{review.factorial.rec-with-stages-hi}{+20.7}
\resultvalue{review.factorial.rec-with-stages-lo}{+11.8}
\resultvalue{review.factorial.rec-without-stages}{+1.7}
\resultvalue{review.factorial.rec-without-stages-hi}{+5.3}
\resultvalue{review.factorial.rec-without-stages-lo}{-2.0}
\resultvalue{review.nonlinear.dynamic-linear-hidden}{0.247}
\resultvalue{review.nonlinear.dynamic-linear-video}{0.158}
\resultvalue{review.nonlinear.dynamic-rff-gap}{0.073}
\resultvalue{review.nonlinear.dynamic-shallow-gap}{0.092}
\resultvalue{review.nonlinear.spatial-deep-gap}{0.087}
\resultvalue{review.nonlinear.spatial-linear-hidden}{0.158}
\resultvalue{review.nonlinear.spatial-linear-video}{0.099}
\resultvalue{review.nonlinear.spatial-residual-gap}{0.058}
\resultvalue{review.offroute-geom.detour-mlp-disc-b15}{80.6}
\resultvalue{review.offroute-geom.discordant-pairs}{174,371}
\resultvalue{review.offroute-geom.mlp-partial-b15}{0.422}
\resultvalue{review.offroute-geom.mlp-partial-b6}{0.079}
\resultvalue{review.offroute-geom.mlp-partial-gain}{+0.343}
\resultvalue{review.offroute-geom.mlp-partial-gain-hi}{+0.373}
\resultvalue{review.offroute-geom.mlp-partial-gain-lo}{+0.314}
\resultvalue{review.offroute-geom.mlp-partial-null}{0.045}
\resultvalue{review.physics.constant-velocity}{0.872}
\resultvalue{review.physics.linear-context-velocity}{0.826}
\resultvalue{review.physics.model}{0.717}
\resultvalue{review.physics.model-hi}{0.763}
\resultvalue{review.physics.model-lo}{0.671}
\resultvalue{review.physics.persistence}{0.529}
\resultvalue{review.place.gain-w6-11}{+5.5}
\resultvalue{review.place.gain-w6-11-hi}{+9.0}
\resultvalue{review.place.gain-w6-11-lo}{+1.8}
\resultvalue{review.place.gain-w9-14}{+4.3}
\resultvalue{review.place.gain-w9-14-hi}{+7.5}
\resultvalue{review.place.gain-w9-14-lo}{+1.0}
\resultvalue{review.place.r2-w0-5}{49.5}
\resultvalue{review.place.r2-w15-20}{62.3}
\resultvalue{review.place.r2-w24-29}{58.0}
\resultvalue{review.place.r2-w3-8}{53.8}
\resultvalue{review.place.r2-w6-11}{65.3}
\resultvalue{review.place.r2-w9-14}{64.3}
\resultvalue{review.place.r8-w0-5}{48.5}
\resultvalue{review.place.r8-w15-20}{62.3}
\resultvalue{review.place.r8-w24-29}{56.5}
\resultvalue{review.place.r8-w3-8}{50.8}
\resultvalue{review.place.r8-w6-11}{70.8}
\resultvalue{review.place.r8-w9-14}{68.5}
\resultvalue{review.place.w6-11-minus-w9-14}{+2.3}
\resultvalue{review.place.w6-11-minus-w9-14-hi}{+6.5}
\resultvalue{review.place.w6-11-minus-w9-14-lo}{-2.3}
\resultvalue{review.probe.mlp-band-gain}{0.297}
\resultvalue{review.probe.mlp-band-gain-hi}{0.311}
\resultvalue{review.probe.mlp-band-gain-lo}{0.283}
\resultvalue{review.probe.mlp-band-share}{63.2}
\resultvalue{review.probe.mlp-block15}{0.953}
\resultvalue{review.probe.mlp-block6}{0.656}
\resultvalue{review.probe.ridge-band-gain}{0.368}
\resultvalue{review.probe.ridge-band-gain-hi}{0.384}
\resultvalue{review.probe.ridge-band-gain-lo}{0.350}
\resultvalue{review.probe.ridge-band-share}{84.5}
\resultvalue{review.probe.ridge-block15}{0.906}
\resultvalue{review.probe.ridge-block6}{0.538}
\resultvalue{review.secondary.junction-band-gain}{0.287}
\resultvalue{review.secondary.junction-band-gain-hi}{0.310}
\resultvalue{review.secondary.junction-band-gain-lo}{0.264}
\resultvalue{review.secondary.junction-block15}{0.884}
\resultvalue{review.secondary.junction-block15-null}{0.555}
\resultvalue{review.secondary.junction-block6}{0.597}
\resultvalue{review.secondary.offroute-band-gain}{0.243}
\resultvalue{review.secondary.offroute-band-gain-hi}{0.268}
\resultvalue{review.secondary.offroute-band-gain-lo}{0.219}
\resultvalue{review.secondary.offroute-block15}{0.568}
\resultvalue{review.secondary.offroute-block15-null}{0.290}
\resultvalue{review.secondary.offroute-block6}{0.325}
\resultvalue{review.sudoku.final-blank-accuracy}{66.63}
\resultvalue{review.sudoku.final-box-failure-rate}{57.58}
\resultvalue{review.sudoku.final-clue-preservation}{99.57}
\resultvalue{review.sudoku.final-column-failure-rate}{57.29}
\resultvalue{review.sudoku.final-row-failure-rate}{55.90}
\resultvalue{review.sudoku.final-solved}{10}
\resultvalue{review.sudoku.matched-sft-blank-accuracy}{53.53}
\resultvalue{review.sudoku.matched-sft-box-failure-rate}{71.24}
\resultvalue{review.sudoku.matched-sft-clue-preservation}{98.23}
\resultvalue{review.sudoku.matched-sft-column-failure-rate}{71.01}
\resultvalue{review.sudoku.matched-sft-row-failure-rate}{68.46}
\resultvalue{review.sudoku.matched-sft-solved}{1}
\resultvalue{review.sudoku.over-final-blank-accuracy}{1.07}
\resultvalue{review.sudoku.over-final-blank-accuracy-hi}{2.95}
\resultvalue{review.sudoku.over-final-blank-accuracy-lo}{-0.87}
\resultvalue{review.sudoku.over-matched-sft-verified-solve}{8.85}
\resultvalue{review.sudoku.over-matched-sft-verified-solve-hi}{13.23}
\resultvalue{review.sudoku.over-matched-sft-verified-solve-lo}{4.74}
\resultvalue{review.sudoku.progressive-blank-accuracy}{67.70}
\resultvalue{review.sudoku.progressive-box-failure-rate}{55.90}
\resultvalue{review.sudoku.progressive-clue-preservation}{99.50}
\resultvalue{review.sudoku.progressive-column-failure-rate}{56.25}
\resultvalue{review.sudoku.progressive-row-failure-rate}{54.05}
\resultvalue{review.sudoku.progressive-solved}{18}
\resultvalue{review.supp.base-seeds23-frozen}{49.3}
\resultvalue{review.supp.native-sft-hi}{+17.7}
\resultvalue{review.supp.native-sft-lo}{+9.2}
\resultvalue{review.supp.sokoban-final-loop}{45}
\resultvalue{review.supp.sokoban-ft-final}{59}
\resultvalue{review.supp.sokoban-ft-staged}{57}
\resultvalue{review.supp.sokoban-ft-untaught}{54}

\usepackage{needspace}
\usepackage{flushend}
\definecolor{cvprblue}{rgb}{0.21,0.49,0.74}
\usepackage[pagebackref,breaklinks,colorlinks,allcolors=cvprblue]{hyperref}
\usepackage{bookmark}
\usepackage[capitalize]{cleveref}
\crefname{section}{Sec.}{Secs.}
\Crefname{section}{Section}{Sections}
\crefname{table}{Tab.}{Tabs.}
\Crefname{table}{Table}{Tables}
\crefname{figure}{Fig.}{Figs.}
\Crefname{figure}{Figure}{Figures}
\crefname{appendix}{App.}{Apps.}
\graphicspath{{figures/}{figures/earlier/}}
\newcommand{\review}[1]{#1}

\renewenvironment{abstract}{%
  \centerline{\large\bfseries Abstract}%
  \setlength{\parskip}{0pt}%
  \nobreak\nointerlineskip\vskip 6pt\noindent\itshape\ignorespaces
}{\par\vskip 6pt}

\newcommand{\authorlink}[3]{%
  \href{https://openreview.net/profile?id=\string~#2}{\textcolor{black}{#1}}\textsuperscript{#3}}

\title{A Place to Think: The Reasoning Workspace of Video Generators}
\author{%
  \makebox[\textwidth]{%
    \authorlink{Sebastian Stapf}{Sebastian_Stapf2}{1}\hfill%
    \authorlink{Pablo Acuaviva}{Pablo_Acuaviva1}{1}\hfill%
    \authorlink{Ahmad Rahimi}{Ahmad_Rahimi1}{2}\hfill%
    \authorlink{Aram Davtyan}{Aram_Davtyan1}{1}\hfill%
    \href{https://people.epfl.ch/alexandre.alahi}{\textcolor{black}{Alexandre Alahi}}\textsuperscript{2}\hfill%
    \authorlink{Paolo Favaro}{Paolo_Favaro1}{1}}\\[2pt]
  \textsuperscript{1}University of Bern, Switzerland\qquad
  \textsuperscript{2}EPFL, Switzerland\\[1pt]
  \authoremails}
\newcommand{\emailname}[2]{\href{mailto:#1@#2}{\textcolor{black}{#1}}}
\newcommand{\authoremails}{%
  {\ttfamily\small \{\emailname{sebastian.stapf}{unibe.ch}, \emailname{pablo.acuavivahuertos}{unibe.ch},
    \emailname{aram.davtyan}{unibe.ch}, \emailname{paolo.favaro}{unibe.ch}\}@unibe.ch}\\
  {\ttfamily\small \{\emailname{ahmad.rahimi}{epfl.ch}, \emailname{alexandre.alahi}{epfl.ch}\}@epfl.ch}}
\hypersetup{
  pdftitle={A Place to Think: The Reasoning Workspace of Video Generators},
  pdfauthor={Sebastian Stapf, Pablo Acuaviva, Ahmad Rahimi, Aram Davtyan, Alexandre Alahi, Paolo Favaro},
  pdfsubject={Video generation and reasoning},
  pdfdisplaydoctitle=true
}

\begin{document}
% Use the CVPR title block. Let the shared byline use the full text width.
\begingroup
  \setlength{\tabcolsep}{0pt}
  \maketitle
\endgroup
\setlength{\stripsep}{0pt}
\begin{strip}
  \vskip -25pt
  \centering
  \includegraphics[width=0.96\linewidth,trim=0 6bp 0 4bp,clip]{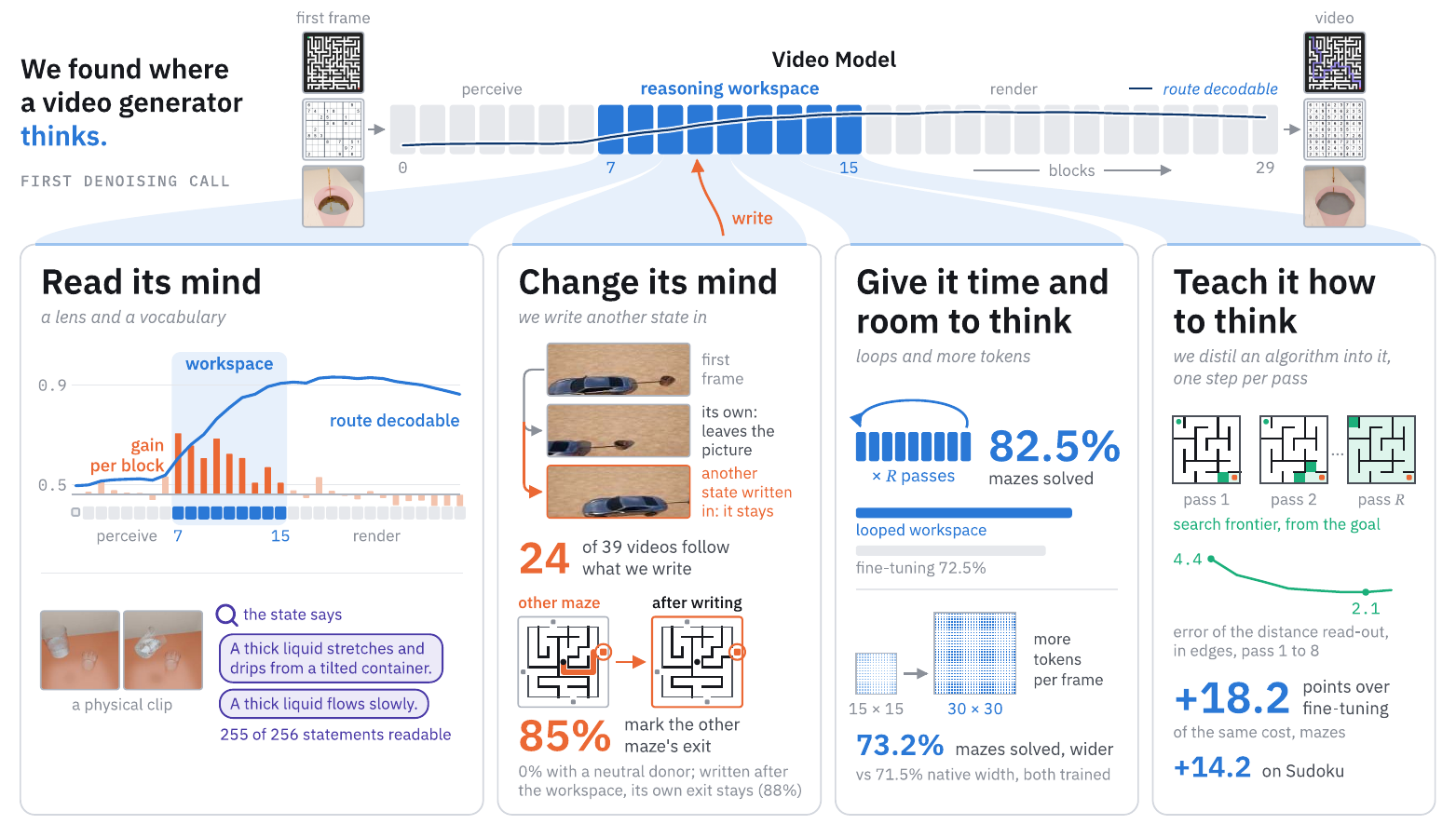}\par
  \captionsetup{hypcap=false}
  \captionof{figure}{\textbf{We find where a video generator thinks, and put that place to work.} At the first denoising call,
  a maze route becomes decodable in a band of middle blocks, the \textit{reasoning workspace}. We read and change
  its state, add passes or tokens, and teach one BFS stage per pass. On mazes, the taught loop gains
  \V{exp.looping-teaching.seed-average} points over training-time-matched fine-tuning and
  \V{exp.looping-teaching.native-sft} over update-matched fine-tuning. Our models generated all frames.}
  \label{fig:teaser}
  \vspace{12pt}
\end{strip}

% Abstract: the story in implicit STAR (situation, question, what we do, what we find). No numbers.
% Shortened 2026-11-16 (user request) to the main story: where the workspace is, what happens inside it (why this is
% reasoning, how it works, intervention), more compute for it, and distilling reasoning into it. Results beyond
% these four steps (width, physical-video loops, added frames) are left to the paper.
% 2026-11-17 (user comment): shortened by three sentences, no blue takeaways, looping result stated for task solving
% in general rather than for mazes.
% Hypothesis sentence (user, 2026-11-16: back in, with another definition of reasoning): the workspace is defined by
% what it does (it works out what the input does not show, and the output follows its plan), not by where the plan
% forms before it is drawn. Decodability gain stays the way we FIND the band (Sec. 3.2); the two takeaways that follow
% (it infers; the generator obeys it) are the two halves of this definition.
\begin{abstract}
Video generators can solve mazes, fill in Sudoku grids and continue physical scenes, but nobody tells them where to
think. Between the first frame, which presents the problem, and the last, which shows its answer, the network is free to
compute whatever it needs. Our hypothesis is that a pretrained video generator grows a \emph{reasoning workspace}: a
band of blocks that works out what the first frame does not show, a route or a future, and passes the rest of the
network a plan to draw. We track how well we can decode a plan across blocks, denoising steps and latent frames.
We see it form in a band of middle blocks at the first denoising step. Utilizing a Jacobian lens, we
find that the workspace decodes into textual concepts describing the dynamics of the scene. It infers what no frame
shows, and the generator follows it: write another plan into the workspace, and another video comes out. We augment the
workspace with more compute, by looping it or by giving it more tokens, and we distill an algorithm into it: looping
increases task solving, more tokens help more modestly, and teaching every pass one stage of an algorithm helps
further. \take{Video generators carry a place to think, and it can be given more compute and a method.}
\end{abstract}

% Introduction in implicit STAR: what video generators can do and what is unknown (situation), the question and the
% hypothesis (task), the three steps we take (action), what we find (result). Few numbers; details in Sec. 4.
% 2026-11-16 (user: "focus on the key best results, not on the minor ones"): each step keeps its strongest result.
% Left to Sec. 4: Sokoban, Game of Life, the width sweep, the physical-video loops and the taught added frames.
\section{Introduction}
\label{sec:intro}
% No extra space between paragraphs in the introduction (user, 2026-11-16: to save space); the group ends below.
\begingroup\setlength{\parskip}{0pt}

Video generators have quietly become problem solvers. Shown the first frame of a maze, they draw the way out; shown
a Sudoku, they fill the grid; shown a ball about to fall, they let it fall
(\cref{fig:teaser})~\cite{wiedemer2025zeroshot,zhu2026videorlvr,tong2025thinkingvideo,motamed2025physicsiq}. Their training shows them solutions,
but not where to work them out: where, between the problem and its answer, the thinking happens is left to the
network.

This invites a question that has an unexpectedly concrete answer in language models. There, the representations a
model can put into words gather in a middle band of layers, a ``global workspace'' or J-space, set apart from the
layers that read the input and those that write the output~\cite{gurnee2026workspace}. Does a video generator have
such a place, a region where a plan is formed before it is rendered? And if it does, can we give that region more
room to think? Our hypothesis is that it does and that we can: \emph{pretrained video generators grow a reasoning
workspace, and this workspace can be augmented with more compute and taught specific ways of reasoning.}

We first \textbf{find the workspace}. Our method is deliberately simple: we decode the plan from the output of every block and ask which blocks make it \emph{more} decodable. A block that only carries a plan leaves its decodability unchanged, a block that works on it raises it, so we look for the largest gains from one block to the next (\cref{fig:teaser}). For puzzles the plan is the route,
the frontiers and visiting orders of a search, and above all the value function, which holds the best move from every
cell, not only from those on the drawn route, and so reads the reasoning rather than the answer; for physical scenes
it is future motion, its velocity and its meaning.
\take{In maze generators based on Wan and CogVideoX~\cite{wan2025wan,yang2024cogvideox}, route information
becomes easier to read in the middle blocks at the first denoising call.} In physical scenes, the timing depends
on how much of the motion the generator sees.

We then \textbf{look inside}. With a Jacobian lens carried over from language models and a vocabulary of
\emph{dynamic concepts}, the workspace can be read: it describes what moves, how, and what it interacts with. And it does
more than perceive. Shown the first frames of a physical scene, it works out where an object will be, and seeing the object move improves its forecast. \take{The generator follows its workspace: write another problem's plan into it and the video gives that
problem's answer, and with the workspace silenced it no longer finds an answer of its own.} What the workspace lacks
is compute and a method.

Finally, we \textbf{augment the workspace} by repeating a group of blocks or giving them more tokens.
\take{On mazes, looping middle blocks improves solve rates more than adding tokens.}
We also teach each pass one stage of breadth-first search or of a Sudoku solver.
On mazes the BFS-taught loop gains \V{exp.looping-teaching.native-sft} points over fine-tuning with the same number of
updates and \V{exp.looping-teaching.seed-average} points over fine-tuning for the same training time.

In short, we contribute: (i)~a way to locate where a video generator reasons, by using the gain in decodability of its plan;
(ii)~an understanding of how the workspace works on puzzles and on physical videos: We introduce a Jacobian lens with dynamic-concept readouts that reads it, a quiz that shows what it infers, and an exchange of plans that shows the answer is built on them; and (iii)~two ways to
augment the workspace by adding time (via looping) and space (via more tokens), and a way to \emph{distill algorithms into it}. The supplement presents every method in detail and shows further experiments.
\par\endgroup

% Related Work (written 2026-11-11). Every reference was checked against the arXiv record on that day (main.bib).
% Each paragraph closes on one blue sentence: how this paper differs.
% Shortened 2026-11-16 (user: "shorten each paragraph in the related works by 1-2 sentences"). Where a clause
% went but its claim is still covered, its references moved into the neighbouring list; five references left with
% their sentences (goyal2022workspace, mozer2026recirculation, asadulaev2025dis, palm2018rrn, wang2019satnet).
\section{Related Work}
\label{sec:related}

\paragraph{Video generators that reason.} Video models solve visual tasks they were never trained
for~\cite{wiedemer2025zeroshot,acuaviva2025gen2gen,acuaviva2025rethinking}, and generation is now studied as a way of
reasoning~\cite{yang2025vrbench,tong2025thinkingvideo,xu2025visualplanning,he2025diffthinker,zhu2026videorlvr}. Closest to us are two
studies of the generation process: the route through a maze is committed in the first denoising
steps~\cite{newman2026early}, and reasoning occurs across denoising steps in specialised middle layers whose
latents can be swapped~\cite{wang2026demystifying}. \take{We build on both: we locate the blocks that form the plan
by what each of them adds, test whether the answer is built on them, and then train them to do more
(\cref{sec:app-related-video}).}

\paragraph{Reading plans out of networks.} Probes~\cite{alain2016probes,hewitt2019probes,belinkov2022probing} have
found world models and plans in networks trained on games, mazes, chess and
Sokoban~\cite{li2023othello,ivanitskiy2023maze,spies2024mazeworld,jenner2024lookahead,taufeeque2024sokoban,bush2025planning,taufeeque2025pathchannels}. In language models, lenses read what a layer
is about to say~\cite{belrose2023tuned}, and the Jacobian lens finds a band of layers that acts as a global
workspace~\cite{gurnee2026workspace}. \take{We decode the working variables of a plan, the states of a search and
future motion, define the workspace by the gain of each block rather than by where a probe peaks, and carry the
Jacobian lens to video.}

\paragraph{More computation without more parameters.} Reusing layers in depth is an old route to more
computation~\cite{dehghani2019universal,graves2016act,banino2021pondernet}: recurrent networks learn algorithms that
extrapolate with more iterations~\cite{schwarzschild2021algorithm,bansal2022endtoend}, looped transformers execute
programs~\cite{giannou2023looped,yang2024looped,saunshi2025latent}, and language models trained with recurrent depth
scale their reasoning at test time~\cite{geiping2025recurrent,gao2026loopie}. Looping has reached
diffusion language models, image and video generators and world
models~\cite{lee2026loopeddlm,goyal2026elt,chng2026loopeddit,lu2026loopwm}. Closest to our loops are retrofits of
pretrained language models, which make a middle block recurrent with
training~\cite{mcleish2025retrofitting,park2026loopus} or at inference only~\cite{chen2026trainingfree}. Generators
are also scaled at inference by searching over noise and
samples~\cite{ma2025inference,liu2025videot1,yang2025vrbench,newman2026early,wang2026demystifying}, or given spare
tokens~\cite{darcet2024registers}. Looped diffusion transformers supervise intermediate predictions too~\cite{chng2026loopeddit}.
\take{We loop a window chosen by measurement inside a pretrained video generator, teach its passes the states of a
solver, and compare depth with width at equal compute.}

% Method in implicit STAR: each subsection opens with what the tool is for, then says what it does.
\section{Method}
\label{sec:method}

Our method follows the hypothesis in three moves: find the workspace, look inside it, and augment it. All three treat
the generator as a space with three coordinates in which a plan can form: \emph{depth} (the block $\ell$),
\emph{video time} (the latent frame $\tau$) and \emph{denoising time} (the call $t$).

\subsection{Video generators as reasoners}
\label{sec:setup}

% Shortened 2026-11-17 (user: "shorten 3.1 and 3.2"); longer version in git history (db36160).
We need generators that reason and whose reasoning we can check. Our main model is Wan2.2-TI2V-5B~\cite{wan2025wan}
(architecture in \cref{sec:app-protocols}). Fine-tuned on maze videos~\cite{zhu2026videorlvr}, it draws
the route from start to goal: this is our \emph{maze generator}. The same fine-tuning on Sudoku and Sokoban videos gives a Sudoku and a
Sokoban generator. As a second architecture, CogVideoX-5B~\cite{yang2024cogvideox} (42 blocks) fine-tuned on the same
mazes gives a second maze generator. For physical scenes we use
PhysInOne's~\cite{physinone2026} fine-tuned Wan and LTX-2.5~\cite{hacohen2026ltx2} (48 blocks), on PhysInOne and
Physics-IQ~\cite{motamed2025physicsiq} clips. Tasks and protocols are in \cref{fig:tasks} (\cref{sec:app-protocols}).

\subsection{Finding the workspace: decodability gain}
\label{sec:locate}

\begin{figure*}[t]
  \centering
  \includegraphics[width=\textwidth]{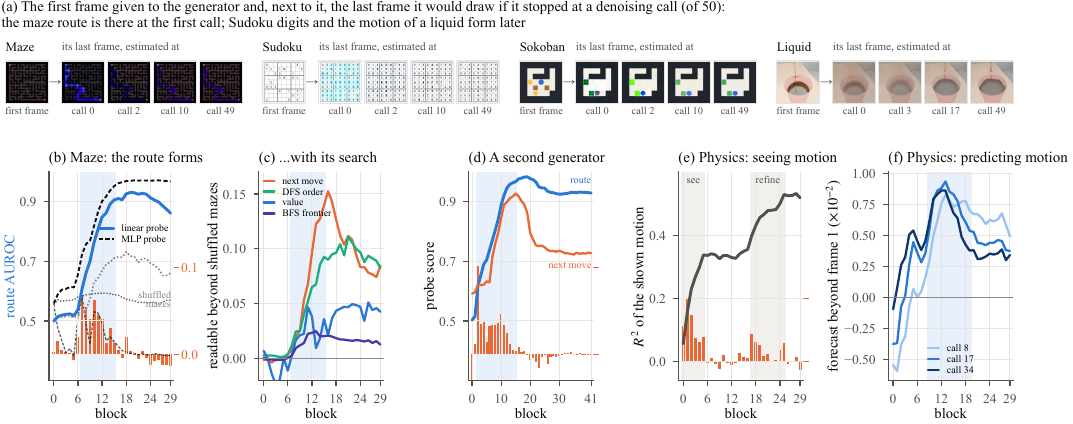}
  \caption{\textbf{Finding the reasoning workspace.} (a)~First frame and the generator's estimate of the last frame at four denoising calls (of 50), for a maze, a Sudoku, a Sokoban puzzle and a scene with liquid. (b)~The maze generator: route decodability by block at the first call (solid: linear
  probe; dashed: unprojected MLP; dotted: shuffled mazes; bars: linear gain per block; thin dashed line: MLP gain). (c)~Search variables, beyond shuffled mazes.
  (d)~CogVideoX: route AUROC and next-move accuracy. (e,f)~Wan: motion decodability for shown clips and for first-frame generation.
  Shaded: the workspace. The route forms in a middle band at the first call.}
  \label{fig:locate}
\end{figure*}

% Shortened 2026-11-17 (user: "shorten 3.1 and 3.2"); longer version in git history (db36160).
We measure what each block adds to distinguish blocks that \emph{form} a plan from those that only store it. A linear
probe~\cite{alain2016probes} for a planning variable $y$, fitted on the output of block $\ell$ and scored on held-out
problems, gives a decodability $s_\ell$ ($s_{-1}$ is the embedding), and the \emph{gain} of block $\ell$ is
\begin{equation}
\Delta_\ell = s_\ell - s_{\ell-1}.
\label{eq:gain}
\end{equation}
A block that only carries the plan has no gain; a block that computes on it has. The \emph{reasoning workspace} is
the contiguous band of blocks with the largest gains, not the block at which $s_\ell$ peaks (\cref{fig:locate}b). We
check it with an MLP probe on all channels and with interventions that need no probe.

\paragraph{What we decode.} For a maze with goal $g$, graph distance $d(s)$ and $N$ cells we decode, per cell,
whether it lies on the route, the next move at a junction, the value $\Vs(s)=d(s)/N$, and the states of algorithms
that compute it: the frontier of a goal-outward breadth-first search (BFS) after $k$ rounds,
\begin{equation}
V_k(s)=\begin{cases} d(s)/N, & d(s)\le k,\\ 1, & \text{otherwise},\end{cases}
\label{eq:bfs}
\end{equation}
which is also the $k$-th iterate of value iteration; further, the order in which a depth-first search visits the cells,
and the rounds of \emph{dead-end filling}, an algorithm that fills every dead end of the maze, one cell per round,
until only the route is left. The value function makes these probes a reading of the \emph{reasoning} rather than of the answer.
The video paints one route, but $\Vs$ gives every cell, also the dead ends that are never painted, its distance to the
goal, and so the best move from \emph{every} cell: the whole optimal plan; the iterates $V_k$ are
the intermediate states of a search for it. Each probe is checked against a null probe (\cref{sec:app-where}).
In physical videos the plan is the future motion: per token, the displacement of tracked
points~\cite{karaev2024cotracker3} during its latent frame, read in two runs (\cref{fig:physmethod}). Under
\emph{teacher forcing} the network denoises the real clip, so the motion is \emph{shown}; in the \emph{generation run}
it sees only the first frame and must \emph{predict} the motion, and we score what a block adds beyond the first frame's
appearance. We also read object velocity and the next step of tracked points, and the meaning of the motion through
the dynamic concepts and the quiz of \cref{sec:inside} (\cref{sec:app-where-phys,sec:app-read}). Finally, at every
call we decode the network's own clean-video estimate $\xhat=x_t-\sigma_t v_\theta$ and check it as if it were the
answer.

\subsection{Looking inside the workspace}
\label{sec:inside}

% Rewritten 2026-11-16 (user: "3.3 needs an update on what we do, maybe a bit more technical, but keep the size of
% it") and adjusted 2026-11-17 to the rewrite of Sec. 4.2 (user: "the method section 3.3 has to be adjusted
% accordingly"): one tool per paragraph of Sec. 4.2 (lens, quiz, exchanging and silencing). The dose and the lens
% push (sec:app-write) and the operator test with the memory across calls (sec:app-how) are described in the
% supplement, where their experiments now are. Earlier versions: git history (eac8b22, 90b2153, 99122c8, 0ff2d88).
% Symbols are kept apart from Secs. 3.4 and 3.5: h_out (not h_L, since L_0 are the problem frames there).
Having found the workspace, we ask what it holds, whether it infers what it was not shown, and whether the answer is
built on what it holds (\cref{fig:ws-method}); $h_\ell$ are the tokens after block $\ell$ at one denoising call and
$h_{\mathrm{out}}$ the output head's input.

\paragraph{A vocabulary and a lens.} A video generator has no
vocabulary, so we give it one: 256 \emph{dynamic concepts}, statements about a window of a physical video
(\emph{something is rolling}, \emph{two objects collide}) scored by a vision--language model (\cref{fig:vocab} in \cref{sec:app-read}). A \emph{readout} $U$, a linear map fitted
by ridge regression (least squares with an $L_2$ penalty), predicts these scores from $h_{\mathrm{out}}$ averaged
over the window's tokens. $U$ is fitted only on the last state; to read an earlier block $\ell$ with it, the Jacobian
lens of language models~\cite{gurnee2026workspace} first maps the block's state to the last state, linearly, with
the average Jacobian of the network above it,
\begin{equation}
\hat c_\ell=U\,J_\ell\,h_\ell,\qquad J_\ell=\mathbb{E}\Big[\tfrac{\partial h_{\mathrm{out}}}{\partial h_\ell}\Big],
\label{eq:jlens}
\end{equation}
so that all blocks are read in the same words. A row $u_j$ of $U$ applied to single tokens gives a statement's
label map; for mazes, $U$ reads the route painted in a token. 

\paragraph{A quiz.} To tell inference from
perception we give the generator the first one, three or five latent frames of a real clip, leave the rest as pure
noise and run one forward pass. A per-token readout, fitted on training clips and scored on unseen ones, must then tell where a tracked object \emph{will} be: we compare the
patches it will newly cover with their \emph{mirrors}, the patches at the same distance on the other side of the
object, which it never covers. Both are equally near the object and equally empty now, so a state that only knows
where the object \emph{is} cannot tell them apart; the score is the AUC of this comparison, 0.5 at chance.

\paragraph{Exchanging and silencing.} To see whether an answer is built on the workspace, we need an answer that
takes two hops: a maze with four exits of which one can be reached, and a video that must end with this exit marked.
A \emph{donor} and a \emph{recipient} are two such mazes, generated from the same noise, in which one opened and one
closed wall make a different exit the reachable one. At a block $\ell$, on the tokens $S$ of the frames in which the
route is sketched and at every denoising call, we overwrite the recipient's state with the donor's,
$h_\ell[S]\leftarrow h_\ell^{\mathrm{don}}[S]$, and count how often the recipient's video marks the donor's exit. The
block is chosen on 40 pairs and tested on 100 others, against a donor with the same exit and against the same
exchange at a later block. To ask whether blocks $a$ to $b$ are \emph{needed}, we silence them: what they add for
this maze is replaced by what they add on average for other mazes,
$h_b\leftarrow h_{a-1}+(\bar h_b-\bar h_{a-1})$, once for a route that must be found and once for a route that is
already drawn in the first frame.

\subsection{Giving the workspace more compute}
\label{sec:augment}

If the workspace is where the plan is made, giving it the ability to do more computation should help to unroll better plans. We explore two ways to
add compute. 

\paragraph{More loops (depth).} We split the blocks into a prefix, a window $W$ and a suffix, and run the window
$R$ times at the first denoising calls; we call each run of the window a \emph{pass}, $r=1,\dots,R$,
\begin{equation}
[\,\cdot\,, M_r, \,\cdot\,]=W\big([L_0, M_{r-1}, A_0];\,c_R,t\big),
\label{eq:loop}
\end{equation}
by carrying only the middle frames $M$ from pass to pass and resetting the problem frames $L$ and answer frames $A$, so
that the network thinks in the middle of the video and renders at its ends. A budget token $c_R$ tells the window how
many passes it will get. The loop is used \emph{frozen}, or \emph{trained} for 4,000 updates with the generator's own
loss. 

\paragraph{More tokens (width).} Inside the window we give every middle frame more tokens, by resampling its
$15{\times}15$ grid to $m{\times}m$ or by inserting learned register tokens, or we give the window more frames, by
resampling its $k$ frames to $\mathrm{round}(\alpha k)$ and removing the copies at the exit. Generating the whole
video at a higher resolution is the reference.

\subsection{Distilling an algorithm into the workspace}
\label{sec:distill}

A loop has passes, and each pass can be taught one part of an algorithm. Take BFS on a maze whose search needs
$\nx$ rounds. After pass $r$ a linear head reads a value $\widehat V_r(s)$ for every cell from the carried frames, and
we train it to match $V_{k_r}$ of \cref{eq:bfs}, the values after $k_r=\lceil r\,\nx/R\rceil$ BFS rounds, alongside
the generator's own loss,
\begin{equation}
\mathcal L=\mathcal L_{\mathrm{flow}}+\lambda\,\tfrac{1}{R}\sum_{r=1}^{R}\big\|\widehat V_{r}-V_{k_r}\big\|^2,
\label{eq:loss}
\end{equation}
The $R$ passes thus split the $\nx$ rounds of the search evenly between them (with $R=8$ and $\nx=24$, each pass
adds three rounds), and the target for the last pass is the full value function. For Sudoku the steps are the candidate sets of a constraint-propagation solver, for Sokoban the values of
the legal pushes. The same idea teaches added tokens: every added frame is supervised with one step (a BFS round, or
the motion of its own interval) or with an end state.

\paragraph{Evaluation.} A maze counts as solved when the drawn route connects start and goal through open passages;
Sudoku is scored by correct blank cells, Sokoban by legal solutions, physical
videos by Physics-IQ (\cref{sec:app-protocols}).

% Experiments. Implicit STAR at every level: the section follows the three moves of the method; every paragraph
% opens with what the experiment is meant to show, says what we do, gives the result, and closes on one sentence
% (\take: blue italic). Results that go against the story are \against (red).
% Numbers are \V{key} from this draft's results.md; caveats live in the supplement.
\section{Experiments}
\label{sec:experiments}

The experiments follow the three moves of the method. We find the workspace in puzzle and physics generators
(\cref{sec:exp-where}), look inside it (\cref{sec:exp-inside}), give it more compute (\cref{sec:exp-compute}) and
distill algorithms into it (\cref{sec:exp-distill}). Puzzles and physical videos are treated side by side. The corresponding
sections in the supplement give the full methods and additional experiments
(\cref{sec:app-where,sec:app-inside,sec:app-compute,sec:app-distill}). Unless
noted, mazes are fresh grids of $7{\times}7$ to $25{\times}25$ cells, 200 per test set.

% =====================================================================================================================
\subsection{Where do video generators reason?}
\label{sec:exp-where}

% Figure of Sec. 4.2 on reading (built out 2026-11-16 from the earlier blank dummy; scripts/make_figures_inside.py):
% the Jacobian lens and the dynamic-concept readout. Still marked as a placeholder for the final design.
% 2026-11-17 (user: "take only part (a) from figure 4 and place it next to figure 3 to save space"; the one combined
% figure in_speaks_swap was not liked; then: "take the two original ones, maybe scale up the text so i can put them
% next to each other in subfigures"): two JavaScript figures in their original compositions, redrawn at subfigure
% size so that their labels print at about 5.5 pt: sites/paper-figures/figs/in_speaks_sub.js (760 x 385 units, panels
% (a)-(c)) and figs/in_swap_sub.js (304 x 385, "Exchange the plan", panel letter (d): switch LETTER in the file).
% Widths 0.70 and 0.28 of the text width give both the same height. The panel letters are inside the graphics, so the
% subfigures carry no captions of their own. The full swap figure (fig:swap) is in the supplement, sec:app-swap.
\begin{figure*}[t]
  \centering
  \begin{subfigure}[b]{0.70\textwidth}
    \centering
    \includegraphics[width=\linewidth]{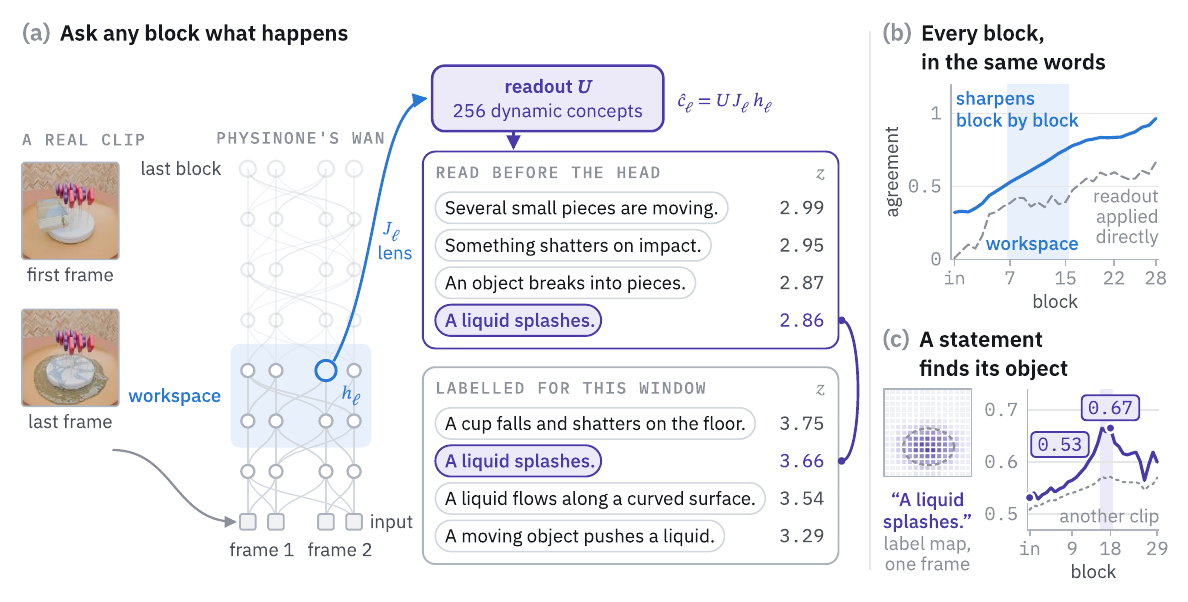}
  \end{subfigure}\hfill
  \begin{subfigure}[b]{0.28\textwidth}
    \centering
    \includegraphics[width=\linewidth]{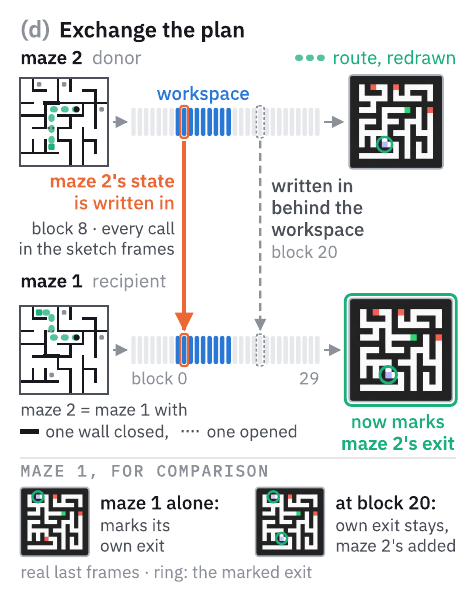}
  \end{subfigure}
  \caption{\textbf{The workspace describes dynamics.} (a)~In PhysInOne's Wan, we carry the state of a block with
  the Jacobian lens to a readout of 256 dynamic concepts and compare its top statements with those labelled for the
  window. (b)~Agreement of each block's reading with the end of the denoising call, through the lens and directly.
  (c)~Whether a statement's label map lies on its object, by block. The reading sharpens through the workspace.
  (d)~Exchanging the plan of a maze generator: the state of maze 2 is written into the run of maze 1 at block 8
  (workspace) or 20 (behind it); last frames of the videos (green: start, red: exits), rings on the marked exits. Results: \cref{fig:swap}.}
  \label{fig:inside}
\end{figure*}

% Sec. 4.1 shortened 2026-11-17 (user: "shorten section 4.1, refer that this reproduces the results (or something
% similar) from the Demystifying paper"), with the probes of the review revision: the full-width MLP on all 3,072
% channels (reports/2026-11-17_cvpr_review_probe.md) replaces the earlier MLP on 128 projected channels. It reads the
% route better at every depth (0.656 after block 6), so the text no longer says that nothing is readable before
% block 7; what holds for both probes is that the largest gain is at block 7 and that most of the gain is in the band.
\paragraph{The plan forms in a middle band.} Where does a maze generator make its plan? We read the route from the
output of every block at the first denoising call, on 105 held-out mazes (\cref{sec:locate}). A linear probe reads
it at an AUROC of \V{review.probe.ridge-block6} after block 6 and \V{review.probe.ridge-block15} after block 15: the
gains mark out a band, blocks 7--15, a third of the network (\cref{fig:locate}b). An MLP probe on all channels reads
more at every depth, and its largest gain is at the same block; \V{review.probe.mlp-band-share}\% of its route gain
falls in the band. The plan made there is a real one: decoded into frames, the generator's clean-video estimate
$\xhat$ at the first call shows a valid route on 192 of the 315 primary mazes (\V{exp.plan-visible.valid-route}\%)
(\cref{fig:locate}a). CogVideoX fine-tuned on the same mazes shows the same picture:
\V{exp.band-second.band-replicates} of 9 probe cells (a planning variable at one denoising call, fixed in advance)
peak in its middle blocks (\cref{fig:locate}d,
\cref{sec:app-where}). This reproduces,
for planning variables and in two architectures, what \citet{wang2026demystifying} report for video reasoning at
large: it occurs across denoising steps, and the middle layers do the key work. \take{At the first denoising step,
the route forms in a band of middle blocks: this band is the reasoning workspace.}

\paragraph{The steps of a search form there too.} A route could be drawn without being searched for, so we also
decode what a planner computes on the way: the value function, which gives every cell its distance to the goal,
also in the dead ends the video never paints; the frontier of a breadth-first search (\cref{eq:bfs}); the visiting
order of a depth-first search; and the next move at a junction. Their raw scores peak
between blocks 12 and 16 (\cref{fig:locateapp}c). The MLP probe reads the distance to the goal even off the route
(\V{review.secondary.offroute-band-gain} in rank correlation gained across the band; \cref{sec:app-where}), and the
maze model released by~\citet{zhu2026videorlvr} shows the same (\cref{fig:locateapp}). \take{The workspace holds
not only the answer but the whole plan: the best move from every cell, and the quantities a search computes to
reach it.}

% 2026-11-16: the writing (transplant) experiment moved from this paragraph to Sec. 4.2, "The generator obeys it".
% "The band recurs" paragraph removed 2026-11-17 (user); its CogVideoX result is now one sentence in "The plan forms
% in a middle band", and the learned-band result (scratch model, original generator) is in sec:app-where.
% =====================================================================================================================
% Rewritten 2026-11-17 (user: Sec. 4.2 had no red line; "focus on one main experiment with good results"; plan agreed
% in the chat, then "yes rewrite based on that plan"). The red line: a band reasons if (1) it holds more than the
% picture (lens, dynamic concepts), (2) it knows what the input does not show (the quiz), (3) the answer is built on
% what it holds (the main experiment: the two-hop swap) and (4) no answer is found without it (silencing).
% Moved to the supplement: the wall-opened transplant, the LTX doses and the lens push (sec:app-write), the operator
% test and the memory across calls (sec:app-how), and the earlier Fig. 4 (fig:plan, now in sec:app-swap).
% The text before this rewrite is commit 0ff2d88; the one before that is in
% ../paper_cvpr2027_backups/2026-11-16_0035_before_inside_rewrite/.
% The sentence on questions rests on the full summary of analysis 4 (100 families, 97 counted; registered reading
% shared_plan, all 12 cross pairs; reports/2026-11-14_maze_two_hop_exit.md); keys cvpr.inside.reuse.*.
\subsection{What happens inside the workspace?}
\label{sec:exp-inside}

\begin{figure*}[t]
  \centering
  \includegraphics[width=\textwidth]{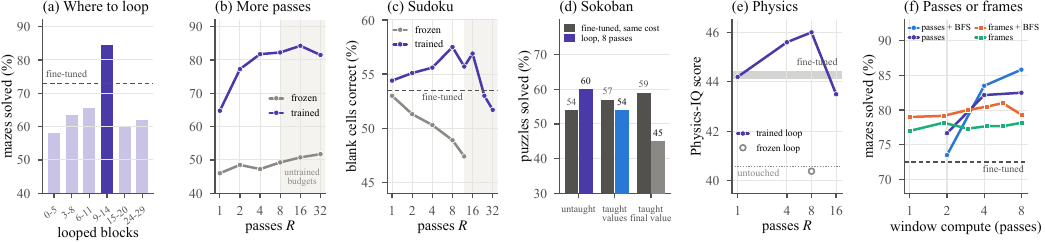}
  \caption{\textbf{More compute for the workspace.} (a)~Six maze windows at eight passes in the original
  single-seed sweep (4,000 updates). The dashed line marks fine-tuning. (b)~Frozen and trained (untaught) loops,
  averaged over seeds 2 and 3 on the same 200 mazes. \Cref{tab:passes}a adds seed 1 at eight passes.
  (c)~Sudoku test accuracy on blank cells. The frozen loop at one pass is the unchanged generator.
  (d)~Each Sokoban loop has its own training-time-matched baseline. (e)~LTX-2.5 on Physics-IQ.
  (f)~Mazes at matched window compute. Shading marks pass budgets unseen in training.}
  \label{fig:loop}
\end{figure*}

A band in which a plan becomes decodable is promising. To call what happens there \emph{reasoning}, we ask four
things of it, each harder than the last: that it holds more than the picture, that it knows what the input does not
show, that the answer is built on what it holds, and that without it no answer is found.

\paragraph{The workspace describes dynamics.} The J-space of a language model can be read in
words~\cite{gurnee2026workspace}. Can that of a video model too? We show PhysInOne's Wan real clips and fit a readout from its state to
256 \emph{dynamic concepts}, plain statements about what happens in a window of the video: \emph{something is
rolling}, \emph{two objects collide}, \emph{a liquid splashes}. The Jacobian lens of \cref{eq:jlens} then carries
the state of any block to this readout (\cref{fig:inside}a). The state turns out to be far more informative than the
picture (\cref{fig:vocab}, \cref{fig:inside}a): \V{pi.read.dynamic-readable} of the 256 statements can be read from it, at an $R^2$ of
\V{pi.read.dynamic-state} where the video the model has drawn so far gives \V{pi.read.dynamic-estimate}, and the
advantage holds for readouts of equal width (\cref{sec:app-read}). Through the
lens the reading sharpens block by block (\cref{fig:inside}b), and in the middle of the network a statement finds the object it is about:
its label map is at chance at the input (AUC \V{pi.loc.input}) and sharpest at blocks 16--18 (\V{pi.loc.peak};
\cref{fig:inside}c, \cref{sec:app-physinside}). \take{The workspace can be read, and what it describes is dynamics: what moves, how, and
what it interacts with.}

\paragraph{It infers what is hidden.} Reading could be mere perception; reasoning means working out what
the input does not contain. In mazes the route is there at the first call, before anything is drawn
(\cref{sec:exp-where}). In physical scenes, Wan encodes observed motion in two bursts. When given
only the first frame and caption, its forecast of future motion first clears our threshold at sampled call~8
(\cref{fig:locate}e,f). For
physics we also set the generator a quiz (\cref{fig:ws-infer}a, \cref{sec:inside}). It sees the first frames of a
real clip, the future frames are pure noise, and after a single forward pass we ask the tokens of a future frame where
the object \emph{will be}, scored so that knowing where it is now earns nothing. We can read the object's current position from
block 2 onward. With five context frames and a five-frame horizon, the block-17 readout predicts its future
position with an AUC of \V{review.physics.model} (\cref{fig:ws-infer}c). Keeping the object in place scores
\V{review.physics.persistence}. Extrapolating its last velocity scores \V{review.physics.constant-velocity},
using object masks and past positions from the simulator.
The best readout across blocks reaches \V{cvpr.inside.quiz.k1} with one context frame and
\V{cvpr.inside.quiz.k5} with five.
\take{Seeing the object move improves the forecast, although simple extrapolation with simulator data is more accurate.}

% Floats are defined ahead of their text so that they land on its page, in the order in which they are cited:
% compute (column) and the two tables (passes: column; tokens: page-wide) after the paragraph "Without it, nothing is
% found" (moved 2026-11-17: defined here, Fig. 5 left the left column of page 7 empty); distill at the start of Sec. 4.3.
% The table bodies are generated from results.md by scripts/make_tables.py (`make tables`); do not edit tables/*.tex.

% The main experiment (reports/2026-11-14_maze_two_hop_exit.md, "Results of the F-route analyses": registered reading
% two_hop_swap_confirmed). Not claimed: an order of two stages along depth (its registered reading is no_order_shown).
% Block 20 (corrected 2026-11-17 after the session "figures" tabulated the marked exits of the 100 pairs): the 8 % are
% videos that mark the donor's exit AND ONLY IT. The recipient's own exit stays marked in 88 of 100, in 70 of them
% together with the donor's. So do not write that the late swap leaves the answer alone or that the exit is "not read
% off the canvas": written in late, the donor's route adds its exit; it does not remove the recipient's own.
% The physics sentence is the dose experiment of sec:app-write (LTX-2.5), kept as a pointer.
\paragraph{The answer is built on its plan.} An inference that nothing uses would be idle: reasoning means that an
answer rests on it. So we pose a puzzle that takes two hops: a maze with four exits of which only one can be reached,
and a video that must end with this exit marked (\cref{fig:inside}d). Asked for the exit directly, a generator guesses
(\V{cvpr.inside.twohop.direct}\% right). Allowed to sketch the route in the middle of the video and let it fade, it
marks the right exit in \V{cvpr.inside.twohop.route}\% of fresh mazes. Does this answer hang on the plan in the
workspace? We exchange the plan, in a similar fashion to the latent swaps with which \citet{wang2026demystifying}
change a video model's answer, but at the block where the plan forms. For pairs of mazes in which one opened and one closed wall make another exit the
reachable one, we write the workspace state of one maze into the run of the other, at block 8, in the frames where
the route is sketched. The generator now marks the \emph{other} maze's exit, and only it, in \V{cvpr.inside.twohop.swap}\% of 100
held-out pairs, against \V{cvpr.inside.twohop.swap-neutral}\% when the donor is a maze with the same exit; its own
exit survives in \V{cvpr.inside.twohop.swap-own}\% (\cref{fig:swap}b; all controls in \cref{sec:app-swap}). Nor is the plan tied to its question. In a generator that answers four questions about a maze (mark
the exit, draw the route, walk an agent along it, fill the reachable region), a state formed under one question and written into a
run that answers another carries the other maze's answer over in
\V{cvpr.inside.reuse.cross-lo}--\V{cvpr.inside.reuse.cross-hi}\% of the cases, for all \V{cvpr.inside.reuse.pairs}
pairs of questions, against at most \V{cvpr.inside.reuse.neutral-max}\% for a neutral donor (\cref{fig:swap}c).
\take{Exchange the plan in the workspace and the answer is exchanged with it: the generator answers from the plan it
holds there.}

% Given or found (reports/2026-11-16_maze_given_or_found.md, Part 1, stage 1: registered reading needed_to_find).
% The blocks before the workspace matter for finding too (31.3 % found), hence the sentence on them; do not write
% that only the workspace is needed. Dose, window scan and the trace-or-solve control: sec:app-need.
% Trace or solve (Part 2, first half, read 2026-11-17 00:41, not a reading yet, likely `mixed`): with the workspace
% silenced that model can neither solve (0.7 %) nor ink a faint sketch of the route (0.7 %). So the workspace is needed
% whenever a route has to be drawn anew, not only when it has to be found. Do NOT write that the generator "can still
% draw a route it is given" or that it loses "only the ability to find": keeping a drawn route is what survives.
\paragraph{Without it, nothing is found.} The answer follows the plan in the workspace; is the plan also
\emph{made} there? We give the ordinary maze generator every maze twice: once as usual, so that it has to
\emph{find} the route, and once with the route already drawn in the first frame, so that it only has to \emph{keep}
it. Then we silence its workspace, replacing what blocks 7--15 add for this maze by what they add on average for
other mazes. Intact, the generator solves \V{cvpr.app.gof.intact-found}\% of 150 fresh mazes. Silenced, it solves
none, yet it keeps a given route in \V{cvpr.app.gof.ws-given-count} of them (\cref{fig:swap}d): the maze stays on
screen and a route is still drawn, but a short one that leads nowhere. The blocks before the workspace serve the
search as well, to a smaller degree, and they too leave a given route alone (\cref{sec:app-need}). \take{Without
its workspace the generator still sees the maze and keeps a route that is already there; a route of its own it no
longer makes.}

\begin{figure}[t]
  \centering
  \includegraphics[width=\columnwidth]{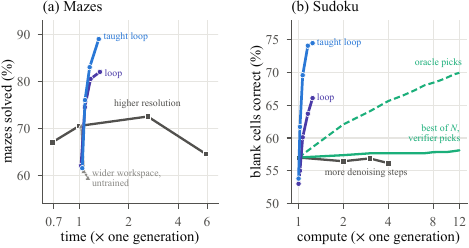}  % back to full column width (user, 2026-11-16)
  \caption{\textbf{Where should extra inference compute go?} Accuracy against inference cost (one fine-tuned
  generation = 1). (a)~Mazes: resolution and untrained width against loops. (b)~Sudoku: denoising steps and sample
  selection against loops.}
  \label{fig:compute}
\end{figure}

\begin{table}[t]
  \centering
  \footnotesize
  \setlength{\tabcolsep}{4pt}
  \caption{\textbf{Loops and lessons on mazes.} Mazes solved (\%) at eight passes. (a)~Workspace loop
  (blocks 9--14) on 200 shared mazes. Trained models use three training seeds. The frozen loop uses
  three evaluation runs and the base model uses two.
  (b)~Supervision targets (blocks 6--11; 60 harder mazes). Brackets: 95\% intervals; bold: best.}
  \label{tab:passes}
  % Generated by scripts/make_tables.py from results.md.
% Do not edit: change results.md and run `make tables`. Captions are in sec/4_experiments.tex.
\begin{tabular*}{\columnwidth}{@{\extracolsep{\fill}}lcccc@{}}
\toprule
\multicolumn{5}{@{}l}{\textbf{(a) Looping the workspace}} \\
\midrule
Base model, no loop & \multicolumn{4}{r}{46.0 {\scriptsize [41.2, 50.9]}} \\
Fine-tuned, same updates & \multicolumn{4}{r}{72.5 {\scriptsize [68.8, 75.9]}} \\
Frozen loop & \multicolumn{4}{r}{49.3 {\scriptsize [45.3, 53.3]}} \\
Trained loop & \multicolumn{4}{r}{82.5 {\scriptsize [79.3, 85.3]}} \\
Fine-tuned, cost of the taught loop & \multicolumn{4}{r}{67.7 {\scriptsize [63.8, 71.3]}} \\
Loop taught BFS steps & \multicolumn{4}{r}{\textbf{85.8 {\scriptsize [82.8, 88.4]}}} \\
\midrule
\multicolumn{5}{@{}l}{\textbf{(b) What the passes are taught}} \\
\midrule
True BFS stages & \multicolumn{4}{r}{\textbf{85.0 {\scriptsize [73.9, 91.9]}}} \\
Same values, random order & \multicolumn{4}{r}{76.7 {\scriptsize [64.6, 85.6]}} \\
Stages shuffled & \multicolumn{4}{r}{70.0 {\scriptsize [57.5, 80.1]}} \\
Smooth blend, start to end & \multicolumn{4}{r}{58.3 {\scriptsize [45.7, 69.9]}} \\
Fine-tuned, same training time & \multicolumn{4}{r}{53.3 {\scriptsize [40.9, 65.4]}} \\
\review{Untaught loop} & \multicolumn{4}{r}{\review{58.3 {\scriptsize [45.7, 69.9]}}} \\
\bottomrule
\end{tabular*}

\end{table}

\begin{table*}[t]
  \centering
  \footnotesize
  \setlength{\tabcolsep}{3.2pt}
  \caption{\textbf{More tokens.} (a)~Tokens per middle frame inside blocks 9--14 (200 deep mazes); loop rows: training
  seed 1 on this test set (\cref{tab:passes}a pools three seeds on a different set). (b)~Whole-video resolution.
  (c)~Physics-IQ by frames in the window. (d)~Added-frame targets against cost-matched fine-tuning (mazes at
  $\alpha=4$; LTX-2.5 in Physics-IQ points). Brackets: 95\% intervals.}
  \label{tab:tokens}
  % Generated by scripts/make_tables.py from results.md.
% Do not edit: change results.md and run `make tables`. Captions are in sec/4_experiments.tex.
\begin{minipage}[t]{0.55\textwidth}\vspace{0pt}\raggedright
\textbf{(a) More tokens per frame.} Deep mazes solved (\%), by tokens per middle frame\par\vspace{2pt}
\begin{tabular*}{\linewidth}{@{\extracolsep{\fill}}lccccccc@{}}
\toprule
 & $8^2$ & $11^2$ & $15^2$ & $18^2$ & $21^2$ & $30^2$ & $36^2$ \\
\midrule
Fine-tuned, width untrained & 64.0 & -- & 70.5 & -- & 61.0 & 59.5 & -- \\
Base model, width untrained & 42.5 & -- & 47.5 & -- & 41.5 & 43.5 & -- \\
Trained for any width & \textbf{68.0} & 70.7 & 72.5 & 75.4 & \textbf{73.8} & \textbf{73.5} & 72.0 \\
Trained at $30^2$ tokens & -- & -- & -- & -- & -- & 73.2 & -- \\
Trained at the native width & -- & -- & 71.5 & -- & -- & -- & -- \\
\midrule
Trained loop, 8 passes & -- & -- & 82.0 & -- & -- & -- & -- \\
Loop taught BFS steps, 8 passes & -- & -- & \textbf{89.0} & -- & -- & -- & -- \\
\bottomrule
\end{tabular*}
\par\vspace{6pt}
\textbf{(c) More frames, physical video.} Physics-IQ score by frames in the window\par\vspace{2pt}
\begin{tabular*}{\linewidth}{@{\extracolsep{\fill}}lcccccc@{}}
\toprule
 & $\times\tfrac12$ & $\times1$ & $\times2$ & $\times4$ & fine-tuned & untouched \\
\midrule
Widened window & 43.0 & 44.1 & \textbf{44.9} & 44.5 & 44.3 & 40.6 \\
\bottomrule
\end{tabular*}
\end{minipage}\hfill
\begin{minipage}[t]{0.41\textwidth}\vspace{0pt}\raggedright
\textbf{(b) Higher resolution of the whole video.} Mazes solved (\%)\par\vspace{2pt}
\begin{tabular*}{\linewidth}{@{\extracolsep{\fill}}lcc@{}}
\toprule
pixels (time) & largest mazes & deep mazes \\
\midrule
384 (0.7$\times$) & -- & 67.0 {\scriptsize [60.5, 73.5]} \\
480 (1$\times$) & 83.0 {\scriptsize [77.5, 88.0]} & 70.5 {\scriptsize [64.0, 76.5]} \\
704 (2.6$\times$) & \textbf{98.5 {\scriptsize [96.5, 100.0]}} & \textbf{72.5 {\scriptsize [66.0, 78.5]}} \\
960 (5.9$\times$) & 95.5 {\scriptsize [92.5, 98.0]} & 64.5 {\scriptsize [58.0, 71.0]} \\
\bottomrule
\end{tabular*}
\par\vspace{6pt}
\textbf{(d) Teaching the added frames.} Points over fine-tuning of the same cost\par\vspace{2pt}
\begin{tabular*}{\linewidth}{@{\extracolsep{\fill}}lr@{}}
\toprule
Mazes: no target & $+5.0$ {\scriptsize [$+1.5$, $+8.7$]} \\
Mazes: one BFS round per frame & \review{\textbf{$+7.0$ {\scriptsize [$+3.5$, $+10.5$]}}} \\
Mazes: BFS rounds over no target & \review{$+2.8$ {\scriptsize [$-0.3$, $+6.2$]}} \\
LTX-2.5: own motion & $+1.4$ {\scriptsize [$+0.2$, $+3.0$]} \\
LTX-2.5: steps to the end & \textbf{$+3.7$ {\scriptsize [$+0.7$, $+5.6$]}} \\
LTX-2.5: end state & $+0.2$ {\scriptsize [$-0.4$, $+2.1$]} \\
\bottomrule
\end{tabular*}
\end{minipage}

\end{table*}

% How the workspace thinks (operator test, memory across calls) is in the supplement, sec:app-how (user, 2026-11-17:
% "for sake of space ... move 'How it thinks' to the appendix as well as its part from the method section"). These
% two sentences are the bridge to Secs. 4.3 and 4.4.
How the workspace reaches its plan we leave to the supplement (\cref{sec:app-how}).

% =====================================================================================================================
\subsection{More compute for the workspace}
\label{sec:exp-compute}

\begin{figure}[t]
  \centering
  \includegraphics[width=\columnwidth]{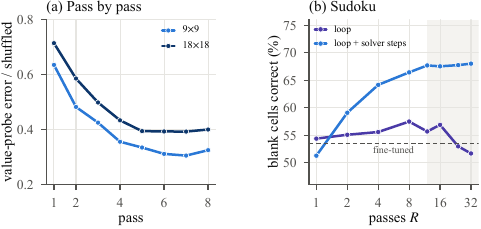}
  \caption{\textbf{Distilling an algorithm.} (a)~Value-probe error after each BFS-taught pass, two maze sizes, relative to a probe fitted on shuffled labels.
  (b)~Blank-cell accuracy of Sudoku loops with and without solver supervision.}
  \label{fig:distill}
\end{figure}

\paragraph{Compute elsewhere.} If plans are made in the workspace, compute spent elsewhere should buy little. We
test this first, with the usual ways of scaling a generator at inference~\cite{ma2025inference}: the fine-tuned model
gets more denoising steps, more samples to choose from, a higher resolution, or a wider workspace it was not trained
for (\cref{fig:compute}). On Sudoku, four times the denoising steps leave the model at
\V{exp.teaching-across.denoising-steps}--\V{exp.teaching-across.denoising-steps-to}\% of blank cells, and the best of
twelve samples reaches \V{exp.teaching-across.twelve-samples}\% when a verifier picks it. On mazes, a resolution that
costs \V{exp.widening-workspace.cohort-unchanged-3} times the generation time gives only a small point gain on deep mazes (\cref{tab:tokens}b), while
an untrained wider workspace loses accuracy. With a quarter more compute, a taught loop trained for 10,000 updates
(\cref{sec:app-distill}) passes even the oracle-picked best of twelve samples
(\V{exp.teaching-across.twelve-passes}\% vs.\ \V{exp.teaching-across.verifier-picks}\%; fine-tuning:
\V{exp.teaching-across.taught-untaught}\%). Compute can also be spent inside one call:
\citet{wang2026demystifying} average the hidden states of three noise seeds at the first denoising call. On the mazes
of \cref{tab:passes}a (training seed 1), both their range (blocks 20--29) and ours (7--15) solve
\V{review.ensfinal.workspace}\%, compared with \V{cvpr.ens.native}\% for ordinary generation.
The untaught and taught loops solve \V{cvpr.ens.untaught}\% and \V{review.ensfinal.taught}\%, respectively
(\cref{sec:app-compute}). \take{Averaging noise seeds changes little on these mazes. Repeating the trained
blocks yields a larger gain at a higher inference cost.}

\paragraph{More passes.} We repeat six blocks of the maze generator, carrying the middle frames
between passes (\cref{eq:loop}). With frozen weights, eight passes solve
\V{review.supp.base-seeds23-frozen}\% of mazes versus \V{cvpr.loop.base-model}\% for one pass
on the same two runs (\cref{fig:loop}b). After 4,000 updates without solver targets,
the loop solves \V{exp.looping-teaching.frozen-loop}\% across three seeds (\cref{tab:passes}a).
The loop fully trains blocks 9--14, while fine-tuning fully trains blocks 6--11.

In the original single-seed sweep on 200 deep mazes, blocks 9--14 scored highest
(\V{exp.loop.native-sft}\% versus \V{exp.loop.native-sft-2}\% for fine-tuning, \cref{fig:loop}a).
In a separate two-seed sweep at 2,550 updates, blocks 6--11 scored \V{review.place.r8-w6-11}\% and
9--14 scored \V{review.place.r8-w9-14}\%. The paired difference was
$\V{review.place.w6-11-minus-w9-14}$ points
[$\V{review.place.w6-11-minus-w9-14-lo}$, $\V{review.place.w6-11-minus-w9-14-hi}$]
(\cref{tab:new-placement}). The best placement remains uncertain.
Re-initialising the window before training in another run reduced the solve rate from
\V{exp.workspace.drops-success}\% to \V{exp.workspace.drops-success-2}\%.
\take{Both leading windows overlap the workspace, and the loop benefits from pretrained weights.}

% "Beyond mazes" (2026-11-17, with the review revision): the sentence on the loop in the located band of PhysInOne's
% Wan and the Game-of-Life loops are out of the paper. Their numbers in the earlier draft were not measurements, and the
% measured outcomes (reports/2026-11-08_physinone_wan_loops_alpha.md: the loop matches fine-tuning;
% reports/2026-11-13_ca_loop_dfm_continuation.md: no exact board from eight generations on) are not reported either.
\paragraph{Beyond mazes.} Does the loop carry to other tasks? We train the same kind of loop on a Sudoku generator,
on a Sokoban generator and, for physical videos, on LTX-2.5. On Sudoku the trained loop gains up to eight passes, to
\V{cvpr.sudoku.untaught-r8}\% of blank cells against \V{cvpr.sudoku.ft-line}\% for fine-tuning (\cref{fig:loop}c).
On 100 ordinary Sokoban puzzles, the untaught, staged and final-target loops solve
\V{exp.teaching-across.loop-solves}\%, \V{preprint.sokoban-staged}\% and \V{review.supp.sokoban-final-loop}\%.
Their respective training-time-matched baselines solve \V{review.supp.sokoban-ft-untaught}\%,
\V{review.supp.sokoban-ft-staged}\% and \V{review.supp.sokoban-ft-final}\% (\cref{fig:loop}d).
On Physics-IQ the loop peaks at eight passes, \V{cvpr.physics.over-ft} points above fine-tuning
(\cref{fig:loop}e, \cref{sec:app-compute}).
\take{The effect of teaching the loop varies by task. On Sokoban the untaught loop scores highest.}

\paragraph{More tokens.} A workspace can also grow in width. We give the workspace of the maze generator more tokens per frame,
or more frames, and compare with passes at the same compute (\cref{sec:augment}). Trained at $30{\times}30$ tokens, the workspace solves \V{cvpr.tokens.current.width-trained}\% of mazes
against \V{cvpr.tokens.current.native-trained}\% for its native-width twin. A model trained for any width peaks at
\V{cvpr.tokens.current.dial-peak}\% at $18^2$ tokens, then declines to \V{cvpr.tokens.current.dial-widest}\% at $36^2$
(\cref{tab:tokens}a). Both remain below the trained loop on the same mazes (\V{cvpr.tokens.loop-same-cohort}\%).
A window whose added frames are taught BFS rounds improves up to $\alpha=5$, then dips at $\alpha=6.4$;
at the compute of eight passes it remains \V{cvpr.tokens.frames-behind-loop} points behind the taught loop
(\cref{fig:loop}f).
On Physics-IQ, twice the frames scores \V{cvpr.tokens.current.physics-peak} against
\V{cvpr.tokens.current.physics-ft} for fine-tuning (\cref{tab:tokens}c).
Generating the whole video at higher resolution lifts the largest mazes from
\V{exp.widening-workspace.largest-mazes}\% to \V{exp.widening-workspace.largest-mazes-2}\%, where one token otherwise
covers more than a maze cell (\cref{tab:tokens}b).
\take{Trained width gives modest gains at an intermediate token budget; passes remain ahead on mazes.}

% =====================================================================================================================
\subsection{Distilling reasoning into the workspace}
\label{sec:exp-distill}

\paragraph{One stage per pass.} We supervise each pass of the maze loop with one stage of BFS
(\cref{eq:loss}). On $9{\times}9$ mazes, the value probe's error falls from
\V{cvpr.distill.pass-first} edges after pass~1 to \V{cvpr.distill.pass-best} after pass~7, then rises to
\V{preprint.pass-eight} after pass~8 (\cref{fig:distill}a).
On 60 harder mazes, the BFS-taught loop solves \V{exp.looping-teaching.stages-solve}\%.
Replacing BFS stages with a smooth blend of the start and end states at matched error per pass
reduces this rate by \V{exp.looping-teaching.error-solves} points (\cref{tab:passes}b).
Across three seeds on 200 deep mazes, the BFS-taught loop solves \V{exp.looping-teaching.pooled-seeds}\%,
$\V{exp.looping-teaching.stage-adds}$ points above the untaught loop,
$\V{exp.looping-teaching.native-sft}$ over update-matched fine-tuning and
$\V{exp.looping-teaching.seed-average}$ over training-time-matched fine-tuning (\cref{tab:passes}a).

\paragraph{Matching the trainable blocks.} In a separate control, all six conditions train blocks 9--14
in full and use LoRA elsewhere for 2,550 updates across three seeds.
Without solver targets, looping raises the solve rate from \V{review.factorial.native-none}\% to
\V{review.factorial.loop-none}\% ($\V{review.factorial.rec-without-stages}$ points
[$\V{review.factorial.rec-without-stages-lo}$, $\V{review.factorial.rec-without-stages-hi}$]).
With final targets the rates are \V{review.factorial.native-final}\% and \V{review.factorial.loop-final}\%.
With BFS stages they are \V{review.factorial.native-staged}\% and \V{review.factorial.loop-staged}\%
($\V{review.factorial.rec-with-stages}$ points
[$\V{review.factorial.rec-with-stages-lo}$, $\V{review.factorial.rec-with-stages-hi}$]).
Looping thus helps more with staged supervision (\cref{sec:app-distill}).

\paragraph{A second maze model.} On 190 carved mazes, the BFS-taught loop on the model
of~\citet{zhu2026videorlvr} solves \V{exp.looping-teaching.taught-loop}\%, compared with
\V{exp.looping-teaching.loop-r}\% for training-time-matched fine-tuning and
\V{exp.looping-teaching.unsupervised-loop}\% for the untaught loop (\cref{fig:ladder}c).
This is $\V{exp.looping-teaching.matched-sft}$ points over fine-tuning.
The gain over the untaught loop is uncertain ($\V{preprint.carved-gain}$ points
[$\V{preprint.carved-lo}$, $\V{preprint.carved-hi}$]).

\paragraph{Sudoku.} We teach each pass the candidate sets of a constraint-propagation solver.
At twelve passes, the taught loop fills \V{review.sudoku.progressive-blank-accuracy}\% of blank cells correctly,
compared with \V{review.sudoku.matched-sft-blank-accuracy}\% for training-time-matched fine-tuning
and \V{review.sudoku.final-blank-accuracy}\% for a loop taught only the final grid.
The three models solve \V{review.sudoku.progressive-solved}, \V{review.sudoku.matched-sft-solved} and
\V{review.sudoku.final-solved} of 192 puzzles, respectively (\cref{tab:review-sudoku}).
At 32 passes the taught loop still fills \V{exp.teaching-across.training-budget}\% of blank cells correctly
(\cref{fig:distill}b).
\take{Both forms of supervision improve on fine-tuning. The advantage of stages over the final grid
is uncertain (\V{review.sudoku.over-final-blank-accuracy} points
[$\V{review.sudoku.over-final-blank-accuracy-lo}$, $+\V{review.sudoku.over-final-blank-accuracy-hi}$]).}

\paragraph{Teaching added tokens.} Can added tokens be taught like passes? Every added frame learns one BFS round in
mazes; in physical videos it learns the motion of its own interval or a step towards the end state. In mazes,
taught frames gain $\V{cvpr.tokens.frames-bfs-vs-ft}$ points over fine-tuning of the same cost; on Physics-IQ,
frames taught their own motion add $\V{cvpr.frames.physics.own-motion}$ points and frames taught steps towards the
end $\V{cvpr.frames.physics.steps}$ (\cref{tab:tokens}d, \cref{sec:app-distill}). \take{A lesson
helps added tokens as it helps passes: taught intermediate steps, they improve mazes and physical videos.}
% 2026-11-16 (user): the [PLACEHOLDER] passage on taught frames in the located band of PhysInOne's Wan (invented
% N19 values cvpr.n19ph.own-motion-vs-ft / end-state-vs-ft) was removed here. It is in the backup and in git history.

% Conclusion (written 2026-11-16, user: "write me a conclusion"). Implicit STAR in one paragraph: the question, what
% we found and did, the result (blue), what stays open, and a closing line. It rests on measured results only: none of
% the three red placeholder passages of Sec. 4 (two-hop swap, given or found, training link) is used here. If the
% given-or-found result goes into Sec. 4.2, "and the generator follows what we write into it" can become "the
% generator follows what we write into it and cannot find a route without it".
% 2026-11-17 (user: "shorten the main paper somewhere where it doesnt hurt to include the last sentence of the
% conclusion"): the two sentences on open questions ("Puzzles are easier to chart ...", "how the workspace reaches
% its plan ... remains to be read") moved to the new supplement section sec:app-limits; a pointer stands here.
% 2026-11-17 (user: "make the conclusion more general, not only maze and sudoku"): puzzles and physical scenes for the
% band, puzzle solvers and physical videos for the gains. The review revision's shorter wording is in the git history
% of ../paper_cvpr_2027_review.
\section{Conclusion}
\label{sec:conclusion}

We asked where a video generator thinks. In maze generators, a route becomes easier to read in a band of middle
blocks at the first denoising call. In physical scenes, forecasts from a single frame emerge later. This reasoning workspace can
be read in words about dynamics, it infers what no frame shows, and the generator follows what we write into it.
\take{We can give the workspace more compute through extra passes or tokens, and teach each pass a step of a solver.
The taught loop performs best on our main maze benchmark. On Sudoku both teaching methods improve on fine-tuning,
while on Sokoban the untaught loop scores highest.} The role of individual attention heads remains open (\cref{sec:app-limits}). A generator that
draws must first decide what to draw; we found where it decides, and that this place can be taught.

\Needspace{16\baselineskip}
\pdfbookmark[1]{Acknowledgments}{acknowledgments}
\section*{Acknowledgments}
The Swiss National Science Foundation (SNSF) supported Sebastian Stapf, Pablo Acuaviva and Aram Davtyan
through grant~10001278. The Hasler Foundation supported Ahmad Rahimi through its Responsible AI program.
As part of the Swiss AI Initiative, the Swiss National Supercomputing Centre (CSCS) granted us computing
time on Alps under project IDs~a144 and~a03. We also used \href{https://www.id.unibe.ch/hpc}{UBELIX},
the high-performance computing cluster at the University of Bern.

\begingroup
  \pdfbookmark[1]{References}{references}
  \small
  \bibliographystyle{ieeenat_fullname}
  \bibliography{main}
\endgroup

\flushcolsend
\clearpage
\raggedcolsend
% !TeX root = main.tex
\raggedbottom
\twocolumn[{%
  \centering
  \pdfbookmark[0]{Supplementary Material}{supplement}
  {\Large\bfseries\thetitle\par}
  \vspace{6pt}
  {\large Supplementary Material\par}
  \vspace{9pt}
}]
\appendix
\crefalias{section}{appendix}
\crefalias{subsection}{appendix}

We detail the evaluation protocols (\cref{sec:app-protocols}), workspace localization (\cref{sec:app-where}),
interventions (\cref{sec:app-inside}), added compute (\cref{sec:app-compute}) and solver supervision (\cref{sec:app-distill}).

\section{Tasks, models and scoring}
\label{sec:app-protocols}

\begin{figure*}[t]
  \centering
  \includegraphics[width=\textwidth]{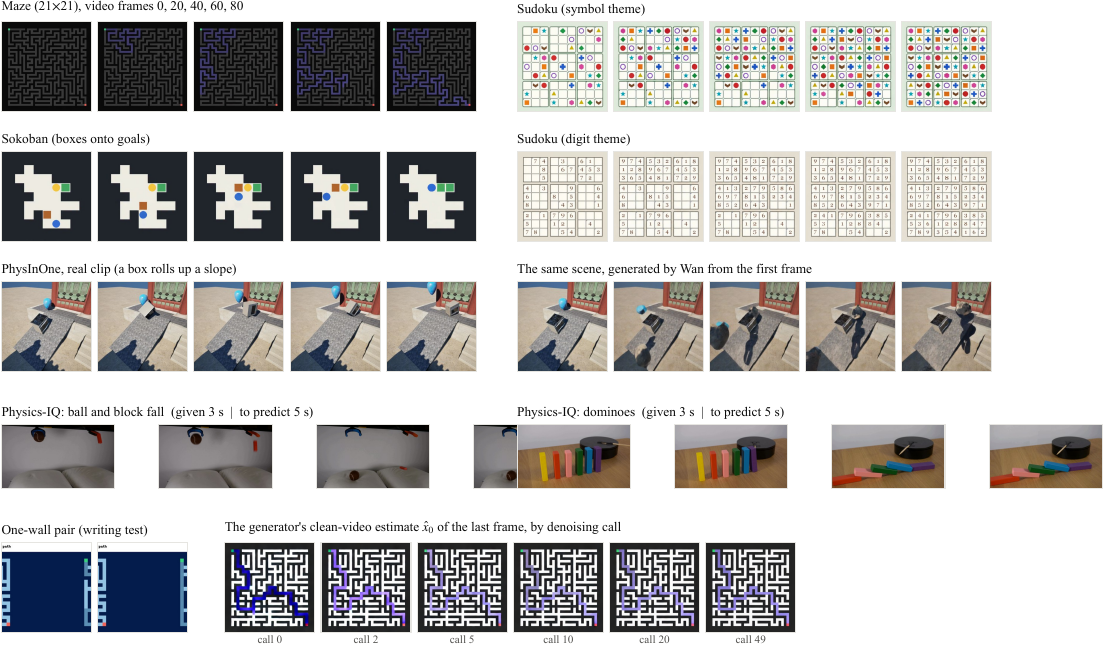}
  \caption{\textbf{Tasks and data.} Videos generated by our models (maze, Sudoku, Sokoban: frames 0, 20, 40, 60 and 80
  of 81; the first frame is given), real clips of the two physical-video sets (PhysInOne validation, and Physics-IQ,
  where three seconds are given and five are to be predicted), and Wan's own continuation of a PhysInOne first frame.
  Bottom: a one-wall pair as used for writing (the right maze has one wall opened, which changes the shortest route),
  and the analysis model's clean-video estimate of the last frame at six denoising calls.}
  \label{fig:tasks}
\end{figure*}

\begin{table*}[t]
\centering
\caption{\textbf{Models and protocols.} Window: the looped blocks, counted from zero. Updates count optimizer steps
after the given parent. We generate fresh sets of mazes and exclude rotations and reflections of training mazes
as well as exact matches.}
\label{tab:protocols}
\footnotesize
\setlength{\tabcolsep}{2.65pt}
\begin{tabular}{@{}lllllll@{}}
\toprule
Setting & Base & Resolution & Window & Train $R$ & Training & Evaluation \\
\midrule
\Mone (analysis) & Wan2.2-TI2V-5B + 1k maze updates & $480{\times}480$ & --- & --- & --- & \begin{tabular}[t]{@{}l@{}}315 + 28 probe mazes;\\ 162 + 144 wall pairs; 200\end{tabular} \\
Mazes, loops & \Mone & $480{\times}480$ & 9--14 & 2, 4, 8 & 4k, 3 seeds & 200 deep mazes per set \\
Mazes, second family & released maze model & $832{\times}480$ & 10--12 & 1--8 & 1.5k, 3 seeds & 190 carved mazes \\
Mazes, spatial width & \Mone & $480{\times}480$ & 9--14 (one pass) & --- & 4k & 200 deep + 200 large mazes \\
Two-hop, exit task & \Mone or Wan2.2-TI2V-5B & $480{\times}480$ & --- & --- & 1k, 1 seed & 270 mazes + 90 twins \\
Cross-question reuse & Wan2.2-TI2V-5B & $480{\times}480$ & --- & --- & 3k, 1 seed & 100 test families (97 scored) \\
Given or found & \Mone & $480{\times}480$ & --- & --- & --- & 150 mazes of $13{\times}13$ \\
\Mtwo (analysis) & CogVideoX-5B-I2V + 1k maze updates & $720{\times}480$ & --- & --- & --- & 105 probe mazes; 64 pairs \\
Sudoku & Wan + Sudoku fine-tune & $832{\times}480$ & 10--12 & 1--12 & 1.5k or 10k, 1 seed & 192 puzzles \\
Sokoban & Wan + 1k Sokoban updates & $480{\times}480$ & 6--11 & 2, 4, 8 & 4k, 1 seed & 100 ordinary + 100 harder \\
Game of Life & 58M video DiT, from scratch & $15{\times}15$ & --- & --- & 20k, 1 seed & 64 boards per $k$ \\
Physical, Wan & PhysInOne's Wan2.2-TI2V-5B & $480{\times}480$ & --- & --- & --- & 104 videos; 289 clips (quiz) \\
Physical, LTX & LTX-2.5 + 2k LoRA on PhysInOne & $960{\times}544$ & 8--16 & 8 or $\alpha$ & 2k, 1 seed & 104 videos; Physics-IQ (198) \\
\bottomrule
\end{tabular}
\end{table*}

\paragraph{Generators that show their work.} Our main model, Wan2.2-TI2V-5B~\cite{wan2025wan}, is a
flow-matching~\cite{lipman2023flow} diffusion transformer~\cite{peebles2023dit} with 30 blocks that generates 21
latent frames of $15{\times}15$ tokens (81 video frames) in 50 denoising calls. In \new{our maze generator, \Mone in this supplement,} latent
frames 0--3 show the problem and 17--20 the answer; in the \emph{middle} frames 4--16 the route is drawn, and these
frames are not evaluated: a maze is scored on its last three frames only (\cref{fig:tasks}). All our puzzle generators come from one recipe: a pretrained
image-to-video model is fine-tuned on videos of 81 frames in which the first frame presents the problem and the following
frames solve it in the open, a route growing from the start, digits appearing in a grid, boxes being pushed home
(\cref{fig:tasks}). For mazes, 1,000 updates of Wan2.2-TI2V-5B give the analysis model \Mone, and the same videos
give \Mtwo from CogVideoX-5B-I2V. \new{The \emph{released maze model} is the maze generator released
by~\citet{zhu2026videorlvr}.} Nothing in this training says where in the network, or when in denoising, the
solution should be worked out. That freedom is what the paper studies. \Cref{tab:protocols} lists every model, its
looped window and its evaluation set.

\paragraph{Scoring.} A maze counts as solved when the route in the last three frames connects start and goal through
open passages of the original maze, which our verifier checks on the maze graph.
Sudoku is scored by the blank cells that are
filled correctly \new{and} Sokoban by videos that consist of legal moves and end with every box on a goal. Physical videos are scored on Physics-IQ Verified~\cite{motamed2025physicsiq} (198
videos covering 66 scenarios). LTX-2.5 was fine-tuned on PhysInOne. In the window-selection protocol,
46 Physics-IQ scenarios were available for development and 20 were held out from those choices.

\paragraph{Fair comparisons.} Paired model comparisons use the same instances and recipient noise. For maze
contrasts we resample mazes, keeping runs on the same maze together. Physical-video intervals resample scenes
or scenarios. We report exact McNemar or sign-flip tests for the specified contrasts and apply Holm correction
within the prespecified test families. Fine-tuning baselines match either optimizer updates or measured training time.

\begin{newpart}
\paragraph{Test sets and denominators.} We report the percentage of mazes solved in each test set.
Each \emph{deep} set contains 40 mazes of each of five sizes, from $7{\times}7$ to $25{\times}25$ cells: 16 ordinary, 12 hard and 12
harder ones by the length of their solution. The 60 harder mazes of \cref{tab:passes}b are these twelve per size.
\Cref{tab:passes}a pools three runs on 200 shared mazes (600 outcomes per row, except the base model with
184 solves in 400 outcomes across two seeds). The row intervals are Wilson intervals on pooled outcomes.
Paired differences use a maze-cluster bootstrap conditional on the fitted models.

In \cref{tab:tokens}a, the model trained for any width solves 72.5\% of deep mazes at its native
$15{\times}15$ tokens per frame, \V{cvpr.tokens.current.dial-peak}\% at $18{\times}18$ and
\V{cvpr.tokens.current.dial-widest}\% at $36{\times}36$. The two loop rows use training seed~1.
For the untaught loop at eight passes, \cref{fig:loop}a reports \V{exp.loop.native-sft}\% on the set used for the placement sweep,
\cref{tab:tokens}a reports \V{cvpr.tokens.loop-same-cohort}\% on the set used to compare widths, and
\cref{tab:passes}a reports \V{exp.looping-teaching.frozen-loop}\% across three seeds on a third set.
\end{newpart}

\begin{newpart}
\paragraph{Probe mazes and wall pairs.} \Cref{tab:protocols} counts 315 primary and 28 larger transfer mazes.
The two one-wall studies each used 100 confirmation pairs (\cref{sec:app-write}). Block~8 tracing used
50 further discovery pairs and 12 spares or debug pairs (162 total). Rule-based selection used 40 discovery
and four debug pairs (144 total).

\paragraph{Compute.} The runs in \cref{tab:new-compute} used four NVIDIA GH200 GPUs per node, with two to four nodes for Wan
and one for LTX-2.5. At 4,000 updates the maze loop uses \V{review.compute.loop-train} GPU-hours and fine-tuning uses
\V{review.compute.ft-train}, motivating the time-matched comparison in \cref{sec:app-compute}.
On one GH200, generating a maze video takes about \V{review.compute.maze-seconds} seconds with ordinary generation
or \V{review.compute.maze-loop-seconds} with eight passes. An LTX-2.5 Physics-IQ video takes about \V{review.compute.ltx-seconds} seconds.
\end{newpart}

\begin{table}[t]
\centering
\caption{\textbf{Compute of one training run} (estimates): GPU-hours spent on updates, on GH200 GPUs.}
\label{tab:new-compute}
\footnotesize
\setlength{\tabcolsep}{5pt}
\begin{tabular}{@{}lrrr@{}}
\toprule
Run & GPUs & Updates & GPU-hours \\
\midrule
Maze generator \Mone & 8 & 1,000 & \V{review.compute.m1-train} \\
Maze fine-tuning & 8 & 4,000 & \V{review.compute.ft-train} \\
Maze loop, untaught or taught & 8 & 4,000 & \V{review.compute.loop-train} \\
Maze loop (\cref{tab:new-placement}, \cref{sec:app-distill}) & 8 & 2,550 & \V{review.compute.loop2550-train} \\
Two-hop maze generator & 8 & 1,000 & \V{review.compute.twohop-train} \\
Sudoku loop & 16 & 1,500 & \V{review.compute.sudoku-train} \\
LTX-2.5 loop & 4 & 2,000 & \V{review.compute.ltx-loop-train} \\
LTX-2.5 widened window & 4 & 2,000 & \V{review.compute.ltx-wide-train} \\
\bottomrule
\end{tabular}
\end{table}

\section{Finding the workspace}
\label{sec:app-where}

\begin{figure*}[t]
  \centering
  \includegraphics[width=\textwidth]{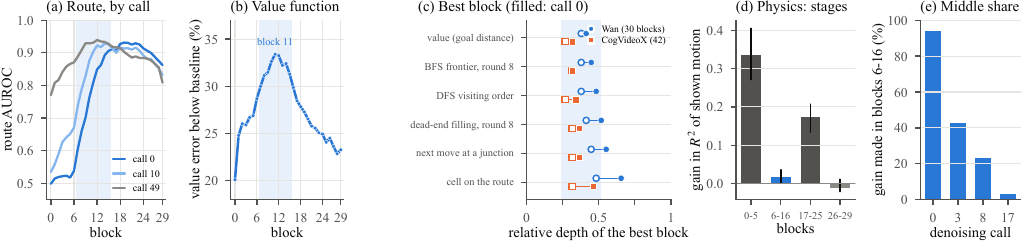}
  \caption{\textbf{More on finding the workspace.} (a)~\Mone: decodability of the route per block at three denoising
  calls. At later calls the rise starts earlier, because the noisy input itself begins to show the route.
  (b)~Released maze model: error of a value-function probe below the training-mean baseline, per block.
  (c)~Block with the highest raw probe score for each planning variable, in Wan (\Mone) and CogVideoX (\Mtwo), on relative depth.
  (d)~Physical video, Wan shown a real clip, call 17: gain in $R^2$ of the shown motion over four stages of blocks,
  with 95\% scene-bootstrap intervals. (e)~Share of the shown-motion gain in blocks 6--16 by denoising call.
  At call~0 the total gain in $R^2$ is 0.020.}
  \label{fig:locateapp}
\end{figure*}

\Cref{sec:exp-where} located the workspace by asking which blocks make a plan \emph{more} decodable. Here are the
probes behind that sentence, the controls that make it safe, and what the same probes say about a second
architecture and about physical scenes.

\subsection{Mazes}

\paragraph{Probes.} A probe should not be able to succeed by knowing mazes in general, so everything about it is
built to be fair across blocks and blind to the layout statistics of mazes. The tokens of a block are pooled over
each maze cell by area overlap and reduced by one fixed random projection to 128 dimensions, so that a ridge probe
has the same capacity at every site. Per cell it reads whether the cell lies on the route, the next move at a
junction, the value $\Vs$, the BFS frontier $V_k$ of \cref{eq:bfs}, the visiting order of a depth-first search and
the rounds of dead-end filling. We fit one probe for each of 31 sites (the embedding and blocks 0--29), 21 latent
frames and seven denoising calls (0, 2, 5, 10, 20, 35, 49), on fresh mazes of sizes 7 to 15 in seven colour
themes: 140 for fitting, 70 for tuning and 105 for testing. The null re-pairs states with other mazes of the
same size, 20 times; a score counts only if it clears the null's 95th percentile and its margin over the null has a
bootstrap interval above zero. Finally, at every call we decode the model's own clean-video estimate
$\xhat=x_t-\sigma_t v_\theta$ and check it with the verifier, as if it were the final video.

\paragraph{The plan is there before anything is drawn.} When, and where in the video, does the generator hold its
route? Under the linear probe, route readability rises sharply across the band: an AUROC of
\V{exp.plan-visible.blocks-auroc} at block 8, \V{exp.plan-visible.auroc-block} at block 12 and
\V{exp.plan-visible.block-block} at blocks 18--22, $\V{exp.plan-visible.blocks-margin}$ over the null. The next
move at a junction peaks at block 16 (\V{exp.plan-visible.peaks-block}) and is read best at the \emph{first}
denoising call. At that call the model's own estimate already shows a valid route for
\V{exp.plan-visible.valid-route}\% of all 315 primary mazes, against \V{exp.plan-visible.mazes-call}\% at the end. Of the 275 mazes solved in the final video, 121 passed the verifier at every sampled call from the first onward (\cref{fig:locate}a). And the plan belongs to the whole video. The route can be read in every latent frame, from
the problem frames (\V{exp.plan-visible.problem-frames}) through the middle (\V{exp.plan-visible.through-middle})
to the answer (\V{exp.plan-visible.middle-answer}). \take{A valid route estimate is already present at the first denoising call, and route information is readable across the whole video.}

\paragraph{An MLP probe on all channels.} A linear probe on 128 projected channels could miss a plan that is there
early in a tangled form. So we repeat the reading with an MLP on all 3,072 cell-pooled channels, without projection:
one hidden layer of 512 GELU units, 30 epochs of AdamW, weight decay chosen on the 70 tuning mazes, with the split,
the frames and the null of the linear probe, which is refitted on the same states for comparison. The MLP reads the
route better at every depth (\V{review.probe.mlp-block6} after block 6 and \V{review.probe.mlp-block15} after block
15; linear: \V{review.probe.ridge-block6} and \V{review.probe.ridge-block15}), and it finds the band in the same
place. Its largest gain from one block to the next is at block 7, as for the linear probe; across blocks 7--15 it
gains \V{review.probe.mlp-band-gain} [\V{review.probe.mlp-band-gain-lo}, \V{review.probe.mlp-band-gain-hi}] (linear:
\V{review.probe.ridge-band-gain} [\V{review.probe.ridge-band-gain-lo}, \V{review.probe.ridge-band-gain-hi}]), and
\V{review.probe.mlp-band-share}\% of all it ever gains falls there. \take{A stronger probe reads the route better
everywhere, and the dominant rise stays in the middle band.}

\begin{figure}[t]
  \centering
  \includegraphics[width=\columnwidth]{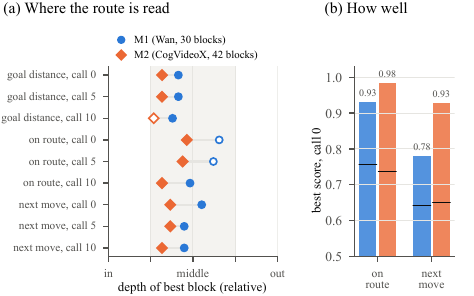}
  \caption{\textbf{\new{Two architectures.}} (a)~For each probe target and denoising call, the
  relative depth of the block where the probe peaks, in \Mone (Wan, 30 blocks) and \Mtwo (CogVideoX, 42 blocks), both
  fine-tuned on the same maze videos. Shaded: the middle half of the network\new{; filled markers: peaks inside the
  mid-depth band fixed in advance for this comparison (relative depth 0.3 to 0.6), open markers: outside it}.
  (b)~Best score across blocks at call~0 on 105 test mazes per model. Route membership is scored by AUROC,
  the next move by accuracy among legal moves at a junction. Black ticks mark the 95th percentile of the null.}
  \label{fig:models}
\end{figure}

\begin{newpart}
\paragraph{How the band is drawn.} The band is defined by gains, not by scores. For each block we take the gain
$\Delta_\ell$ of \cref{eq:gain} in the route readout at the first denoising call; the band is the run of blocks
that holds most of it. Blocks 7--15 hold \V{review.probe.ridge-band-share}\% of all that the linear probe gains and
\V{review.probe.mlp-band-share}\% for the MLP, and for both the largest single gain is at block 7. The block at
which a readout \emph{peaks} is another statistic (\cref{fig:locateapp}c, \cref{fig:models}a): it comes later,
because a plan stays readable after it is made. Our loops are six blocks wide. The six adjacent blocks with the
largest gain are 6--11 for the MLP and 7--12 for the linear probe. The placement sweep tested six windows,
including 6--11 and 9--14, which both overlap that region (\cref{tab:new-placement}).

\paragraph{Which blocks matter?} Raw route AUROC defines the gains. The shuffled control also rises,
from 0.519 after block~6 to 0.711 after block~15. For goal distance, BFS frontier, DFS order and next move,
raw scores peak at blocks 12, 13, 14 and 16 (\cref{fig:locateapp}c). Margins over the mean shuffled score
peak at 26, 13, 21 and 16 (\cref{fig:locate}c). We use within-maze rank correlation for distance and DFS order,
AUROC for the frontier and accuracy among legal moves for the next move.

The route-gain band, the most sensitive silencing and transplant sites
(\cref{sec:app-need,sec:app-write}) and the best window to loop (\cref{sec:app-loop-tests}) can differ.
The peak at 16--18 in \cref{sec:app-read} measures object localization in a separate physical-video model.
\end{newpart}

\paragraph{Beyond the painted route.} Does the band hold more than the route that will be drawn? With the same MLP,
at the embedding and after blocks 6, 9, 15 and 29, we read the distance to the goal on cells \emph{off} the route and
the next legal move at junctions. The rank correlation of the off-route distances rises from
\V{review.secondary.offroute-block6} after block 6 to \V{review.secondary.offroute-block15} after block 15 (a gain
of \V{review.secondary.offroute-band-gain} [\V{review.secondary.offroute-band-gain-lo},
\V{review.secondary.offroute-band-gain-hi}]; shuffled mazes: \V{review.secondary.offroute-block15-null}), and the
accuracy at junctions from \V{review.secondary.junction-block6} to \V{review.secondary.junction-block15}
(\V{review.secondary.junction-band-gain} [\V{review.secondary.junction-band-gain-lo},
\V{review.secondary.junction-band-gain-hi}]; shuffled: \V{review.secondary.junction-block15-null}). \take{Across the
band the generator works out the way to the goal also from cells it will never paint.}

\begin{newpart}
\paragraph{Walls, not straight lines.} On a grid, a cell that is near the goal as the crow flies is often near it
along the maze too. Is the off-route readout only geometry? We score the same probes, on the same cells, in ways
that geometry cannot win (\cref{tab:new-geometry}). With the straight-line and the city-block distances to goal and
start removed, the rank correlation that is left is \V{review.offroute-geom.mlp-partial-b6} after block 6 and
\V{review.offroute-geom.mlp-partial-b15} after block 15 (a gain of \V{review.offroute-geom.mlp-partial-gain}
[\V{review.offroute-geom.mlp-partial-gain-lo}, \V{review.offroute-geom.mlp-partial-gain-hi}]; shuffled mazes:
\V{review.offroute-geom.mlp-partial-null}). The hardest cases are the \V{review.offroute-geom.discordant-pairs}
pairs of cells in which the one nearer to the goal in a straight line is the farther one along the maze. Straight-line
distance orders every one of them wrongly; a probe of the detour that the walls force orders
\V{review.offroute-geom.detour-mlp-disc-b15}\% of them rightly after block 15. \take{Before the band the generator
knows how far away the goal is; across the band it works out how far the way is.}
\end{newpart}

\begin{table}[t]
\centering
\caption{\textbf{The off-route readout is about walls.} MLP probes on cells off the route, at the embedding
(input) and after blocks 6 to 29, on 105 held-out mazes. Partial: rank correlation with the distance along the maze after removing straight-line and
city-block distances to goal and start. Equal: pairs at the same straight-line distance from the goal whose maze
distances differ, ordered rightly (\%). Reversed: pairs that straight-line distance orders wrongly, ordered rightly
(\%). Detour: the last two for a probe fitted to the detour itself. Null: shuffled mazes, after block 15.}
\label{tab:new-geometry}
\footnotesize
\setlength{\tabcolsep}{3.6pt}
\begin{tabular}{@{}lcccccc@{}}
\toprule
 & input & 6 & 9 & \textbf{15} & 29 & null \\
\midrule
Partial correlation & 0.01 & 0.08 & 0.17 & \textbf{0.42} & 0.27 & 0.05 \\
Equal pairs & 50.2 & 51.6 & 55.4 & \textbf{66.8} & 60.0 & 50.4 \\
Reversed pairs & 50.3 & 35.7 & 41.8 & \textbf{56.0} & 49.0 & 35.4 \\
\midrule
Detour, equal pairs & 50.0 & 53.4 & 58.0 & \textbf{72.6} & 64.3 & 49.4 \\
Detour, reversed pairs & 49.9 & 57.7 & 64.3 & \textbf{80.6} & 71.2 & 51.2 \\
\bottomrule
\end{tabular}
\end{table}

\paragraph{A second architecture.} Is the band Wan's way of solving mazes, or a way that generators find? We
fine-tune CogVideoX-5B-I2V, a joint-attention generator with 42 blocks, on the same maze videos at its own
resolution (\Mtwo, 165 of 190 mazes solved in a separate evaluation) and repeat the reading and the writing,
with the comparison fixed in advance. In \Mtwo, \V{exp.band-second.band-replicates} of the 9 probe cells peak in the
middle blocks, at a relative depth of \V{exp.band-second.relative-depth}--\V{exp.band-second.relative-depth-to}
(\cref{fig:models}a, \cref{fig:locateapp}c), and \Mtwo has higher route AUROC
(\V{exp.band-second.route-membership} versus \V{exp.band-second.route-membership-2} for \Mone) and higher next-move
accuracy (\V{exp.band-second.next-move} versus \V{exp.band-second.next-move-2}, \cref{fig:models}b). As in \Mone, the next move is read best at the first
denoising call. And \Mtwo follows what is written into it (\cref{sec:app-write}): a donor's states make
\V{exp.band-second.rule-moves}\% [\V{exp.band-second.rule-moves-lo}, \V{exp.band-second.rule-moves-hi}] of 64
held-out recipients draw the donor's route, against \V{exp.band-second.moves-recipients}\% for an unrelated maze.
\take{A mid-depth band, an early decision and obedience to written states: a second generator, trained on the same
task, grows all three.}

\subsection{Physical videos}
\label{sec:app-where-phys}

\begin{figure*}[t]
  \centering
  \includegraphics[width=\textwidth]{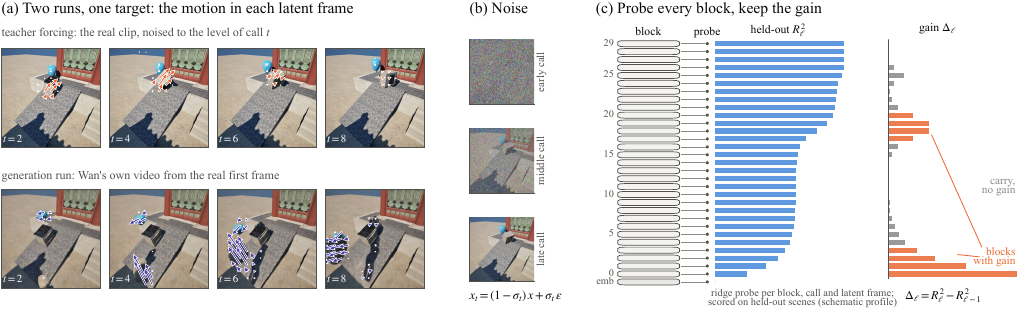}
  \caption{\textbf{Locating where a video generator computes motion.} (a)~One held-out PhysInOne video (a box rolls up
  a slope) in the two runs we probe, at latent frames $t=2,4,6,8$. Arrows: the probe target of each token, the mean
  displacement of its $4{\times}4$ CoTracker3 points over the four video frames of latent frame $t$ (drawn
  $2{\times}$ longer). When the clip is shown, the network denoises the real clip; in the generation run it generates
  its own video from the real first frame. (b)~The noise level of a call, illustrated in pixel space; the network
  noises latents. (c)~A ridge probe reads the target from the output of every block; the gain $\Delta_\ell$ of a
  block is how much it raises the held-out $R^2$ (schematic; measured profiles in \cref{fig:physblocks}).}
  \label{fig:physmethod}
\end{figure*}

\begin{figure*}[t]
  \centering
  \includegraphics[width=\textwidth]{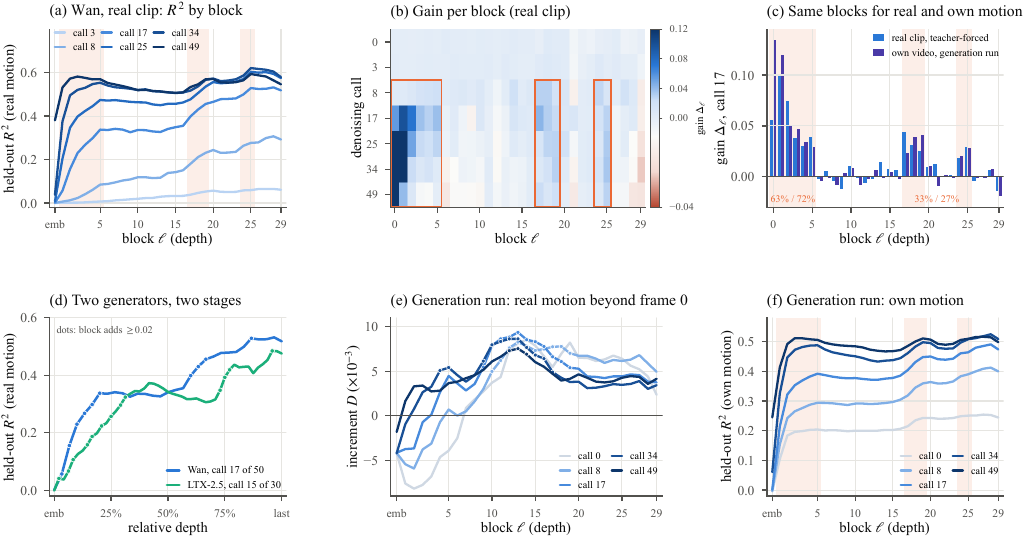}
  \caption{\textbf{Where Wan and LTX compute motion} (104 held-out PhysInOne videos unless stated; motion of moving
  objects). (a)~Wan shown the real clip: held-out $R^2$ of its motion after each block, one line per denoising call.
  Shaded: the blocks with the gains (0--5, 17--19, 24--25). (b)~The gain $\Delta_\ell$ of every block at every call.
  (c)~Gains at call 17 for the real motion of a shown clip and for the model's own motion in the generation run;
  numbers: share of the total gain in blocks 0--5 and 17--25 (real / own). (d)~Wan and LTX-2.5 on a relative-depth
  axis; dots: blocks that add at least 0.02. (e)~Generation run (31 held-out scenes): what each block knows of the
  real motion beyond position and the first frame; dots mark blocks that clear the forecast threshold, first at call~8. (f)~The same run, the network's own
  motion.}
  \label{fig:physblocks}
\end{figure*}

\paragraph{Motion targets in the two runs.} In physical scenes, we decode future motion. For every token of a generated latent frame, the target is the mean displacement of a
$4{\times}4$ grid of points tracked with CoTracker3~\cite{karaev2024cotracker3} over the four video frames of
that latent frame (\cref{fig:physmethod}). The models are PhysInOne's~\cite{physinone2026} fine-tune of
Wan2.2-TI2V-5B (30 blocks, 50 calls) and, for comparison, LTX-2.5~\cite{hacohen2026ltx2} (48 blocks, 30 calls) with a LoRA fine-tune on
PhysInOne. The videos are 310 clips of PhysInOne's validation scenes, split by scene into 206 for fitting and 104
for scoring. We read them in two runs. When the clip is \emph{shown}, the network denoises the real clip, noised to
a call as $x_t=(1-\sigma_t)\,x+\sigma_t\,\varepsilon$, so the motion is in front of it and only has to be seen. In
the \emph{generation run} it gets the first frame and the caption and must predict the rest of the clip. We score what a
block's state adds beyond a baseline that already knows each token's position and the first frame's appearance (on
121 validation scenes, 90 for fitting and 31 held out, with the real clip's optical flow, encoded as an image by the model's own VAE, as
the target). A
ridge probe per block, call and latent frame reads the target from the full hidden state, with its strength
cross-validated over training scenes, and is scored by the held-out $R^2$ on the tokens of moving objects. A token's
embedding sees one latent frame only, so whatever a block reveals about motion, the blocks up to it have computed by
looking across frames. The gain of a block is $\Delta_\ell=R^2_\ell-R^2_{\ell-1}$, as in \cref{eq:gain}.

\paragraph{Two bursts of motion information.} Where does a generator work out the motion it is shown? In two bursts
(\cref{fig:physblocks}a--c). The embedding reads none of it (\V{exp.physical-reasoning.reads-none} at call 17). At
that call blocks 0--5 raise $R^2$ from \V{exp.physical-reasoning.raise-r} to \V{exp.physical-reasoning.raise-r-2},
\V{exp.physical-reasoning.raise-r-3}\% of the total gain, and blocks 17--25 raise it from
\V{exp.physical-reasoning.blocks-raise} to \V{exp.physical-reasoning.blocks-raise-2}, a further
\V{exp.physical-reasoning.raise-further}\%. A bootstrap over scenes confirms that each burst adds more per block
than the middle does (\cref{fig:locateapp}d), and five different probes, linear and nonlinear, rise in the same two
places. The bursts belong to the network, not to the input: the motion of the generator's \emph{own} video is
computed in the same blocks (\V{exp.physical-reasoning.blocks-call}\% of the gain in blocks 0--5 and
\V{exp.physical-reasoning.call-blocks}\% in blocks 17--25), and so are the velocity of objects and the next step of
tracked points. LTX-2.5 has the same two stages, a little later in depth (\cref{fig:physblocks}d). In Wan, the later gains concentrate at blocks 17--19 and 24--25 within the 17--25 interval.
The last four blocks add little (\cref{fig:locateapp}d).

\paragraph{Forecasting motion from the first frame.} When Wan receives the first frame and caption,
we measure how much its states add to a forecast based on position and first-frame appearance.
The gain peaks at blocks 12--14. The first sampled call to clear the forecast threshold is call~8,
in blocks 10--19. At calls 17 and 34 the corresponding bands are 9--19 and 4--17
(\cref{fig:physblocks}e). In the separate experiment where Wan denoises a real clip, blocks 6--16
account for \V{cvpr.where.middle-share-first-call}\% of the total $R^2$ gain at call~0.
That total is 0.020 (\cref{fig:locateapp}e).

\section{Inside the workspace}
\label{sec:app-inside}
\label{sec:app-physinside}

\Cref{sec:exp-inside} asked four things of the workspace: what it holds, whether it infers, whether the answer is
built on its plan, and whether a plan is found without it. This section says how each question was put, precisely
enough to put it again, and reports what else came back: further ways of writing into a generator, and how the
workspace thinks.

\begin{figure*}[t]
  \centering
  \includegraphics[width=\textwidth]{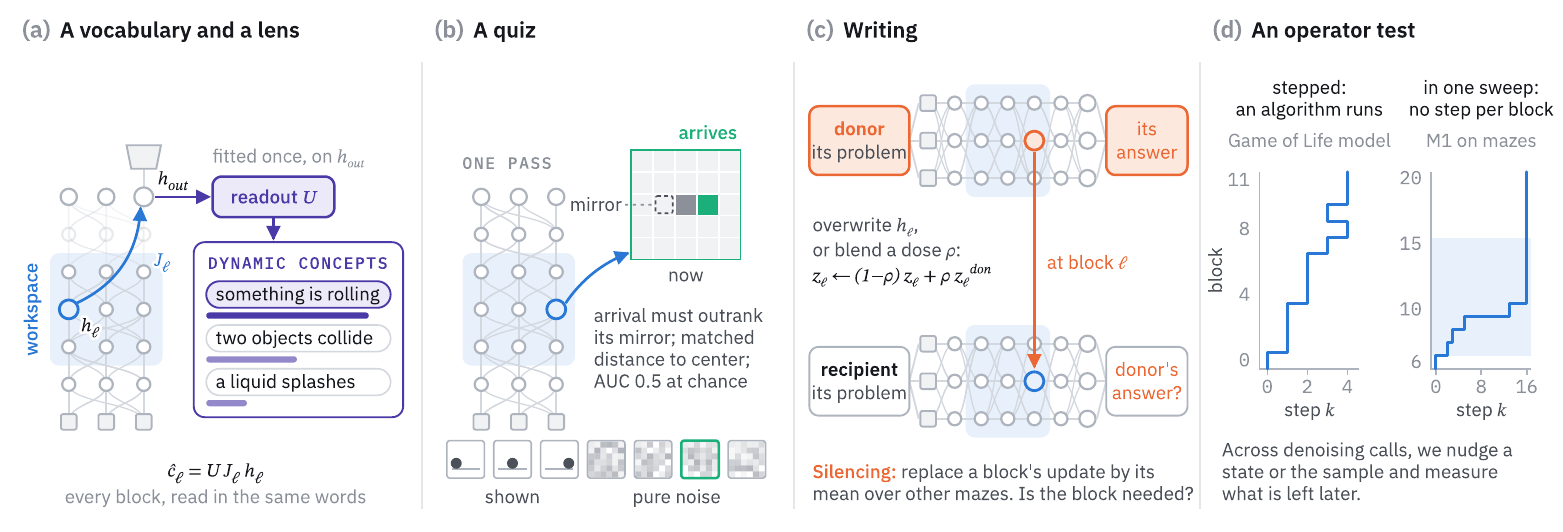}
  \caption{\textbf{Looking inside the workspace: four tools} (schematic). (a)~A readout $U$, fitted once on the state
  the output head reads, scores dynamic concepts; the Jacobian lens $J_\ell$ carries the state of any block to it, so
  every block is read in the same words. (b)~A quiz: the generator sees the first frames of a clip, the future is pure
  noise, and from the tokens of a future frame a readout must rank the patch where the object arrives above its
  mirror. (c)~Writing: at a block, a donor's state is copied into a recipient or blended in as a dose; silencing replaces a
  block's update by its mean. (d)~An operator test:
  the furthest step of an algorithm that can be read at each block climbs like a staircase when an algorithm runs
  along depth (a model trained on Game of Life)\new{; in \Mone the rounds of dead-end filling come in one short sweep
  (measured)}.}
  \label{fig:ws-method}
\end{figure*}

\subsection{Reading: dynamic concepts and the lens}
\label{sec:app-read}

\begin{figure*}[t]
  \centering
  \includegraphics[width=\textwidth]{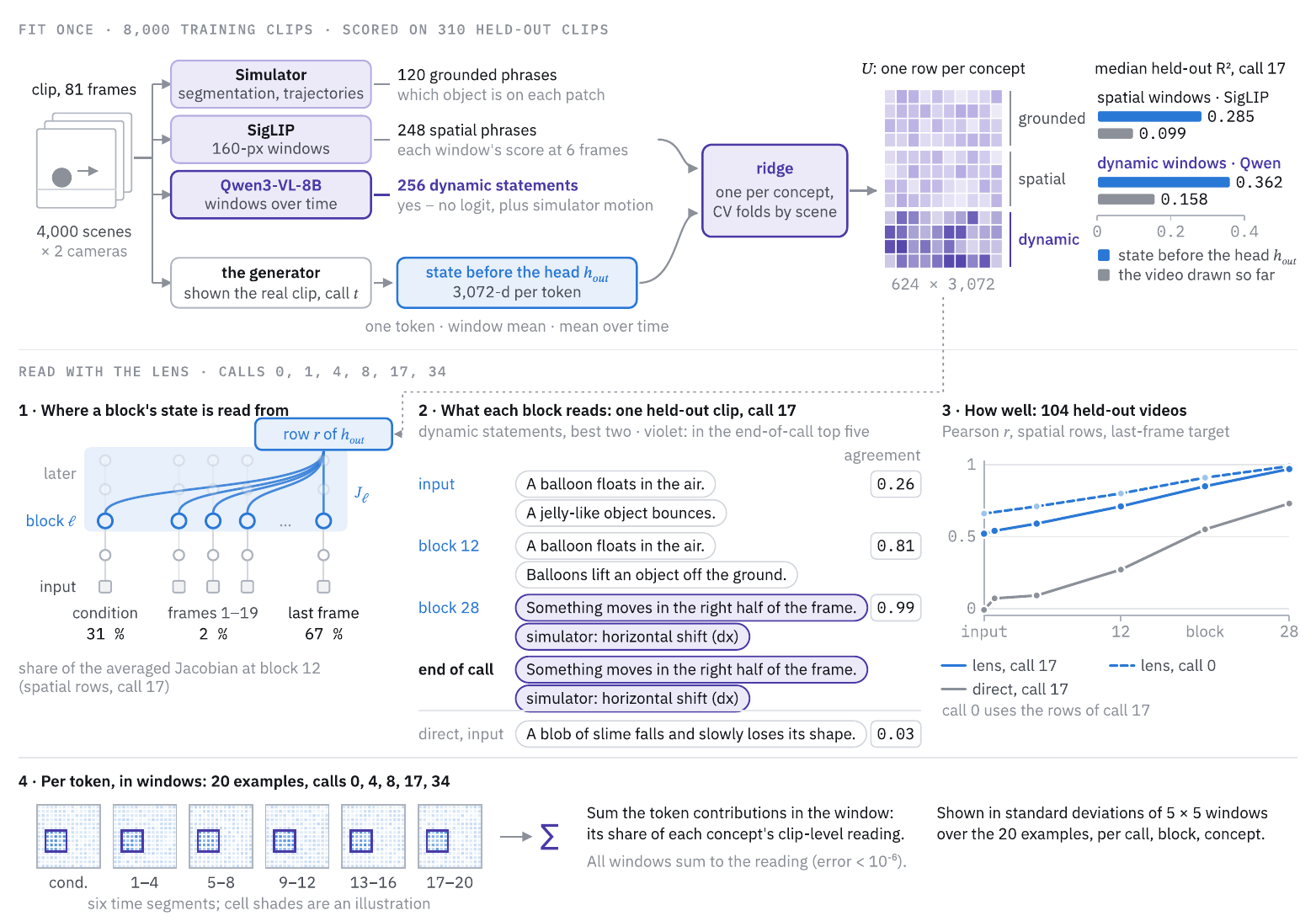}
  \caption{\textbf{A vocabulary for a video generator, and a lens to read every block with it} (PhysInOne's Wan).
  \emph{Top:} we give the generator words: phrases about which object lies on a patch (from the simulator), spatial
  phrases (SigLIP) and 256 \emph{dynamic concepts}, statements about a window of the video scored by a
  vision--language model. One ridge readout per concept, the rows of $U$, is fitted on the state before the head,
  $h_{\mathrm{out}}$, while the generator is shown real clips; on held-out clips this state says far more than the
  video drawn so far. \emph{Bottom:} the lens $J_\ell$ carries the state of any block to $h_{\mathrm{out}}$, where $U$
  reads it: (1)~where a block's state is read from, (2)~what each block reads for one held-out clip, (3)~how well the
  reading agrees with the end of the denoising call, against applying $U$ to the block directly, and (4)~the same
  reading per token, summed in windows.}
  \label{fig:vocab}
\end{figure*}

\begin{figure*}[t]
  \centering
  \includegraphics[width=\textwidth]{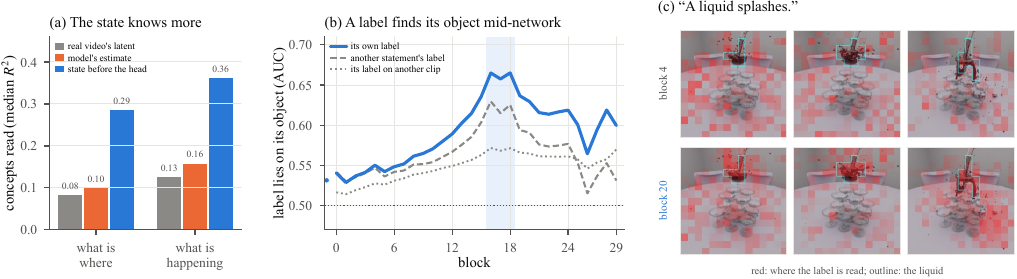}
  \caption{\textbf{What the network knows before it draws} (PhysInOne's Wan). (a)~Concepts read by a linear readout
  from the real video's latent, from the model's own estimate of the video, and from its state before the output
  head (median $R^2$ over 248 spatial phrases and 256 dynamic statements; 310 held-out clips, call 17). (b)~Does a
  statement's label lie on the object it is about? Agreement of the label map with the simulator's object mask, read
  at every block through the lens (mean over 11 kinds of statement; dot: the model's input). Dashed and dotted:
  another statement and another clip. Shaded: blocks 16--18. (c)~One of the clearest clips: the label of ``a liquid
  splashes'' is scattered at block 4 and lies on the liquid at block 20.}
  \label{fig:pi-know}
\end{figure*}

\paragraph{A vocabulary for a model without words.} A language model can be read in its own tokens; a video
generator has none, so we write it a vocabulary. We start from 8,310 clips of PhysInOne (two cameras of 4,000
training scenes, and 310 validation clips reserved for scoring the concept readouts) and from 300 candidate statements
about what can happen in them. A vision--language model (Qwen3-VL-8B~\cite{bai2025qwen3vl}) is shown each clip, and each of nine windows
followed through it, as a short video, and is asked whether a statement is true of what it sees; its score is the
logit of \emph{yes} minus the logit of \emph{no}. In a pilot these scores rank the simulator's own event labels with
a mean AUC of \V{cvpr.app.concepts.vlm-auc}. We keep the 256 statements that vary across clips and do not repeat each
other: 57 name a phenomenon, 58 an interaction (\emph{one object pushes another}), 40 a fluid (\emph{a liquid
splashes}), 27 layout and timing, 22 a kind of motion (\emph{something is rolling}), 16 a direction, 16 light, 11 a
change of motion and 9 a deformation. For what \emph{is} in a scene rather than what happens in it, 248 spatial
phrases (\emph{a toy car}, \emph{a wooden floor}) are scored on image windows by an image--text encoder (SigLIP~\cite{zhai2023siglip}).

\paragraph{Readouts, label maps and the lens.} The generator sees each real clip noised to a denoising call, as in
\cref{sec:locate}. A ridge readout $U$ maps the mean state of a window's tokens, taken just before the output head
(3,072 dimensions), to the 256 scores; its strength is chosen by cross-validation over training scenes, and a
statement counts as \emph{readable} when its held-out $R^2$ is at least 0.1. The same readout, fitted on the
model's own clean-video estimate $\xhat$ or on the real video's latent, tells us what the \emph{picture} says. To
read a block $\ell$ we send its state through the Jacobian lens of \cref{eq:jlens}, with $J_\ell$ averaged over 24
of the model's own generations. Applied to single tokens, a row of $U$ becomes a \emph{label map}; we score it by
how well it separates the tokens that the simulator's mask assigns to the statement's object from all others, for 11
kinds of statement (moving, pushed, falling, rolling, colliding, swinging, spinning, rising, flowing, reflecting,
breaking), on 100 clips each, against the label of another statement and against another clip.

\paragraph{The state knows more than the picture shows.} Does the network hold more about a scene than it has drawn
so far? Read from the state, spatial phrases reach an $R^2$ of \V{pi.read.spatial-state} where the model's own
estimate of the video gives \V{pi.read.spatial-estimate}, and dynamic statements \V{pi.read.dynamic-state} against
\V{pi.read.dynamic-estimate} (\cref{fig:pi-know}a); \V{pi.read.spatial-readable} of 248 phrases and
\V{pi.read.dynamic-readable} of 256 statements are readable. LTX-2.5, a different architecture, tells the same story
(\V{cvpr.app.ltx.spatial-state} against \V{cvpr.app.ltx.spatial-estimate}, and \V{cvpr.app.ltx.dynamic-state} against
\V{cvpr.app.ltx.dynamic-estimate}). And when we fit a separate readout at every block of LTX, dynamics are most
legible in the middle of the network: the $R^2$ peaks at \V{cvpr.app.ltx.dynamic-depth-peak} at block 30 of 48.
\take{What a scene contains, and what is happening in it, is written in the state far more legibly than in the
frames the generator is about to draw.}

\paragraph{Not a matter of capacity.} The state has 3,072 channels and the video estimate 192; is the state's
advantage only its width? We repeat the comparison with 192 features for both, projecting the state with three
fixed orthonormal maps that know nothing of the targets. The state still says more: a median $R^2$ of
\V{review.nonlinear.spatial-linear-hidden} against \V{review.nonlinear.spatial-linear-video} for the spatial phrases
(a gap of \V{review.capacity.spatial-mean-projection-minus-x0} [\V{review.capacity.spatial-mean-projection-minus-x0-lo},
\V{review.capacity.spatial-mean-projection-minus-x0-hi}]) and of \V{review.nonlinear.dynamic-linear-hidden} against
\V{review.nonlinear.dynamic-linear-video} for the dynamic statements
(\V{review.capacity.dynamic-mean-projection-minus-x0} [\V{review.capacity.dynamic-mean-projection-minus-x0-lo},
\V{review.capacity.dynamic-mean-projection-minus-x0-hi}]). The gap stays for every other readout we tried at this
width, two MLPs, a ridge with an MLP on its residual and random Fourier features
(\V{review.nonlinear.spatial-residual-gap}--\V{review.nonlinear.spatial-deep-gap} spatial,
\V{review.nonlinear.dynamic-rff-gap}--\V{review.nonlinear.dynamic-shallow-gap} dynamic). And it is not the prompt
speaking: a readout that is given the phenomena named in the prompt and the position of the window scores
\V{review.capacity.dynamic-caption-position} on the dynamic statements. \take{At equal width and for every readout
family, the state says more about what happens than the picture does.}

\paragraph{A label finds its object.} Knowing that a liquid splashes is not yet knowing where. At which depth does
a statement's label settle on the thing it is about? At the model's input the label map is at chance
(\V{pi.loc.input}). It sharpens through the middle blocks, is sharpest at blocks 16--18 (\V{pi.loc.peak}, with
\V{pi.loc.pass18} of 11 kinds of statement clear of both controls), and blurs again towards the output
(\V{pi.loc.block26} at block 26; \cref{fig:pi-know}b,c). In LTX-2.5 the label likewise finds its object in the
middle, at blocks 29--33 of 48 (\V{cvpr.app.ltx.loc-peak}). Through the lens, what a block says agrees more and more
with what the call ends on, from \V{pi.lens.dynamic-input} at the input to \V{pi.lens.dynamic-b28} at block 28
(\cref{fig:inside}b). \take{Between perceiving and rendering there is a depth at which the network knows best what
is where.}

\subsection{Inferring: the physics quiz}
\label{sec:app-infer}

\begin{figure*}[t]
  \centering
  \includegraphics[width=\textwidth]{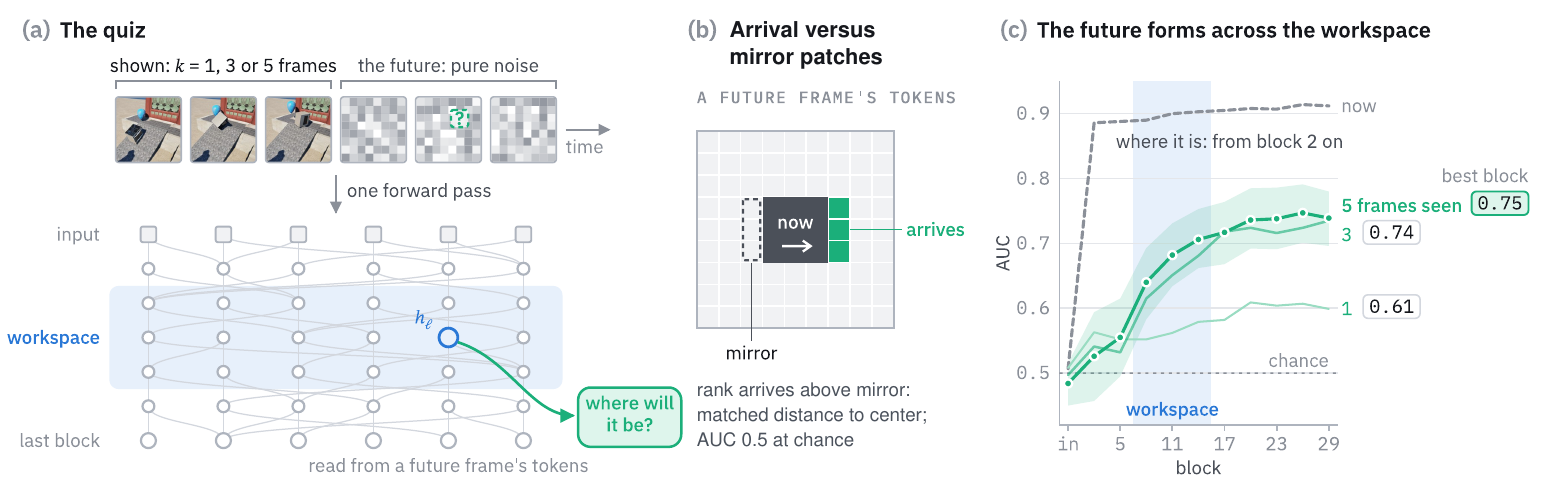}
  \caption{\textbf{The workspace infers.} (a)~The quiz: the generator sees the first one, three or five latent frames
  of a real clip, the future frames are pure noise, and after one forward pass we read the tokens of a future frame.
  (b)~The readout ranks arrival patches against their mirrors on the other side of the object, controlling distance to its current center. (c)~The forecast by depth with one, three and five frames seen (band: 95\%
  interval for five), and the reading of where the object is now; shaded: blocks 7--15.}
  \label{fig:ws-infer}
\end{figure*}

\paragraph{Setting the quiz.} The quiz has to tell a forecast from a memory, so every choice in it removes a way of
answering without one (\cref{fig:ws-infer}a). The first $k\in\{1,3,5\}$ latent frames of a real clip are given
clean; all later frames are pure noise at the level of the first sampler call; one conditional forward pass is run,
without sampling. The tokens of a future frame then contain nothing about the future but what this pass computes.
Per clip we follow the object with the longest path. On the $15{\times}15$ grid, its \emph{arrival patches} at a
horizon of 2, 5 or 10 latent frames are those it will cover and does not cover now, and each has a \emph{mirror}:
the patch at the same distance on the other side of the object, which it covers neither now nor later. A ridge
readout of ``the object will be here'' is fitted on 2,000 clips of the training scenes and scored only on 289
validation clips of 148 scenes that the generator never saw. The score is its AUC for arrival patches against their
mirrors. Both are equally near the object and equally empty, so a state that knows only where the object \emph{is}
scores 0.5; a baseline that leaves the object in place \new{stays close to it} on the same cases (below).

\paragraph{The forecast, block by block.} Where does the forecast form, and what does it need? With five context
frames it is at \V{cvpr.inside.quiz.b5} after block 5, \V{cvpr.app.quiz.b8} after block 8,
\V{cvpr.inside.quiz.b17} after block 17 and \V{cvpr.app.quiz.b20} after block 20, while where the object is
\emph{now} is read at \V{cvpr.app.quiz.now-b2} from block 2 on (\cref{fig:ws-infer}c): the place is copied early,
the future is worked out after it. It is worked out from motion. Five context frames beat one not because the
object leaves a trail: on patches it has never crossed, the gain is \V{cvpr.app.quiz.offtrail-h2}
[\V{cvpr.app.quiz.offtrail-h2-lo}, \V{cvpr.app.quiz.offtrail-h2-hi}] at a horizon of two latent frames and
\V{cvpr.app.quiz.offtrail-h10} [\V{cvpr.app.quiz.offtrail-h10-lo}, \V{cvpr.app.quiz.offtrail-h10-hi}] at ten. The
generator's own answer agrees: its one-step estimate of the future frames \new{has a skill of
\V{cvpr.app.quiz.skill-k5} [\V{cvpr.app.quiz.skill-k5-lo}, \V{cvpr.app.quiz.skill-k5-hi}] over repeating the last
context frame (one minus the ratio of the two errors)} with five context frames
and \new{none} with one ($\V{cvpr.app.quiz.skill-k1}$). Finally we cut the wires. If the future frames may not
attend to the context frames, the forecast falls from \V{cvpr.app.quiz.wires-uncut} to chance
(\V{cvpr.app.quiz.wires-cut}; here with readouts cross-validated on the validation clips alone), while cutting it in
the last six blocks alone costs nothing (\V{cvpr.app.quiz.wires-last}).
\take{The forecast is computed inside a single forward pass, from the motion in the
context frames and before the last blocks render: we can watch an inference form.}

\paragraph{Forecast baselines.} With five context frames and a five-frame horizon on 289 clips,
the block-17 readout reaches AUC \V{review.physics.model} [\V{review.physics.model-lo}, \V{review.physics.model-hi}],
and the best block reaches \V{cvpr.inside.quiz.k5} (\cref{sec:exp-inside}).
Given the simulator's object mask and past centroids, keeping the object in place scores
\V{review.physics.persistence}, extrapolating its last observed velocity scores \V{review.physics.constant-velocity},
and fitting its velocity over all visible frames scores \V{review.physics.linear-context-velocity}.

\subsection{Building on a plan: the two-hop maze and the exchange}
\label{sec:app-swap}

\begin{figure*}[t]
  \centering
  \includegraphics[width=\textwidth]{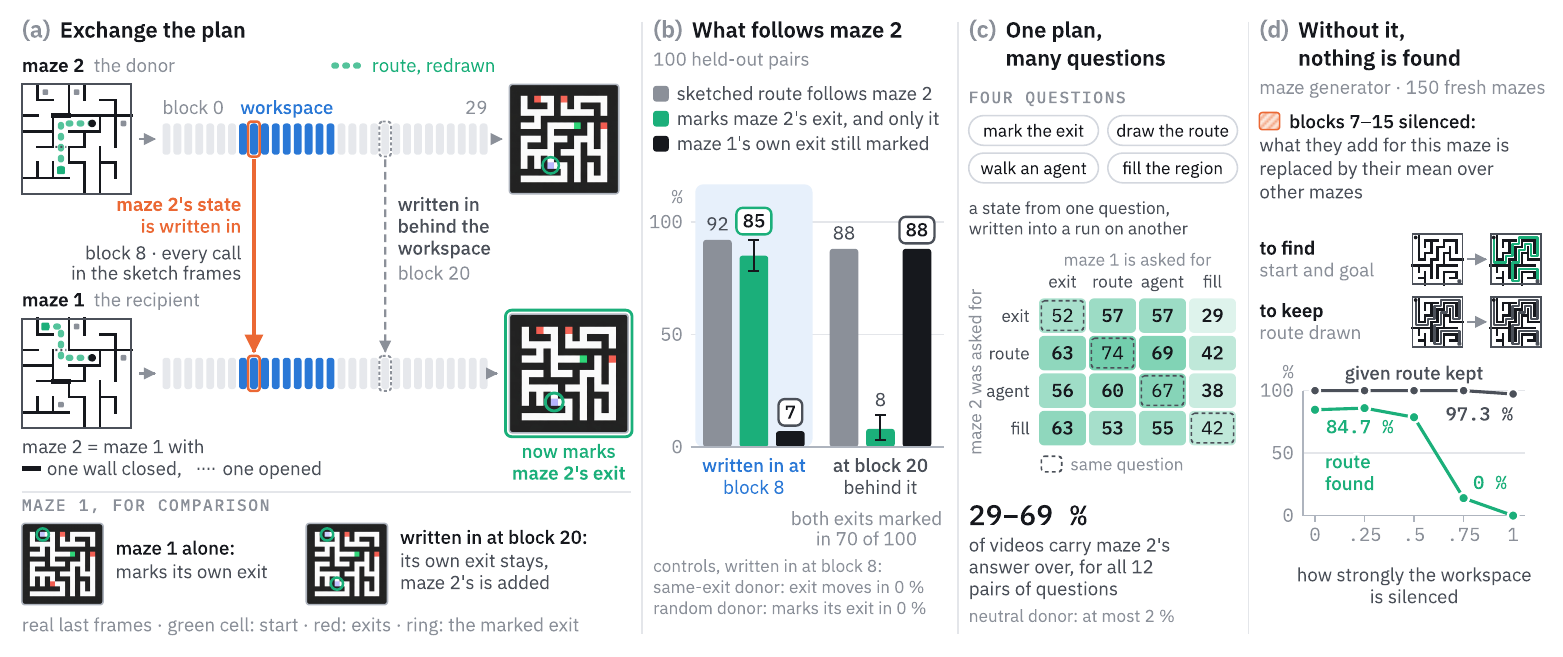}
  \caption{\textbf{The answer is built on the plan.} (a)~We write
  the state of maze 2, whose reachable exit differs, into the run of maze 1 at block 8 (inside the workspace) or 20
  (behind it); real last frames, routes redrawn. (b)~Which route and exits the video shows, 100 held-out pairs.
  (c)~The same between runs that answer different questions (rows: the question the state was formed under;
  columns: the question answered). (d)~Silencing the workspace: routes found
  and given routes kept.}
  \label{fig:swap}
\end{figure*}

\begin{figure*}[t]
  \centering
  \includegraphics[width=0.78\textwidth]{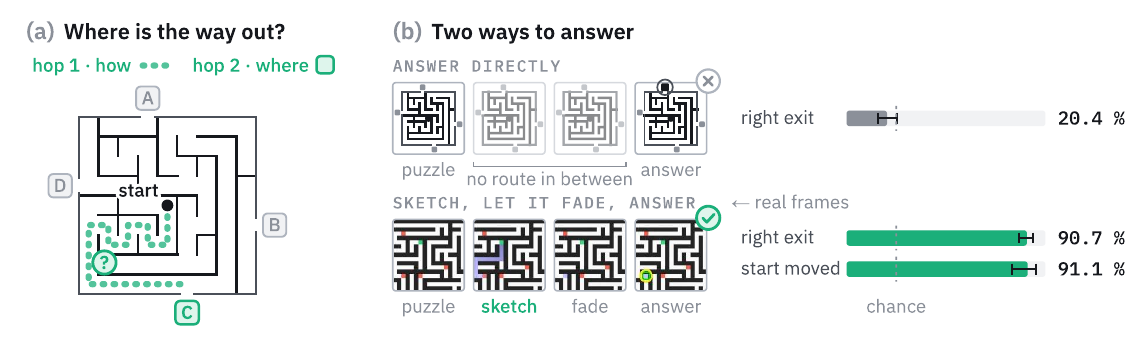}
  \caption{\textbf{Training on two-hop mazes.} (a)~Only one of four exits is reachable from the start.
  (b)~Accuracy on fresh mazes and with the start moved. The two training targets are marking the exit directly
  and sketching the route before marking the exit.}
  \label{fig:plan}
\end{figure*}

\paragraph{The two-hop maze.} The puzzle of \cref{fig:plan}a,b asks for an answer that rests on a plan: of four
exits only one can be reached, and the video must end with that exit marked and the rest of the maze clean.
Closing three passages of a spanning tree creates four regions with one exit each. We choose the start's region
uniformly after placing the exits. The training set balances two shortcut rules. The nearest exit and the exit
behind the fewest walls are each correct about a quarter of the time. A fitted combination of layout cues
selects the correct exit on 118 of the 270 evaluation mazes. We train on 5,000 mazes and evaluate on 270 validation mazes and 90 \emph{twins} in which only the start is moved, so that the answer moves
with it. Each single-question generator trains for 1,000 updates. One kind is taught to mark the exit directly. Two others,
which start from \Mone, may think aloud first: in the first half of the video they draw the route, or flood the
reachable region outward from the start, then mark the exit and let the sketch fade, so that the last frames are the
same for all. The verifier checks the final exit and residual paint. The route-sketch model passes on \V{cvpr.inside.twohop.route}\% of mazes
(twins \V{cvpr.inside.twohop.twins}\%) and the flood \V{cvpr.app.twohop.fill}\% (twins
\V{cvpr.app.twohop.fill-twins}\%), and when exactly one exit is marked it is the right one in
\V{cvpr.app.twohop.route-single} of \V{cvpr.app.twohop.route-single-n} and in all \V{cvpr.app.twohop.fill-single}
videos. Taught to answer directly, the generator guesses: \V{cvpr.inside.twohop.direct}\% from the base model,
even with the loss on its exit cells weighted a hundredfold, and \V{cvpr.app.twohop.direct-m1}\% when it starts
from \Mone like the other two. \take{Training with a route or flood sketch raised exit accuracy to about 90\%. Direct-answer training stayed near chance under both initializations.}

\paragraph{Exchanging the plan.} Training shows that a sketch helps; an exchange shows that the answer is made from
it (\cref{fig:swap}a,b). Mazes come in families: a base maze, a \emph{partner} in which one opened and one closed
wall make another exit the reachable one, and a \emph{neutral} maze changed in the same way whose exit stays. All
videos of a family start from the same noise. A \emph{site} is a block, a set of latent frames and a range of
denoising calls; at every call of the range the base maze's tokens at the site are overwritten with the partner's,
and the exchange counts when the video ends with the partner's exit marked and no other. The site is chosen on 40
families, among blocks 4 to 28, four sets of the twelve latent frames in which the route is sketched and three
ranges of calls, by a rule fixed in advance: the most adoptions, then the fewest frames, then the shallower block.
It picks block~8 with all twelve frames and all calls (\V{cvpr.app.swap.search} of 40; from block 16 on, at most
\V{cvpr.app.swap.search-late}). \new{The exchange is held at every call because a call hands on nothing but its
sample (\cref{sec:app-how}): written in at the first calls only, a plan is worked out again from the base maze's
own first frame.} On 100 new families the base maze then marks its partner's exit in
\V{cvpr.inside.twohop.swap}\% [\V{cvpr.inside.twohop.swap-lo}, \V{cvpr.inside.twohop.swap-hi}] of the videos, and
in \V{cvpr.inside.twohop.swap-solved}\% of the 87 families whose two mazes are both solved untouched. A neutral maze
and a maze of another family as donors move the exit in \V{cvpr.inside.twohop.swap-neutral}\% and
\V{cvpr.inside.twohop.swap-random}\%. Written in at block 20 instead, the partner's states redraw the sketched route
in \V{cvpr.inside.twohop.swap-off-route}\% of the videos (\V{cvpr.inside.twohop.swap-route}\% at block 8) but
exchange the exit in only \V{cvpr.inside.twohop.swap-off}\% [\V{cvpr.inside.twohop.swap-off-lo},
\V{cvpr.inside.twohop.swap-off-hi}]: the base maze's own exit stays marked in \V{cvpr.inside.twohop.swap-off-own}
of the 100 videos, in \V{cvpr.inside.twohop.swap-off-both} of them with the partner's beside it, where after the
exchange at block 8 it survives in \V{cvpr.inside.twohop.swap-own}. The exit is not carried in with its own mark: without the last of the twelve
frames, the one next to the frames in which the exit is marked, the exchange still moves it in
\V{cvpr.app.swap.no12}\%, and the tokens of the four exit cells alone never move it, while all other tokens do at
blocks 8 and 12 (\V{cvpr.app.swap.other-tokens}\%). And the plan outlives its picture: the route is still read from
the state while its sketch fades ($R^2$ \V{cvpr.app.swap.held-late} in latent frames 15--18) and after it has gone
(\V{cvpr.app.swap.held-last} in the last two). The generator that floods the reachable region instead of
sketching a route gives the same site by the same rule. On its 100 new families the exchange moves the exit in
\V{cvpr.app.swap.fill}\% [\V{cvpr.app.swap.fill-lo}, \V{cvpr.app.swap.fill-hi}], against
\V{cvpr.app.swap.fill-neutral}\% for a neutral donor and \V{cvpr.app.swap.fill-off}\% at block 20, where the base
maze's own exit again stays marked (\V{cvpr.app.swap.fill-off-own} of 100, against \V{cvpr.app.swap.fill-own} after
the exchange at block 8). \take{An early swap usually replaces the answer. A late swap often adds the donor's mark
alongside the original exit. Swapping the exit tokens alone was insufficient to transfer the answer.} The token controls therefore do not establish an order in depth from computing the route to computing the exit.

\paragraph{One plan, many questions.} Is the plan made for a question, or for the maze? One generator is
trained from the base Wan model for 3,000 updates to answer four questions about the same mazes, chosen by its prompt: mark the reachable exit, draw the
route, move an agent along it, or fill the reachable region (\V{cvpr.app.reuse.acc-exit},
\V{cvpr.app.reuse.acc-route}, \V{cvpr.app.reuse.acc-agent} and \V{cvpr.app.reuse.acc-fill}\% right). The site is
found as before, on the exit question: block 8 again, latent frames 1--14, all calls. Then the partner's state,
recorded under one question, is written into the base maze's run under another, and we ask whether the video gives
the partner's answer in the form requested by the recipient (\cref{fig:swap}c). The overlap rule excludes three families
whose route and fill masks nearly coincide. Across the remaining 97, all \V{cvpr.inside.reuse.pairs} cross-question pairs
reach at least half the corresponding same-question adoption rate and exceed the neutral-donor rate.
For the nine pairs ending in the exit, route or agent question, adoption occurs in \V{cvpr.app.reuse.nine-lo}--\V{cvpr.app.reuse.nine-hi}\% of
the families, about as often as under one and the same question
(\V{cvpr.app.reuse.same-lo}--\V{cvpr.app.reuse.same-hi}\%). For the three that end in the fill question it does in
\V{cvpr.app.reuse.fill-lo}--\V{cvpr.app.reuse.fill-hi}\%, again like the same-question exchange there
(\V{cvpr.app.reuse.same-fill}\%). A neutral donor carries at most \V{cvpr.inside.reuse.neutral-max}\%. \take{A plan formed for one question answers another: it belongs to the maze,
not to the question.}

\subsection{Writing: transplants and doses}
\label{sec:app-write}

\begin{figure*}[t]
  \centering
  \includegraphics[width=\textwidth]{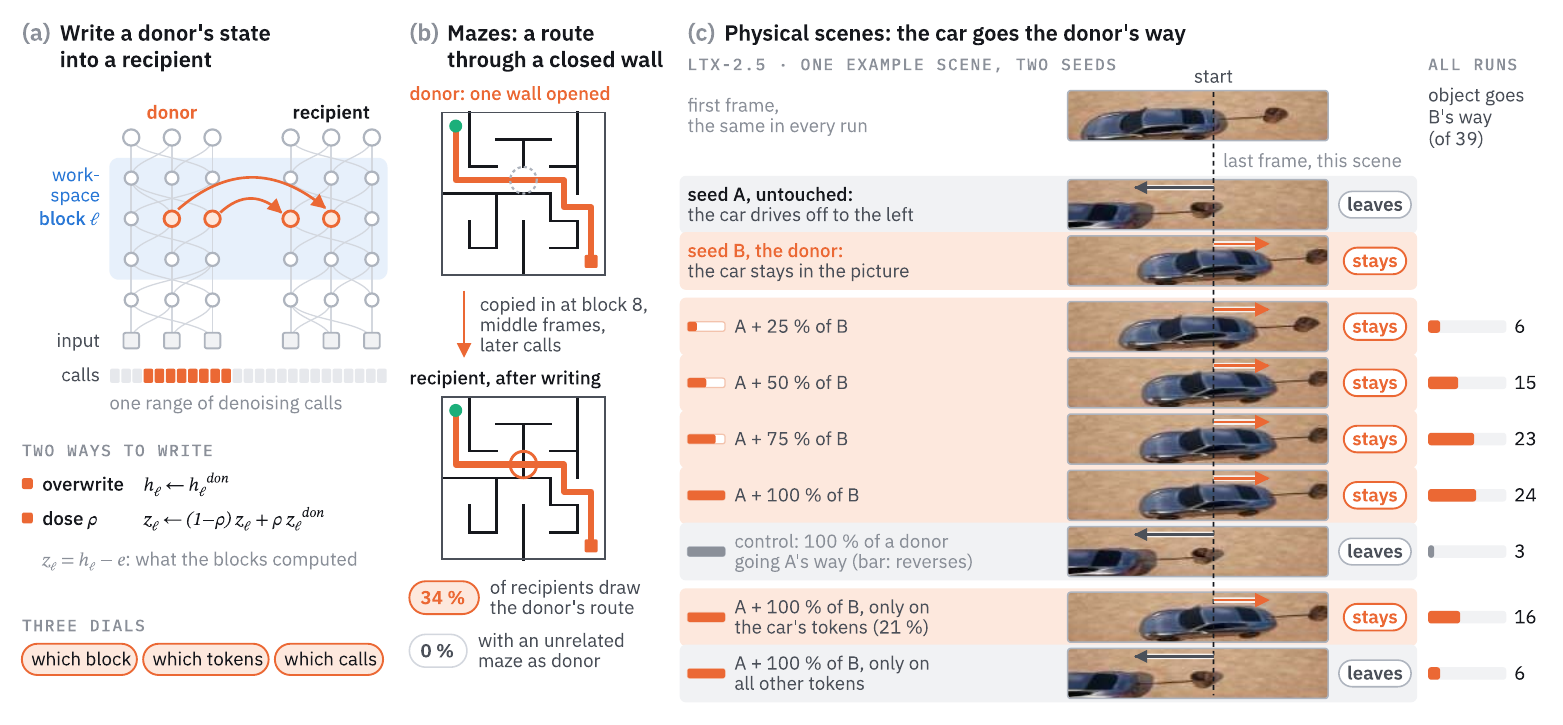}
  \caption{\textbf{The generator follows its
  workspace.} (a)~We write a donor's state into a recipient at one block: overwrite it, or blend in a dose $\rho$ of what
  the donor computed. (b)~Mazes: the donor's maze has one wall opened. (c)~LTX-2.5:
  two seeds of one scene, the car leaves (A) or stays (B); we blend B's state into A, on every token, the car's tokens
  or the rest (frames: one scene; bars: 39 runs of 11 scenes). The video follows the state written in.}
  \label{fig:ws-write}
\end{figure*}

\begin{figure*}[t]
  \centering
  \includegraphics[width=\textwidth]{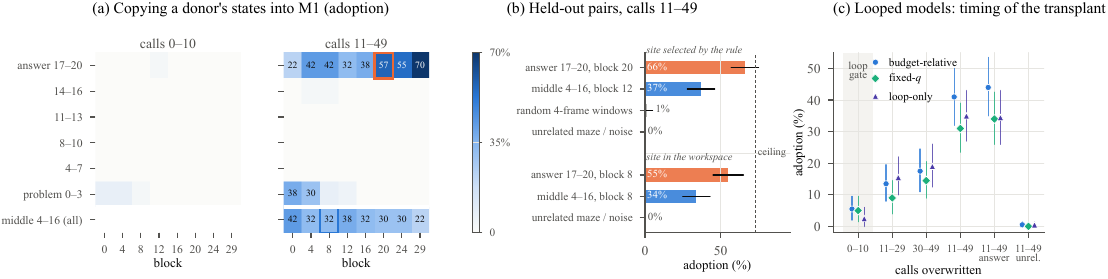}
  \caption{\textbf{Writing into a maze generator.} Donor and recipient differ by one opened wall; adoption means the
  recipient draws the donor's route through its own wall. (a)~Copying a donor's block outputs in a band of latent
  frames into \Mone, at \new{calls 0--10} (left) or at calls 11--49 (right), 40 discovery pairs. Numbers are
  adoption (\%) where it reaches 20\%; the last row copies all middle frames together. Orange box: the site selected
  by the rule fixed in advance; blue box: the middle frames at block 8, inside the workspace. The rule chooses among blocks 4 to 24: a copy at
  block 0 or 29 replaces the input or what the output head reads. (b)~Held-out confirmation of both sites at calls
  11--49 (100 pairs each), with their controls: random four-frame windows, an unrelated donor and norm-matched states.
  The dashed line is the ceiling (all frames copied). (c)~Looped models (window 6--11, eight passes): the middle
  frames at the window's exit copied during the loop's calls (0--10\new{, shaded}) or later; 200 recipients per point.
  \new{Budget-relative: the default lesson of \cref{sec:app-distill}; fixed-$q$: a fixed amount of search per pass;
  loop-only: the untaught loop.}}
  \label{fig:x-causal}
\end{figure*}

\paragraph{Writing a route through a wall.} Each donor differs from its recipient by one opened wall that
shortens the route by at least two cells. Both runs share endpoints, colours, prompt and noise.
Copying the donor's 13 middle frames at block~8 over calls 11--49 makes
\V{exp.writing-network.block-makes}\% of held-out recipients draw the donor route through the closed wall,
against \V{exp.writing-network.own-wall}\% for unrelated donors or norm-matched noise.
The site selected on 40 discovery pairs, the answer frames at block~20, transfers the route on
\V{exp.writing-network.site-moves}\% [\V{exp.writing-network.site-moves-lo}, \V{exp.writing-network.site-moves-hi}]
of 100 held-out pairs (\cref{fig:x-causal}a,b). These comparisons use different pairs
(\cref{sec:app-protocols}) and copy different frames. Within the block~8 study, copying answer frames
transfers the route in 55\% of cases. Within the block~20 study, copying middle frames at that block
transfers it in 28\%. The two studies therefore cannot isolate the effect of block choice.
The two-hop task separates redrawing the route from changing the exit. At block~20 the donor's sketch appears
in \V{cvpr.inside.twohop.swap-off-route}\% of videos and its exit alone in \V{cvpr.inside.twohop.swap-off}\%.
At block~8 its exit alone appears in \V{cvpr.inside.twohop.swap}\% (\cref{sec:app-swap}).

\paragraph{Writing a motion direction.} For LTX-2.5 we use 39 recipient runs from 11 scenes in which two
noise seeds produce opposite directions of motion. At block~31 of 48 during calls 0--10, we blend a fraction
$\rho$ of the donor's computed state (the block output minus the input embedding) into the recipient's
computed state on generated tokens, keeping the recipient's input embedding.
At quarter, half, three-quarter and full strength, respectively, \V{cvpr.inside.dose.quarter},
\V{cvpr.app.dose.half}, \V{cvpr.app.dose.three-quarter} and \V{cvpr.inside.dose.full} of the 39 objects
reverse direction. A same-direction donor reverses \V{cvpr.inside.dose.control}.
At full strength, writing only the moving object's tokens reverses \V{cvpr.inside.dose.object}, and
writing only the remaining tokens reverses \V{cvpr.inside.dose.rest} (\cref{fig:ws-write}c).
The object mask covers 15\% of tokens in the median scene and 21\% in the example shown.

\subsection{Needing: a route that is given or found}
\label{sec:app-need}

\begin{figure}[t]
  \centering
  \includegraphics[width=\columnwidth]{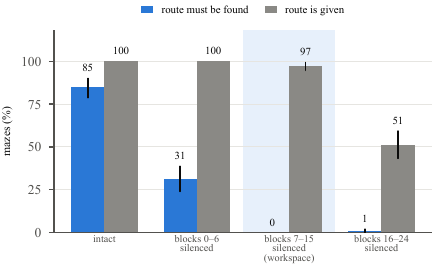}
  \caption{\textbf{Needed to find, not to keep.} \Mone on
  150 fresh mazes with a window of blocks silenced at every denoising call. Blue: mazes solved from the usual first
  frame. Grey: mazes whose route is kept when it is already drawn in the first frame. Lines: 95\% intervals over
  mazes; shaded: the workspace.}
  \label{fig:app-gof}
\end{figure}

\paragraph{Silencing the workspace.} Writing shows that the generator follows its workspace; does it also need it,
and for what? We give \Mone every maze twice. Once as usual, so that it has to \emph{find} the route. And once with
the route already drawn in the first frame, so that it only has to \emph{keep} it. Then we silence a window of
blocks $a$ to $b$: at every call, what the window adds for this maze is replaced by what it adds on average for 64
other mazes, at the same token, call and kind of input,
\begin{equation}
h_b\leftarrow h_{a-1}+\big(\bar h_b-\bar h_{a-1}\big),
\label{eq:silence}
\end{equation}
so that the stream stays in its usual range and only the maze's own computation is gone. We test on 150 fresh
mazes of $13{\times}13$ cells; both inputs share their noise, and rule and controls were fixed before the run.
Intact, \Mone solves \V{cvpr.app.gof.intact-found}\% of the mazes and keeps every given route. With blocks 7--15
silenced it solves none, and still keeps a given route in \V{cvpr.app.gof.ws-given-count} of the 150
(\V{cvpr.app.gof.ws-given}\%): silencing costs finding \V{cvpr.app.gof.ws-gap} points
[\V{cvpr.app.gof.ws-gap-lo}, \V{cvpr.app.gof.ws-gap-hi}] more than it costs keeping (\cref{fig:app-gof}). The failure is of a telling kind.
The maze stays on screen and a route is still drawn, but a short one that leads nowhere
(\V{cvpr.app.gof.cells-ws} painted cells instead of \V{cvpr.app.gof.cells-intact}). The search does not fade
gradually: silenced at a quarter and at half of the full strength, the generator still solves
\V{cvpr.app.gof.dose-025}\% and \V{cvpr.app.gof.dose-050}\% of the mazes, at three quarters
\V{cvpr.app.gof.dose-075}\%, and up to there it keeps every given route. The blocks before the workspace
serve the search as well, to a smaller degree (\V{cvpr.app.gof.early-found}\% solved; for them this difference is
\V{cvpr.app.gof.ws-minus-early} points [\V{cvpr.app.gof.ws-minus-early-lo}, \V{cvpr.app.gof.ws-minus-early-hi}]
smaller), and they too leave a given route in place.
Across the ten three-block windows, the largest selective losses occur at 6--8, 12--14 and 15--17.
Silencing 9--11 lowers the solve rate to 71.3\% while preserving all given routes. The loss in finding
relative to keeping a route is 13.3 points [6.0, 20.7]. Silencing 27--29 often disrupts the image
and affects both tasks. The percentages below cover all 150 mazes in each condition.

\begin{center}
\footnotesize
\setlength{\tabcolsep}{3pt}
\begin{tabular*}{\linewidth}{@{\extracolsep{\fill}}lrrrrr@{}}
\toprule
Silenced blocks & 0--2 & 3--5 & 6--8 & 9--11 & 12--14 \\
\midrule
Found (\%) & 82.0 & 86.0 & 25.3 & 71.3 & 40.7 \\
Kept (\%) & 98.0 & 100.0 & 97.3 & 100.0 & 100.0 \\
\midrule
Silenced blocks & 15--17 & 18--20 & 21--23 & 24--26 & 27--29 \\
\midrule
Found (\%) & 14.7 & 76.7 & 84.0 & 85.3 & 9.3 \\
Kept (\%) & 99.3 & 100.0 & 100.0 & 100.0 & 62.7 \\
\bottomrule
\end{tabular*}
\end{center}
Silencing the
larger window 16--24 disrupts the picture itself, and only about half the given routes survive.
A separate model trained both to trace a faint sketch and to solve mazes succeeds on 1/150 mazes in each
task after silencing. The 146/150 preserved routes in \Mone were fully drawn in its input.

\subsection{How it thinks: the operator test and memory across calls}
\label{sec:app-how}

\begin{figure*}[t]
  \centering
  \includegraphics[width=0.445\textwidth]{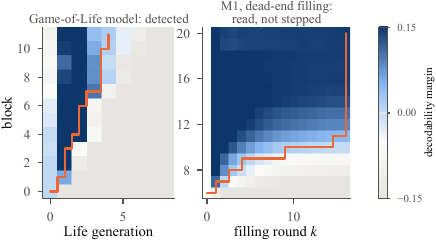}
  \caption{\textbf{Does depth run an algorithm?} Per block (rows) and step of an algorithm (columns): how far the
  step's state can be read beyond copy and position controls; the orange staircase is the furthest readable step. A
  video model trained on Game of Life adds about one generation every two to three blocks. In \Mone all \new{16} rounds of
  dead-end filling are readable by block 11\new{: they become readable within five blocks, several rounds per block}.}
  \label{fig:x-operator}
\end{figure*}

\paragraph{The operator test.} At each block a ridge readout predicts each cell after $k$ rounds of
dead-end filling or $k$ generations of Game of Life. A readable step must beat both an input-copy and
a position-only baseline by half their remaining AUROC headroom. To detect successive updates, we
require at least three distinct furthest-readable steps along depth and test whether consecutive blocks
favour the true update over identity, majority, dilation, erosion and updates through wrong walls.
In the Game-of-Life control one generation is added every two to three blocks (step consistency
$\V{app.along-depth.step-consistency}$ [\V{app.along-depth.step-consistency-lo},
\V{app.along-depth.step-consistency-hi}]). In \Mone all 16 rounds of dead-end filling become readable
between blocks~6 and~11 at calls 0, 5 and 10. The test detects no successive rule updates in those
blocks (\cref{fig:x-operator}).

\paragraph{What persists across calls.} In PhysInOne's Wan we perturb the sample along a concept direction
by 1\% of its norm at call~1 or~4, or apply the perturbation to the block-12 output throughout calls 0--4.
At call~17, \V{pi.carry.sample-c1}\% and \V{pi.carry.sample-c4}\% of the respective sample perturbations
remain, compared with \V{pi.carry.held}\% of the block perturbation (12 videos and six concepts, repeated
on 36 videos). In one-wall mazes, when the donor is written only at calls 0--10, at most
\V{exp.writing-network.almost-nothing}\% of recipients keep its route at all but one tested site
(\cref{fig:x-causal}a). Removing six fitted planning directions at block~9 on the first call also leaves
the final solve count at 95/105, the same as in the unmodified run.

\section{More compute for the workspace}
\label{sec:app-compute}

\subsection{How the loop and the wider workspace are built}

\paragraph{The loop.} The loop of \cref{eq:loop} is meant to let the network think in the middle of the video and
render at its ends, and its details follow from that. The blocks are split into a prefix, a window of six blocks
(9--14 unless stated) and a suffix, and the tokens leaving the prefix into problem frames $L_0$ (latent frames
0--3), middle frames $M_0$ (4--16) and answer frames $A_0$ (17--20). At each of the first eleven denoising calls,
in both guidance branches, the window runs $R$ times. Only the middle frames are carried from pass to pass; problem
and answer frames are reset before every pass, so that the problem stays in view and nothing is drawn early. $R=1$
is the unchanged network. A budget token, an MLP of $\log_2 R$ appended to the text context, tells the window how
many passes it will get. A \emph{frozen} loop applies this to \Mone as it is. A \emph{trained} loop continues from
\Mone for 4,000 updates at budgets $R\in\{2,4,8\}$, with the selected window trained in full and rank-32
LoRA~\cite{hu2022lora} elsewhere, gradients through all passes, and no loss but the generator's own.

\paragraph{What is matched.} The loop trains blocks 9--14 in full and fine-tuning trains blocks 6--11 in full, the
same number of blocks, both with rank-32 LoRA elsewhere and the same optimizer and batch. Fine-tuning is matched
either in updates (4,000) or in training time: it runs on until it has used the time of its paired loop. The three
training seeds are evaluated on the same 200 mazes, and the six-window sweep that selected blocks 9--14 ran on a
separate set of mazes.
\new{Loops and fine-tuning train with AdamW at a constant learning rate of $10^{-5}$ and a global batch of 16 on
eight GPUs. Time-matched fine-tuning stops at the update at which it has used the
training time of its paired taught loop: after 4,839, 4,921 and 4,958 updates in the three seeds. At inference a
loop of eight passes runs 3,924 block evaluations instead of 3,000, which takes \V{review.cost.loop-ratio} times as
long (\V{review.cost.loop-seconds} against \V{review.cost.native-seconds} seconds per maze, measured in pairs on the
same workstation GPUs).}

\begin{figure*}[t]
  \centering
  \includegraphics[width=0.834\textwidth]{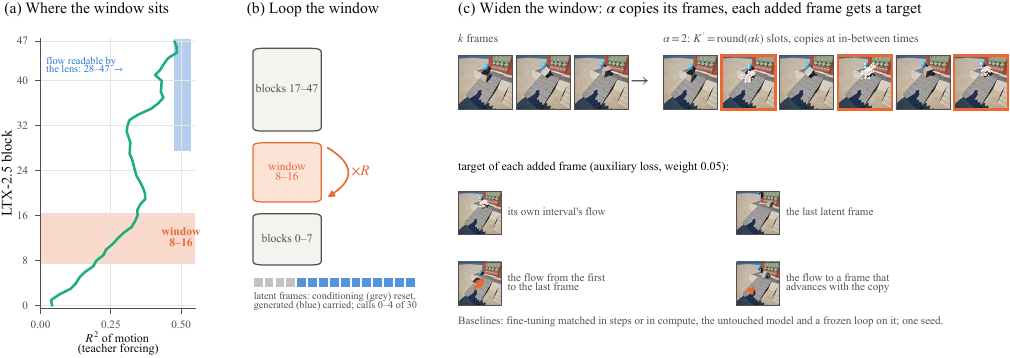}
  \caption{\textbf{Looping and widening LTX-2.5.} (a)~The window, blocks 8--16 of 48, drawn on the depth profile of
  the motion read from a shown clip (\cref{sec:app-where-phys}). (b)~The loop runs the window $R$ times at the first
  five of 30 sampler calls, carrying the generated latent frames and resetting the conditioning frames.
  (c)~Widening in time: inside the window the $k$ frames become $\mathrm{round}(\alpha k)$ slots, the copies placed
  at in-between times (dashed orange; arrows: the motion of the copy's own interval) and removed after the window.
  Each added frame can be given a target\new{: the motion of its own interval, the end state (as the last latent frame
  or as the flow from the first to the last frame), or a step towards it}. Frames: a PhysInOne clip, for illustration.}
  \label{fig:physloopmethod}
\end{figure*}

\paragraph{More tokens.} Width is added in the same place and at the same calls. Inside blocks 9--14, every middle
frame's $15{\times}15$ tokens are resampled to $m{\times}m$, the window updates the enlarged grid, and its update
is added back at the original resolution, $x+C\big(f(Lx)-Lx\big)$ with lift $L$ and collapse $C$; every new token
gets a rotary position inside its frame. Alternatively 2,548 learned register tokens are inserted at the half-way
grid points of the middle frames and dropped at the window's exit. Both are trained like a loop without passes, and
one variant carries a scale token so that a single model runs at any width. To add \emph{frames} instead, the
window's $k$ frames are resampled to $\mathrm{round}(\alpha k)$ slots; the copies sit at in-between times of the
rotary positions, share one learned embedding and are removed after the window. Generating the whole video at a
higher resolution is the reference.

\paragraph{Physical videos.} LTX-2.5 continues a three-second clip into five seconds: latent frames 0--9 hold the
clip and 10--24 are generated, each of $30{\times}17$ tokens, in 30 sampler calls (\cref{fig:physloopmethod}). The
early flow-localization criterion selected no qualifying window, so we used the prespecified fallback,
blocks 8--16. The loop repeats those blocks over the generated frames at the first five calls, as the maze loop acts at the first
calls of its sampler, and is trained at $R=8$ with the generator's own loss. The widened window draws $\alpha$
log-uniformly from $[0.1,4]$ in training; its added frames are untaught or supervised, with weight 0.05 through a
frozen linear readout, by the optical flow of their own interval, by a target that steps towards the end, or by the
end state. Every arm trains rank-32 LoRA adapters for 2,000 steps on 1,000 PhysInOne scenes; fine-tuning with the
same adapters and data is matched in steps or in compute.

\paragraph{Sudoku, Sokoban and Game of Life.} The Sudoku and Sokoban generators follow the maze recipe, with loops on
blocks 10--12 and 6--11. Game of Life is the one task whose rule we know exactly, so we train a small pixel-space
video transformer for it from scratch (58M parameters, 12 blocks): the first frame shows a $15{\times}15$ board on a
torus, the following frames the board after $k$ generations. It serves as the positive control of the operator test
(\cref{sec:app-how}).

\paragraph{Loop depth and frame count on Physics-IQ.} With the number of frames fixed, the LTX-2.5
loop peaks at \V{cvpr.physics.r8} at eight passes and scores \V{cvpr.physics.r16} at sixteen passes
(\cref{fig:loop}e). With one pass and twice the frames, the widened window scores
\V{cvpr.tokens.current.physics-peak} (\cref{tab:tokens}c). Fine-tuning scores
\V{cvpr.tokens.current.physics-ft}, giving gains of \V{cvpr.physics.over-ft} and 0.6 Physics-IQ points,
respectively. \Cref{sec:app-distill} reports the separate comparison of supervision targets for added frames.

\subsection{What makes a loop work}
\label{sec:app-loop-tests}

\paragraph{Training the loop.} We backpropagate through every pass.
In the original single-seed sweep of six windows, only blocks 9--14 beat fine-tuning (\V{exp.loop.native-sft}\% against
\V{exp.loop.native-sft-2}\%; the others \V{exp.loop.sft-windows}--\V{exp.loop.sft-windows-to}\%), and on the
largest mazes of the released maze model (\new{$21{\times}21$ to $25{\times}25$ cells}) windows near the input or the
output solve \V{exp.loop.blocks-solved}--\V{exp.loop.blocks-solved-to}\% against \V{exp.loop.blocks-solved-2}\% for
blocks 10--12. \emph{A budget.} \new{A taught loop} plans its thinking over the passes it is promised: told it will run eight passes
and stopped after two, it solves \V{exp.loop.stopped-solves}\% instead of \V{exp.loop.solves-instead}\%. \emph{An
inheritance.} With its window re-initialised before training, the loop loses most of its skill
\new{(from \V{exp.workspace.drops-success}\% to \V{exp.workspace.drops-success-2}\% of deep mazes;
\cref{sec:exp-compute})}. \take{A loop that works sits in the workspace, learns through all of its passes, knows its
budget, and builds on what pretraining left there.}

\begin{newpart}
\paragraph{Placement, with two more seeds.} The sweep that chose blocks 9--14 had one training seed. We repeat it
with two further seeds: the same six windows, each trained as a loop for 2,550 updates, and all twelve models run on
the same 200 mazes with two and with eight passes, 4,800 paired generations (\cref{tab:new-placement}).
The additional seeds compare six loop placements at a common budget, without a fine-tuning arm.
Each model trains the repeated window's blocks in full. At eight passes the two windows with the
greatest overlap with the band lead. Blocks 6--11 solve \V{review.place.r8-w6-11}\% and blocks 9--14
solve \V{review.place.r8-w9-14}\% (difference $\V{review.place.w6-11-minus-w9-14}$ points,
95\% interval [$\V{review.place.w6-11-minus-w9-14-lo}$, $\V{review.place.w6-11-minus-w9-14-hi}$]).
Each of the four other windows scores below 9--14 (Holm $p<0.01$).
Increasing the budget from two to eight passes improves 6--11 by $\V{review.place.gain-w6-11}$
points and 9--14 by $\V{review.place.gain-w9-14}$ points.
\end{newpart}

\begin{table}[t]
\centering
\caption{\textbf{Where a loop pays, with two more seeds.} Mazes solved (\%) by loops on six windows of blocks, trained
for 2,550 updates; means of two training seeds on the same 200 mazes, and the gain from two to eight passes with its 95\% interval. Bold:
the two windows with the greatest overlap with the band (blocks 7--15).}
\label{tab:new-placement}
\footnotesize
\setlength{\tabcolsep}{5pt}
\begin{tabular}{@{}lccc@{}}
\toprule
Window & 2 passes & 8 passes & Gain from passes \\
\midrule
0--5 & \V{review.place.r2-w0-5} & \V{review.place.r8-w0-5} & $-1.0$ {\scriptsize [$-3.5$, $+1.5$]} \\
3--8 & \V{review.place.r2-w3-8} & \V{review.place.r8-w3-8} & $-3.0$ {\scriptsize [$-5.5$, $-0.8$]} \\
\textbf{6--11} & \V{review.place.r2-w6-11} & \textbf{\V{review.place.r8-w6-11}} & $\mathbf{\V{review.place.gain-w6-11}}$ {\scriptsize [$\V{review.place.gain-w6-11-lo}$, $\V{review.place.gain-w6-11-hi}$]} \\
\textbf{9--14} & \V{review.place.r2-w9-14} & \textbf{\V{review.place.r8-w9-14}} & $\mathbf{\V{review.place.gain-w9-14}}$ {\scriptsize [$\V{review.place.gain-w9-14-lo}$, $\V{review.place.gain-w9-14-hi}$]} \\
15--20 & \V{review.place.r2-w15-20} & \V{review.place.r8-w15-20} & $\phantom{+}0.0$ {\scriptsize [$-1.8$, $+1.8$]} \\
24--29 & \V{review.place.r2-w24-29} & \V{review.place.r8-w24-29} & $-1.5$ {\scriptsize [$-3.5$, $+0.5$]} \\
\bottomrule
\end{tabular}
\end{table}

\paragraph{What \cref{fig:compute} compares.} To test whether the gain comes only from extra computation,
we compare looping with other ways to scale inference in the fine-tuned model. On mazes the cost axis is the
measured generation time on the same 200 deep mazes: the fine-tuned model at 384, 480, 704 and 960 pixels and with
a wider, untrained workspace, against the trained and the taught loop on blocks 9--14. On Sudoku it is the number
of block applications relative to one generation (50 calls of 30 blocks; a loop adds its three-block window at
the gated calls): fine-tuning matched to the taught loop's training time with 50 to 200 denoising steps and with
the best of one to twelve samples, against loops trained for 10,000 updates. ``Verifier picks'' takes the first
sample that passes an answer-free check of the grid; ``oracle picks'' takes the sample with the most correct cells,
which needs the solution. Both axes count inference only.

\paragraph{Averaging noise seeds.} \citet{wang2026demystifying} improve video reasoning by running a generator from
several noise seeds and averaging their hidden states in a range of middle-to-late layers. For this comparison
we generated new videos with the seed-1 checkpoints on the same 200 deep mazes used in \cref{tab:passes}a.
For each maze all methods use the same recipient noise and GPU. At the first denoising call we run two
additional noise seeds and average the three hidden states after each of blocks 20--29 (the published
range) or 7--15 (the workspace).

\new{Ordinary generation solves 142/200 mazes (\V{cvpr.ens.native}\%). Both ensembles solve
141/200 (\V{review.ensfinal.workspace}\%) each. The untaught loop solves 167/200
(\V{cvpr.ens.untaught}\%) and the taught loop solves 171/200 (\V{review.ensfinal.taught}\%).
The taught loop's gain over the published-range ensemble is $\V{review.ensfinal.taught-minus-ensemble}$ points
[$\V{review.ensfinal.taught-minus-ensemble-lo}$, $\V{review.ensfinal.taught-minus-ensemble-hi}$]. An ensemble
adds 2\% to generation time and an eight-pass loop about 30\%.
We also tune the ensemble over \V{review.ensemble-tuned.candidates} choices of its
blocks, its size and its mixing weight on \V{review.ensemble-tuned.validation-n} validation mazes; on
\V{review.ensemble-tuned.confirm-n} fresh mazes the chosen setting solves \V{review.ensemble-tuned.selected-success}\%
against \V{review.ensemble-tuned.native-success}\% for ordinary generation, so tuning does not close the gap.}
\take{Seed averaging gave similar solve rates at both tested ranges. The trained loops solved more mazes.}

\paragraph{When more tokens help.} Where does width pay? Where the board itself is too fine for the tokens.
Generating at 704 instead of 480 pixels lifts the largest mazes ($25{\times}25$ to $31{\times}31$ cells), in which a
token otherwise covers more than one cell, from \V{exp.widening-workspace.largest-mazes}\% to
\V{exp.widening-workspace.largest-mazes-2}\% ($\V{exp.widening-workspace.largest-mazes-3}$
[$\V{exp.widening-workspace.largest-mazes-3-lo}$, $\V{exp.widening-workspace.largest-mazes-3-hi}$] points;
\cref{tab:tokens}b). \take{Depth buys thinking and width buys seeing: more tokens help when a maze cell is smaller
than a token, more passes when the route is long.}

\section{Distilling algorithms into the workspace}
\label{sec:app-distill}

\paragraph{Teaching added frames.} On mazes at $\alpha=4$, BFS-taught frames gain
$\V{cvpr.tokens.frames-bfs-vs-ft}$ [$\V{cvpr.tokens.frames-bfs-vs-ft-lo}$, $\V{cvpr.tokens.frames-bfs-vs-ft-hi}$]
points over their time-matched fine-tuning baseline. The direct contrast with untaught frames is
$\V{cvpr.distill.frames-b-minus-a}$ [$\V{cvpr.distill.frames-b-minus-a-lo}$, $\V{cvpr.distill.frames-b-minus-a-hi}$]
points across three seeds on 200 shared mazes. Each arm has its own time-matched baseline
(\cref{tab:tokens}d). On Physics-IQ the reported contrasts with matched fine-tuning are
$\V{cvpr.frames.physics.own-motion}$ [$\V{cvpr.frames.physics.own-motion-lo}$, $\V{cvpr.frames.physics.own-motion-hi}$]
for own-motion targets, $\V{cvpr.frames.physics.steps}$ [$\V{cvpr.frames.physics.steps-lo}$, $\V{cvpr.frames.physics.steps-hi}$]
for steps toward the end, and $\V{cvpr.frames.physics.end-state}$ [$\V{cvpr.frames.physics.end-state-lo}$,
$\V{cvpr.frames.physics.end-state-hi}$] for the end-state target. These are differences in Physics-IQ points.

\begin{figure*}[t]
  \centering
  \includegraphics[width=0.72\textwidth]{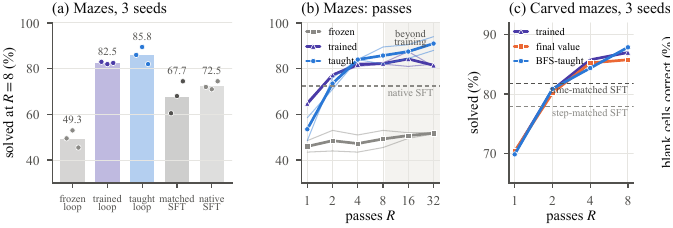}%
  \llap{\textcolor{white}{\rule{0.042\textwidth}{0.211\textwidth}}}
  \caption{\textbf{From looping to teaching.} (a)~Mazes, window 9--14, at eight passes: bars are means over three
  training seeds, dots are seeds; SFT is plain fine-tuning, matched SFT spent the same training time as the taught
  loop and native SFT the same number of updates. (b)~Solve rate by pass budget for training seeds 2 and 3. Shading marks budgets beyond training. (c)~Carved mazes on the released maze model
  at $832{\times}480$, three seeds, 190 fresh mazes\new{; time-matched and step-matched SFT are the matched and the
  native SFT of (a)}.}
  \label{fig:ladder}
\end{figure*}

\begin{figure*}[t]
  \centering
  \includegraphics[width=\textwidth]{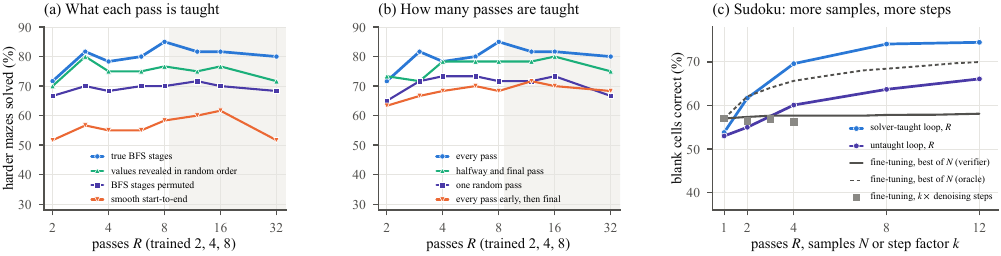}
  \caption{\textbf{Solver supervision and inference compute.} (a)~Supervision targets and (b)~the passes that receive
  supervision, for blocks 6--11 of the maze generator. Curves show the solve rate on the 60 harder mazes in a set
  of 200, with one training seed. Shading marks budgets beyond training.
  (c)~Blank-cell accuracy on 192 Sudoku puzzles for the solver-taught and untaught loops trained for 10,000 updates. Fine-tuning received the
  same training time and is evaluated with up to 12 samples, selected by a verifier or an oracle with the solution,
  or with additional denoising steps.}
  \label{fig:teachcontrols}
\end{figure*}

\paragraph{The lesson.} A loop has passes, and \cref{eq:loss} gives each of them a step to learn. After pass $r$ one
linear head, shared across cells, frames and passes, reads a value $\widehat V_r(s)$ for every maze cell from the
cell-pooled middle frames, and is compared with stage $k_r$ of the teacher; the term has weight $\lambda=0.05$ and
acts only at the calls at which the loop runs. The schedule decides what a pass should know. Our default spreads
the whole search over the promised budget, $k_r=\lceil r\,\nx/R\rceil$, so that the full value function is the target
for the last pass at every budget. Two alternatives ask for the final values $\Vs$ after every pass, or for a fixed
amount of search per pass, $k_r=\min(qr,\nx)$. The depth $\nx$ of a maze's search is used in training only; at test
time the budget is ours to choose. The probe of \cref{fig:distill}a reads the distance to the goal for every cell
at block 12 after each pass of a BFS-taught loop (blocks 10--12 of the released maze model; six test mazes per size),
with mean absolute error measured in maze edges. On $9{\times}9$ mazes it falls from \V{cvpr.distill.pass-first}
edges after pass~1 to \V{cvpr.distill.pass-best} after pass~7, then rises to \V{preprint.pass-eight} after pass~8. The figure plots that error divided by the
shuffled-label probe error for each maze size. On Sudoku we teach candidate sets from constraint propagation.
On 100 ordinary Sokoban puzzles at eight passes, the untaught loop solves 60, the loop taught
staged push values solves 54 and the final-target loop solves 45. The corresponding training-time-matched
baselines solve 54, 57 and 59 (\cref{fig:loop}d).

\paragraph{From looping to teaching.} On a fresh set of mazes evaluated with three training seeds
(\cref{fig:ladder}a,b), training the workspace loop raises its solve rate from \V{exp.looping-teaching.large-step}\%
to \V{exp.looping-teaching.frozen-loop}\% ($\V{exp.looping-teaching.frozen-loop-2}$
[$\V{exp.looping-teaching.frozen-loop-2-lo}$, $\V{exp.looping-teaching.frozen-loop-2-hi}$] points). The trained loop
solves \V{exp.looping-teaching.across-seeds}--\V{exp.looping-teaching.across-seeds-to}\% across seeds in this evaluation.
Here seed~1 solves 83.0\% untaught and 86.0\% taught. \Cref{sec:app-loop-tests} reports a separate
generation run on the same mazes. Teaching
every pass a stage of BFS adds $\V{exp.looping-teaching.stage-adds}$ [$\V{exp.looping-teaching.stage-adds-lo}$,
$\V{exp.looping-teaching.stage-adds-hi}$] points on top, to \V{exp.looping-teaching.pooled-seeds}\%. And the taught
loop beats fine-tuning of the same training time in every seed (\V{exp.looping-teaching.time-seed}\% on average;
$\V{exp.looping-teaching.seed-average}$ [$\V{exp.looping-teaching.seed-average-lo}$,
$\V{exp.looping-teaching.seed-average-hi}$] points). \new{Against fine-tuning with the same number of updates, the
stronger of the two baselines, it is $\V{exp.looping-teaching.native-sft}$ [$\V{review.supp.native-sft-lo}$,
$\V{review.supp.native-sft-hi}$] points ahead, again in every seed.} \take{Training the loop turns the workspace
into a solver, and teaching it an algorithm makes the solver better still.}

\paragraph{What the lesson must contain.} Does the loop need the algorithm, or just any target that moves from pass
to pass? On an earlier loop (window 6--11, one seed) we keep the schedule and change the content
(\cref{fig:teachcontrols}a,b). True BFS stages solve \V{exp.looping-teaching.stages-solve}\% of the 60 harder mazes
at eight passes, against \V{exp.looping-teaching.mazes-r}\% for fine-tuning of the same training time. A smooth
blend from the start state to the end state, with the same error at every pass, solves
\V{exp.looping-teaching.error-solves} points fewer (95\% interval of the difference
$[\V{exp.looping-teaching.error-solves-lo}, \V{exp.looping-teaching.error-solves-hi}]$, Holm
$p=\V{exp.looping-teaching.holm-p}$). The lesson is also robust to
thinning: teaching only the half-way pass and the last one keeps most of the gain. \take{What helps is the content
of the algorithm, not the mere presence of a target that progresses.}

\begin{newpart}
\paragraph{The same lesson, with and without the loop.} The six conditions in \cref{sec:exp-distill} share
the same trainable parameters, three seeds and 200 test mazes. We use the common checkpoint 2,550 updates
after the 1,000-update parent. Training time and inference cost differ. We supervise the unlooped model at evenly spaced blocks
and the loop at pass exits. The readout and loss weight are the same.
Intervals resample mazes with the fitted models held fixed.
The gain from looping is $\V{review.factorial.rec-without-stages}$ points without a solver target
[$\V{review.factorial.rec-without-stages-lo}$, $\V{review.factorial.rec-without-stages-hi}$]
and $\V{review.factorial.rec-with-stages}$ with stages
[$\V{review.factorial.rec-with-stages-lo}$, $\V{review.factorial.rec-with-stages-hi}$].
Staging increases the benefit of recurrence by $\V{review.factorial.interaction}$ points
[$\V{review.factorial.interaction-lo}$, $\V{review.factorial.interaction-hi}$] (Holm $p=\V{review.factorial.interaction-p}$).
\end{newpart}

\paragraph{A second model, another family of mazes.} Does the recipe travel? We repeat it where almost everything
differs: on the maze model released by~\citet{zhu2026videorlvr}, at $832{\times}480$, with a window of three
blocks, on carved mazes and with three seeds (\cref{fig:ladder}c). The BFS-taught loop reaches
\V{exp.looping-teaching.taught-loop}\% at eight passes against \V{exp.looping-teaching.loop-r}\% for fine-tuning of
the same training time ($\V{exp.looping-teaching.matched-sft}$ [$\V{exp.looping-teaching.matched-sft-lo}$,
$\V{exp.looping-teaching.matched-sft-hi}$] points, Holm $p=\V{exp.looping-teaching.holm-p-4}$), and
\V{exp.looping-teaching.positive-seeds} points above its own single pass. The untaught loop reaches
\V{exp.looping-teaching.unsupervised-loop}\%. The difference of $\V{preprint.carved-gain}$ points
[$\V{preprint.carved-lo}$, $\V{preprint.carved-hi}$] leaves the added benefit of teaching uncertain.

\paragraph{Sudoku.} Before loop training, the generator fills \V{exp.teaching-across.style-parent}\% of blank
cells correctly on 48 validation videos and \V{exp.teaching-across.worse-pass}\% on the 192 test puzzles.
The latter is the frozen loop at one pass in \cref{fig:loop}c. We train loops on blocks 10--12 for 1,500 updates.
Teaching each pass the solver's candidate sets lifts the
loop by \V{cvpr.sudoku.taught-over-untaught-r12} points over its untaught twin at twelve passes
(\V{exp.teaching-across.untaught-loop}\% against \V{cvpr.sudoku.untaught-r12}\%) and by
$\V{exp.teaching-across.untaught-loop-2}$ [$\V{exp.teaching-across.untaught-loop-2-lo}$,
$\V{exp.teaching-across.untaught-loop-2-hi}$] over fine-tuning of the same training time, and it holds its accuracy
at 32 passes (\V{exp.teaching-across.training-budget}\%, \cref{fig:distill}b).
\Cref{tab:review-sudoku} scores whole grids for the 1,500-update comparison. Loops trained
for 10,000 updates keep the same order (\V{exp.teaching-across.show-order}\% taught,
\V{exp.teaching-across.order-taught}\% untaught, \V{exp.teaching-across.taught-untaught}\% fine-tuning), and
additional samples and denoising steps give smaller improvements (\cref{fig:teachcontrols}c): with two to four times the denoising
steps fine-tuning stays at \V{exp.teaching-across.denoising-steps}--\V{exp.teaching-across.denoising-steps-to}\%,
and its best of twelve samples reaches \V{exp.teaching-across.twelve-samples}\% when a verifier picks and
\V{exp.teaching-across.verifier-picks}\% when an oracle does, below the taught loop's single sample
(\V{exp.teaching-across.twelve-passes}\%).

\begin{table*}[t]
\centering
\caption{\textbf{Sudoku: whole grids, clues and constraints.} The same 192 puzzles for every arm. Blank, Clues:
cells right (\%); Solved: whole grids verified; Rows, Cols., Boxes: groups that break a rule (\%, lower is better).
Both loops trained for 1,500 updates and ran for 12 passes. Fine-tuning used the solver-taught loop's training time.}
\label{tab:review-sudoku}
\setlength{\tabcolsep}{3pt}
\begin{tabular}{lrrrrrr}
\toprule
Arm & Blank & Solved & Clues & Rows & Cols. & Boxes \\
\midrule
Fine-tuning & \V{review.sudoku.matched-sft-blank-accuracy} & \V{review.sudoku.matched-sft-solved}/192 & \V{review.sudoku.matched-sft-clue-preservation} & \V{review.sudoku.matched-sft-row-failure-rate} & \V{review.sudoku.matched-sft-column-failure-rate} & \V{review.sudoku.matched-sft-box-failure-rate} \\
Loop, final grid & \V{review.sudoku.final-blank-accuracy} & \V{review.sudoku.final-solved}/192 & \V{review.sudoku.final-clue-preservation} & \V{review.sudoku.final-row-failure-rate} & \V{review.sudoku.final-column-failure-rate} & \V{review.sudoku.final-box-failure-rate} \\
Loop, solver-taught & \V{review.sudoku.progressive-blank-accuracy} & \V{review.sudoku.progressive-solved}/192 & \V{review.sudoku.progressive-clue-preservation} & \V{review.sudoku.progressive-row-failure-rate} & \V{review.sudoku.progressive-column-failure-rate} & \V{review.sudoku.progressive-box-failure-rate} \\
\bottomrule
\end{tabular}

\end{table*}

\paragraph{Whole grids, clues and constraints.} We verify the stored predictions without repair
(\cref{tab:review-sudoku}). The solver-taught loop solves \V{review.sudoku.progressive-solved} of 192 puzzles,
compared with \V{review.sudoku.matched-sft-solved} for matched fine-tuning, a gain of
\V{review.sudoku.over-matched-sft-verified-solve} points [\V{review.sudoku.over-matched-sft-verified-solve-lo},
\V{review.sudoku.over-matched-sft-verified-solve-hi}]. The final-grid loop solves \V{review.sudoku.final-solved}.
Eleven grids are solved only by the solver-taught loop and three only by the final-grid loop
(exact paired McNemar $p=0.057$). Both loops preserve more clues than fine-tuning.

\section{Additional related work}
\label{sec:app-related}

\subsection{Video generators that reason: locating, testing and improving}
\label{sec:app-related-video}

\citet{newman2026early} decode intermediate clean-video estimates, show that a route is
committed early in denoising, and use this to screen noise seeds and to chain generations.
\citet{wang2026demystifying} are closest to us: they find that reasoning occurs across denoising steps, identify
specialised middle layers, swap latents to change answers, and improve results by averaging hidden states over noise
seeds. VideoRLVR~\cite{zhu2026videorlvr}, whose tooling and maze setup we build on, trains with verifiable rewards
on generated trajectories. Looped DiT~\cite{chng2026loopeddit} repeats shared middle blocks inside a denoising step
and supervises their intermediate outputs.

\new{Our method differs from that of \citet{wang2026demystifying} at each step. \emph{Locating:} they show
specialised middle layers with activation maps and representation similarity; we locate the band using changes in held-out route AUROC from one block to the next.
We compare probe scores with shuffled controls separately and also test cells outside the drawn route
(\cref{sec:app-where}). \emph{Testing:} they swap latents to change an answer; we pick the
site on separate mazes by a rule fixed in advance, confirm it on held-out pairs against neutral donors, and show
that a plan formed for one question answers another (\cref{sec:app-swap}). \emph{Improving:} they average noise
seeds at inference; we repeat a window overlapping the largest probe gains and teach successive passes stages of a solver. The direct comparison and tuning protocol are in \cref{sec:app-compute}.}

\paragraph{Teaching networks an algorithm.} Planning can be built into a network, as in value iteration networks,
whose layers are Bellman backups~\cite{tamar2016vin,wang2024dtvin}, or it can be taught. Neural algorithmic reasoning
supervises the intermediate states of classical algorithms~\cite{velickovic2021nar,velickovic2022clrs}, language
models are trained on the traces of a search~\cite{lehnert2024searchformer,gandhi2024sos} or reason in continuous
latents~\cite{hao2024coconut}, and looped models are supervised at every
pass~\cite{jolicoeur2025trm,park2026loopus,chng2026loopeddit}, as deep networks are at every
layer~\cite{lee2015dsn}. \take{We distill the steps of an algorithm
into the located workspace of a pretrained video generator, one solver stage per pass or per added token.}

\section{Limitations}
\label{sec:app-limits}

\paragraph{What a probe can show.} We find the workspace by what probes can read, and we read it in a vocabulary
that we wrote: routes and search states for mazes, motion and 256 dynamic statements scored by a vision--language
model for physical scenes. A probe finds only what it is asked for, and the borders of the band it marks are a matter
of a block or two, not a sharp line. A linear probe could also take a mere change of format for a computation. We
therefore repeat the reading with an MLP probe on all channels, which finds the largest gain in the same middle
region (\cref{fig:locate}b), \new{we check that what it reads off the route is the walls and not straight-line
distance (\cref{tab:new-geometry}),} and we test the
band without any probe, by silencing and by looping windows of blocks (\cref{fig:swap}d, \cref{fig:loop}a). Our probes read
cell by cell, so a plan spread over many tokens could still escape them.

\paragraph{Intervention scale.} The two-hop swap and route-silencing test intervene at every denoising
call. Other controls vary the calls, frames and token sets. They identify a region that contributes to generating
the answer. Identifying the heads and directions that perform each computation remains open.

\paragraph{Plans that are drawn.} Our puzzles let a generator sketch its plan in the middle of the video, and the
generators of the two-hop maze are trained to do so. This is what makes a plan easy to check. Reasoning that never
leaves a trace in the video is harder to verify, and we leave it to future work.

\paragraph{Cost and scoring.} We compare the maze loop with fine-tuning matched by updates or training time
and report inference cost separately (\cref{fig:compute}). The two placement studies use different budgets
(\cref{fig:loop}a, \cref{tab:new-placement}). We train with up to eight passes (twelve on Sudoku) and one to
three seeds per setting. Puzzle verifiers and Physics-IQ measure task performance and leave visual realism
unassessed.

\flushcolsend
\clearpage
\end{document}